\pdfoutput=1
\documentclass[letterpaper]{article}
\usepackage[preprint]{aaai2027}
\usepackage[hyphens]{url}
\usepackage{graphicx}
\usepackage{natbib}
\usepackage{caption}
\usepackage{algorithm}
\usepackage{algorithmic}
\usepackage{booktabs}
\usepackage{amsmath}
\usepackage{amssymb}
\usepackage{mathtools}
\usepackage{amsthm}
\usepackage{tikz}

\definecolor{figplay}{RGB}{26,115,232}
\definecolor{figcell}{RGB}{176,76,138}
\definecolor{figcol}{RGB}{214,48,40}
\definecolor{fignavy}{RGB}{22,34,74}

\theoremstyle{plain}
\newtheorem{theorem}{Theorem}[section]
\newtheorem{proposition}[theorem]{Proposition}
\newtheorem{lemma}[theorem]{Lemma}
\newtheorem{corollary}[theorem]{Corollary}

\theoremstyle{definition}
\newtheorem{definition}[theorem]{Definition}
\newtheorem{assumption}[theorem]{Assumption}
\newtheorem{example}[theorem]{Example}
\theoremstyle{remark}
\newtheorem{remark}[theorem]{Remark}

\newcommand{\X}{\mathcal{X}}

\newcommand{\Z}{\mathbb{Z}}
\newcommand{\E}{\mathbb{E}}
\newcommand{\PP}{\mathbb{P}}
\newcommand{\cA}{\mathcal{A}}
\newcommand{\cF}{\mathcal{F}}

\newcommand{\cC}{\mathcal{C}}
\newcommand{\cP}{\mathcal{P}}
\newcommand{\cT}{\mathcal{T}}
\newcommand{\cV}{\mathcal{V}}

\newcommand{\cE}{\mathcal{E}}

\newcommand{\diam}{\mathrm{diam}}
\newcommand{\norm}[1]{\left\lVert #1\right\rVert}
\newcommand{\1}{\mathbb{I}}
\newcommand{\OPT}{\mathrm{OPT}}
\newcommand{\Reg}{\mathrm{Reg}}
\newcommand{\Col}{\mathrm{Col}}
\DeclareMathOperator{\dist}{dist}
\DeclareMathOperator{\rad}{rad}
\DeclareMathOperator{\polylog}{polylog}

\newcommand{\eps}{\varepsilon}
\newcommand{\packdim}{z_{\mathrm{proj}}}
\newcommand{\packconst}{C_{\mathrm{proj}}}
\newcommand{\dpack}{\Delta_{\mathrm{proj}}}
\newcommand{\Vcol}{V^{\mathrm{col}}_{N,\rho}}
\newcommand{\Vsafe}{V^{\mathrm{safe}}_{N,\rho}}
\newcommand{\Lrho}{\lambda_\rho}
\newcommand{\OCZ}{\textsc{ConfigZoom}}

\newif\iffullversion

\fullversiontrue
\newcommand{\extendedversionnote}{}
\title{Decentralized Lipschitz Bandits with Proximity Collisions}
\author{%
    Amit Kiran Rege\textsuperscript{\rm *},
    Sourav Chakraborty\textsuperscript{\rm *},
    Li{}jun Chen
}
\affiliations{%
    Department of Computer Science, University of Colorado Boulder\\
    \{amit.rege, sourav.chakraborty, li{}jun.chen\}@colorado.edu\\
    \textsuperscript{*}Equal contribution
}

\copyrighttext{Extended version of the paper accepted at AAAI-27. Appendices~\mbox{\ref{app:benchmark}--\ref{app:experiments}} add the complete proofs, further examples, a longer discussion of related work and numerical experiments.}

\begin{document}
\maketitle

\begin{abstract}
We study $N$ anonymous agents searching $[0,1]^d$ for high values of an
unknown $L$-Lipschitz reward function shared by the team. Each agent chooses
one point per round; agents at distance at most $\rho$ collide, receive zero
reward, and observe only the collision. We characterize the best one-round
value exactly; it may deliberately collide surplus agents.

For finitely many locations, upper confidence bounds lead to a simple rule:
choose a maximum-weight set of $N$ separated locations. On a fixed grid,
rounding can turn a legal placement into a collision, and every rule that
keeps a fixed extra margin $r<\rho/10$ between regions has linear regret on
some instance. \OCZ{} maintains an adaptive partition and selects both cells
and the points played inside them, so the played points obey the original
separation constraint even when their distances approach $\rho$.

With an exact solver for the resulting geometric maximization, and when every
partial legal placement can be completed to $N$ points, \OCZ{} has total
regret $\widetilde O(C^{1/(z+2)}L^{z/(z+2)}(NT)^{(z+1)/(z+2)})$ for long horizons.
Here $Cr^{-z}$ bounds the number of radius-$r$ balls needed to cover the
locations used by nearly optimal placements, and $z\le d$. The worst-case
rate matches a centralized lower bound up to logarithmic factors. Anonymous
agents reproduce the shared search by assigning ranks and exchanging batched
reward summaries through intentional collisions, at lower-order cost. Exact
maximization is NP-hard; a polynomial-time greedy rule gives a bound of the
same form for $\alpha$-regret with $\alpha=(3^d+1)^{-1}$.
\end{abstract}

\begin{links}
    \link{Code}{https://github.com/amitrege/configzoom-experiments}
\end{links}

\section{Introduction}
\label{sec:intro}

Consider a group of mobile sensors searching for the strongest parts of an
unknown spatial signal \citep{prajapat2022near}. Several sensors can take
measurements in the same round, provided that they remain separated.
Measurements taken by sensors within distance $\rho$ of one another are lost
to interference. Each sensor then learns that a collision occurred, without
learning which other sensor caused it or where that sensor was located.
Radios choosing nearby frequencies face the same problem; spectrum sharing in
cognitive radio motivates much of the multiplayer bandit literature
\citep{cogradio,anandkumar2011distributed,avner2014concurrent}.

The corresponding single-agent problem is a continuum-armed bandit
\citep{agrawal1995continuum,kleinberg2004nearly}. In each round an algorithm
chooses $x\in[0,1]^d$ and observes a noisy reward with unknown mean $\mu(x)$.
The Lipschitz condition $|\mu(x)-\mu(y)|\le L\norm{x-y}_2$ allows
observations at one point to give information about nearby points.
Performance is measured by regret, the expected reward lost relative to a
learner that knows $\mu$ in advance. For a finite set of choices, an upper
confidence bound adds an uncertainty radius to each empirical mean, and the
learner selects an arm with the largest resulting value.

A uniform grid with spacing $r$ balances the exploration cost
$\widetilde O(\sqrt{r^{-d}T})$ of its $r^{-d}$ points against the
discretization error $LrT$, which gives the worst-case rate
$\widetilde O(L^{d/(d+2)}T^{(d+1)/(d+2)})$. Adaptive methods such as zooming
begin with a coarse cover and add detail in regions that may contain a nearly
optimal point \citep{Kleinberg,bubeck2011xarmed}. Their regret can depend on
the dimension of this near-optimal part of the space.

\begin{figure*}[t]
\centering
\begin{tikzpicture}[x=1cm,y=1cm,font=\footnotesize,line cap=round,
  dot/.style={circle,fill,inner sep=0pt,minimum size=5pt},
  title/.style={font=\footnotesize\bfseries}]
  \node[title] at (2,2.72) {(a) Finite locations};
  \draw[figcol,very thick] (2,1.62)--(0.65,0.5) (2,1.62)--(3.35,0.5);
  \draw[figplay,very thick,dashed] (0.65,0.5)--(3.35,0.5);
  \node[dot,fignavy!55] at (2,1.62) {};
  \node[fignavy,above=2pt] at (2,1.62) {$U(a)=1$};
  \node[dot,figplay] at (0.65,0.5) {};
  \node[figplay,below=3pt] at (0.65,0.5) {$U(b)=.99$};
  \node[dot,figplay] at (3.35,0.5) {};
  \node[figplay,below=3pt] at (3.35,0.5) {$U(c)=.99$};
  \node[figcol] at (2,0.92) {conflicts};
  \node[title] at (6.45,2.72) {(b) Rounding};
  \draw[fignavy,thick] (4.5,0.72)--(8.4,0.72);
  \draw[fignavy!45] (4.7,0.61)--(4.7,0.83);
  \draw[fignavy!45] (5.45,0.61)--(5.45,0.83);
  \draw[fignavy!45] (6.2,0.61)--(6.2,0.83);
  \draw[fignavy!45] (6.95,0.61)--(6.95,0.83);
  \draw[fignavy!45] (7.7,0.61)--(7.7,0.83);
  \draw[fignavy!45] (8.45,0.61)--(8.45,0.83);
  \draw[figplay,<->,thick] (6.07,1.62)--(7.83,1.62) node[midway,fill=white,inner sep=1pt] {$>\rho$};
  \draw[fignavy!40,->,thick] (5.95,1.48)--(6.2,0.89);
  \node[dot,figplay] at (5.95,1.62) {};
  \node[dot,figcol] at (6.2,0.72) {};
  \draw[fignavy!40,->,thick] (7.95,1.48)--(7.7,0.89);
  \node[dot,figplay] at (7.95,1.62) {};
  \node[dot,figcol] at (7.7,0.72) {};
  \draw[figcol,<->,thick] (6.2,0.3)--(7.7,0.3) node[midway,fill=white,inner sep=1pt] {$\le\rho$};
  \node[figplay] at (6.45,2.05) {legal points};
  \node[figcol] at (6.45,-0.12) {rounded points collide};
  \node[title] at (10.9,2.72) {(c) Cells and played points};
  \fill[figcell!14] (9.85,0.16) rectangle (10.95,1.26);
  \fill[figcell!14] (11.5,2.085) rectangle (11.775,2.36);
  \draw[fignavy!35] (10.95,0.16)--(10.95,2.36);
  \draw[fignavy!35] (9.85,1.26)--(12.05,1.26);
  \draw[fignavy!35] (11.5,1.26)--(11.5,2.36);
  \draw[fignavy!35] (10.95,1.81)--(12.05,1.81);
  \draw[fignavy!35] (11.775,1.81)--(11.775,2.36);
  \draw[fignavy!35] (11.5,2.085)--(12.05,2.085);
  \draw[fignavy,thick] (9.85,0.16) rectangle (12.05,2.36);
  \draw[figcell,very thick] (9.85,0.16) rectangle (10.95,1.26);
  \draw[figcell,very thick] (11.5,2.085) rectangle (11.775,2.36);
  \begin{scope}
    \clip (9.85,0.16) rectangle (12.05,2.36);
    \draw[figcol,dashed,overlay] (11.693,2.25) circle (1.85);
  \end{scope}
  \draw[figplay,thick] (10.554,0.6)--(11.693,2.25) node[pos=.42,fill=white,inner sep=1pt] {$>\rho$};
  \node[dot,figplay] at (10.554,0.6) {};
  \node[dot,figplay] at (11.693,2.25) {};
  \node at (10.9,-0.12) {legal points inside the cells};
  \node[title] at (15.35,2.72) {(d) Update and split};
  \draw[fignavy!45] (15.4,2.02)--(14.3,1.22);
  \node[circle,draw=fignavy!60,fill=white,minimum size=11pt,inner sep=0pt] at (14.3,1.22) {};
  \draw[fignavy!45] (15.4,2.02)--(16.5,1.22);
  \node[circle,draw=fignavy!60,fill=white,minimum size=11pt,inner sep=0pt] at (16.5,1.22) {};
  \draw[fignavy!45,dashed] (15.4,1.22)--(14.6,0.42);
  \draw[figcell,very thick] (15.4,1.22)--(15.13,0.42);
  \draw[fignavy!45,dashed] (15.4,1.22)--(15.66,0.42);
  \draw[fignavy!45,dashed] (15.4,1.22)--(16.19,0.42);
  \draw[figcell,very thick] (15.4,2.02)--(15.4,1.22);
  \node[circle,draw=fignavy,thick,fill=white,minimum size=13pt,inner sep=0pt] at (15.4,2.02) {$\X$};
  \node[circle,draw=figcell,very thick,fill=figcell!14,minimum size=13pt,inner sep=0pt] at (15.4,1.22) {$v$};
  \node[circle,draw=fignavy!45,dashed,fill=white,minimum size=10pt,inner sep=0pt] at (14.6,0.42) {};
  \node[circle,draw=figcell,very thick,fill=figcell!14,minimum size=10pt,inner sep=0pt] at (15.13,0.42) {\scriptsize$w$};
  \node[circle,draw=fignavy!45,dashed,fill=white,minimum size=10pt,inner sep=0pt] at (15.66,0.42) {};
  \node[circle,draw=fignavy!45,dashed,fill=white,minimum size=10pt,inner sep=0pt] at (16.19,0.42) {};
  \draw[figplay,thick,->] (16.76,0.75)--(15.65,1.1);
  \node[dot,figplay] at (16.85,0.68) {};
  \node[figplay,below=2pt] at (16.85,0.68) {sample};
  \node at (15.35,-0.12) {children inherit the path bounds};
\end{tikzpicture}%
%
\caption{From finite locations to adaptive cells. (a)~With finite locations,
upper confidence bounds are combined over the conflict graph, and the best
legal pair (dashed) avoids the best single location. (b)~Rounding legal
points to a grid can bring them within $\rho$. (c)~\OCZ{} selects cells for
their estimates and a played point inside each cell; the cells come within
$\rho$ of each other (dashed: the collision ball of one point), but the played
points do not. (d)~A sample updates its cell $v$ and every ancestor. When the
charged count of $v$ reaches its threshold, $v$ splits and each child starts
from the bounds on its path.}
\label{fig:story}
\end{figure*}
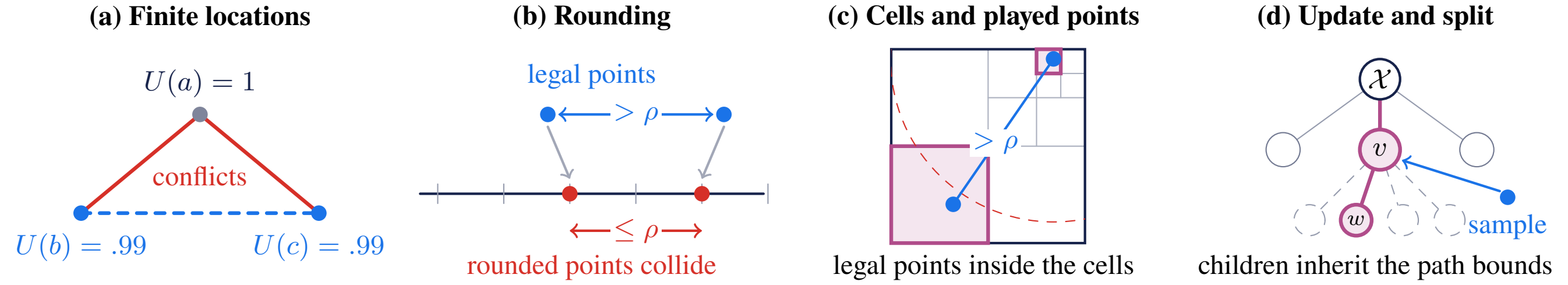

The multi-agent problem also has a simple finite version. Join two locations
by an edge when their distance is at most $\rho$. A collision-free action is
an independent set of $N$ vertices in this graph, and a successful round
reveals one reward at each chosen vertex. The controller can therefore keep an
upper confidence bound for every vertex and choose the maximum-weight
independent set under these bounds. This is the optimistic method for a
combinatorial semi-bandit: the action is a set, the estimates belong to its
elements, and an offline optimization routine combines them
\citep{chen2013combinatorial,kveton2015tight}.
Figure~\ref{fig:story} summarizes how this finite rule leads to our
continuous construction.

The collision game also changes the benchmark. The best one-round value may
park surplus agents in a deliberate collision, and Theorem~\ref{thm:survivor}
gives this value exactly. When there is room to complete every partial legal
placement, it equals the value of the best placement of $N$ separated points
(Theorem~\ref{thm:benchmark}), which is the benchmark for our regret.

The continuum adds a geometric difficulty. Suppose two valuable points are
separated by $\rho+\eta$ for a small $\eta>0$. Rounding them to a grid can
reduce their distance to $\rho$ and erase both observations. Requiring extra
separation between region centers prevents this collision, but it may exclude
the two valuable points even though they form a legal action.
Theorem~\ref{thm:barrier} proves that every rule reserving a fixed extra
margin $r<\rho/10$ has linear regret on some Lipschitz
instance.\extendedversionnote

\OCZ{} follows the finite-location optimistic rule while allowing the
discretization to change. It maintains reward estimates on cells in a dyadic
partition. At the beginning of an episode, it selects $N$ cells together with
one played point in each selected cell, and the played points must be
pairwise more than $\rho$ apart. The cells supply the optimistic scores, and
the points inside them certify that the action is legal. Only samples taken
while a cell is coarse relative to the current placement count toward
dividing it. By the time it is divided, its statistical error is comparable
to the reward variation allowed by Lipschitz continuity.

The quality of an individual location depends on the other locations that can
accompany it. For two agents, a moderate peak far from the best peak may be
more useful than a higher peak that collides with it. The
\emph{configuration gap} of $x$ is the infimum of the $\epsilon$ values for
which $x$ is a limit of locations occurring in $\epsilon$-near-optimal strict
placements. At spatial scale $r$, the analysis counts cells containing points
whose configuration gap is $O(NLr)$. If these points can be covered by
$Cr^{-z}$ balls of radius $r$, then, in the long-horizon regime of our
theorem, the total regret is
\[
\widetilde O\!\left(
C^{\frac1{z+2}}L^{\frac z{z+2}}
(NT)^{\frac{z+1}{z+2}}\right).
\]
The exponent satisfies $z\le d$. In the worst case the bound becomes
$\widetilde O(L^{d/(d+2)}(NT)^{(d+1)/(d+2)})$, the single-agent Lipschitz
rate with $NT$ observations. We prove the
same rate as a lower bound for a centralized controller that chooses the
whole placement and observes every outcome.

The regret theorem assumes a solver that finds a legal placement whose
current optimistic score is within $1/(NT)$ of the best. This optimization is
NP-hard for $d\ge2$ (Appendix~\ref{app:computation}). A polynomial-time greedy
rule gives a bound of the same form for $\alpha$-regret, measured against an
$\alpha$ fraction of the optimal reward with $\alpha=(3^d+1)^{-1}$
(Theorem~\ref{thm:alpha}).

The anonymous agents must reproduce this shared statistical process from
private observations. A musical-chairs procedure assigns distinct ranks.
Between episodes, agents encode their reward totals as bits and transmit them
through scheduled collisions at public meeting points. Every agent then
reconstructs the same transcript, updates the same tree, and computes the
same next placement. For the horizons in our theorem, the regret spent on
this coordination grows more slowly than the learning term.

\section{Model and Benchmark}
\label{sec:model}

Let $\X=[0,1]^d$, let $L>0$, and let $\mu:\X\to[0,1]$ satisfy
\[
|\mu(x)-\mu(y)|\le L\norm{x-y}_2
\qquad\text{for every }x,y\in\X .
\]
There are $N\ge2$ agents and $T$ rounds. In round $t$, agent $j$ chooses
$X_t^{(j)}\in\X$ and observes the collision indicator
\[
\Col_t^{(j)}
:=\1\!\left\{\exists k\ne j:
\norm{X_t^{(j)}-X_t^{(k)}}_2\le\rho\right\}.
\]
Its reward is $R_t^{(j)}=0$ when $\Col_t^{(j)}=1$. Otherwise it observes a noisy reward
$R_t^{(j)}$ with conditional mean $\mu(X_t^{(j)})$. The noise is conditionally
$1$-sub-Gaussian and independent across agents and rounds. Each agent observes
only its own reward and collision indicator.

Write $\cF_{\rho,m}$ for the set of $m$-tuples whose pairwise distances are
strictly greater than $\rho$, and let $\cF_\rho:=\cF_{\rho,N}$. For
$X=(x_1,\ldots,x_N)\in\cF_\rho$, define
\[
F_\mu(X):=\sum_{j=1}^N\mu(x_j),
\qquad
\OPT_{N,\rho}(\mu):=\sup_{X\in\cF_\rho}F_\mu(X).
\]
The strict inequality agrees with the collision rule, under which distance
exactly $\rho$ produces a collision.

An $N$-point packing is not always the best action in the collision game.
Surplus agents can sometimes collide with one another away from a valuable
smaller packing. To state the exact benchmark, call a strict packing
$S\subseteq\X$ \emph{parkable} if some $y\in\X$ is more than $\rho$ from every
point of $S$. For every positive integer $m\le N-2$, define
\[
\OPT^{\mathrm{park}}_{m,\rho}(\mu)
:=
\sup_{\substack{|S|=m,\ S\text{ a strict }\rho\text{-packing}\\
                 \exists y:\,\dist(y,S)>\rho}}
\sum_{x\in S}\mu(x).
\]
Set $\OPT^{\mathrm{park}}_{0,\rho}(\mu):=0$.
The supremum of the expected one-round team reward over all joint actions is
\[
\Vcol(\mu)
:=
\sup_{\mathbf x\in\X^N}
\sum_{j=1}^N\mu(x_j)
\1\!\left\{\min_{k\ne j}\norm{x_j-x_k}>\rho\right\}.
\]

\begin{theorem}[Exact one-round benchmark]
\label{thm:survivor}
For every $N\ge2$,
\[
\Vcol(\mu)=
\max\!\left\{
\OPT_{N,\rho}(\mu),\
\max_{0\le m\le N-2}\OPT^{\mathrm{park}}_{m,\rho}(\mu)
\right\}.
\]
\end{theorem}

The missing value $m=N-1$ follows directly from the collision rule. If a
joint action has a collision, at least two agents collide, leaving at most
$N-2$ agents that receive reward. The location of a colliding agent is
farther than $\rho$ from every surviving agent and therefore provides a
parking point. Conversely, all surplus agents can be placed together at any
parking point.

For example, let $\X=[0,1]$, $N=3$, $\rho=.4$, and
$\mu(x)=(1-200|x-.205|)_+$. Every separated triple has value zero, but
$(.205,.8,.8)$ earns one: the last two agents collide while the first
collects the peak. Appendix~\ref{app:benchmark} gives the proof and verifies the example.

Our learning theorem concerns domains with enough room to complete every
partial legal placement. Let $M(A,\rho)$ denote the largest cardinality of a
subset of $A$ whose points are pairwise more than $\rho$ apart.

\begin{assumption}[Room to complete a placement]
\label{ass:feasible}
$3^dN<M(\X,\rho)$.
\end{assumption}

This condition is satisfied when $N$ is sufficiently small compared with the
packing capacity of the cube, which is of order $\rho^{-d}$. The volume argument in Appendix~\ref{app:benchmark} shows that every legal placement of
fewer than $N$ points can then be extended to $N$ points without moving the
points already present. Since rewards are nonnegative, a full collision-free
placement is at least as valuable as any action that deliberately sacrifices
agents.

\begin{theorem}[Benchmark under the extension condition]
\label{thm:benchmark}
Under Assumption~\ref{ass:feasible}, the supremum of the expected one-round
reward in the collision game is $\OPT_{N,\rho}(\mu)$.
\end{theorem}

We measure the regret of a policy $\pi$ by
\[
\Reg_T(\pi;\mu)
:=
T\OPT_{N,\rho}(\mu)
-\E_\pi\!\left[\sum_{t=1}^T\sum_{j=1}^N R_t^{(j)}\right].
\]
The main algorithm and rate theorem use the extension condition throughout.

Initially anonymous, the agents know $N,d,L,\rho,T$ and use a common
coordinate system and clock. Each agent has private randomness, which rank
assignment uses, and the protocol may also use shared randomness.
Movement and collision sensing are exact. Collision indicators are the only communication channel.

\section{From Finite Locations to Continuous Cells}
\label{sec:construction}

\subsection{The finite-location rule}

Let $S\subset\X$ be a finite public set of locations. For every $x\in S$,
suppose the controller has an upper confidence bound $U(x)$ for $\mu(x)$.
The optimistic action solves
\begin{equation}
\label{eq:finite-selection}
\max_{\substack{x_1,\ldots,x_N\in S\\
\norm{x_i-x_j}>\rho}}
\sum_{j=1}^N U(x_j).
\end{equation}

The usual optimism argument already contains the main statistical idea of the
paper. After $n(x)$ observations at a location, let
\[
U(x)=\hat\mu(x)+
\sqrt{\frac{c\log T}{\max\{1,n(x)\}}}.
\]
With high probability, these bounds satisfy $U(x)\ge\mu(x)$ simultaneously
for every location and every round. If $X^\star$ is the best separated set,
then its upper-confidence score is at least its true reward. The set selected
by \eqref{eq:finite-selection} has at least this score, so its loss in the
current round is controlled by the sum of its confidence widths. Playing the
set supplies one observation for every selected location and reduces those
widths. A sample at $x$ remains useful in every later placement containing
$x$, irrespective of the other selected locations.

Ordering locations by their individual values can fail to solve
\eqref{eq:finite-selection}.
For example, consider three locations $a,b,c$ with upper bounds
$1,.99,.99$. If $a$ is within distance $\rho$ of both $b$ and $c$, while
$b$ and $c$ are farther than $\rho$ apart, selecting $a$ first blocks the
pair of total value $1.98$. This small example also shows that decisions about
further samples must account for the locations that can accompany one another.

\subsection{Cells and feasible played points}

A uniform partition extends the finite rule by assigning one estimate to each
cell. Its reward approximation follows immediately from Lipschitz continuity.
Its geometric approximation requires more care. In one dimension, take
$\rho=.2$ and legal points $.39$ and $.61$. Rounding them to grid points
$.4$ and $.6$ produces a collision. Keeping the grid points a fixed additional
distance apart prevents this event, although it may remove legal placements
whose separation lies between $\rho$ and the enlarged threshold.

For a cell $v$, let $C(v)$ denote its subset of $\X$. A collection of cells is
declared feasible when there are points $y_j\in C(v_j)$ satisfying
$\norm{y_i-y_j}>\rho$ for every pair. The algorithm plays these points
$y_1,\ldots,y_N$. Cells may appear more than once when one cell contains
several separated points. This definition preserves every legal continuous
placement: at any resolution, the cells containing its points are feasible
with those same points.

\begin{figure*}[t]
\centering
\begin{tikzpicture}[x=1cm,y=1cm,font=\footnotesize,line cap=round,
  dot/.style={circle,fill,inner sep=0pt,minimum size=5pt},
  cen/.style={circle,fill,inner sep=0pt,minimum size=4pt},
  title/.style={font=\footnotesize\bfseries}]
  \node[title] at (2.409,1.95) {(a) Exact points};
  \draw[fignavy] (0,0)--(4.817,0);
  \draw[fignavy!60] (0,-0.08)--(0,1.5);
  \draw[fignavy,thick] (0,1.2)--(0.129,0.28)--(2.573,0.28)--(2.702,1.2)--(2.832,0.28)--(4.817,0.28);
  \node[fignavy!60,anchor=west,font=\scriptsize] at (0.03,1.42) {boundary of $\X$};
  \node[below,font=\scriptsize] at (0,-0.02) {$0$};
  \node[below,font=\scriptsize] at (2.702,-0.02) {$\rho+s$};
  \node[dot,figplay] at (0,1.2) {};
  \node[dot,figplay] at (2.702,1.2) {};
  \draw[figplay,<->,thick] (0.12,1.2)--(2.582,1.2) node[midway,below=1pt] {$\rho+s>\rho$};
  \node[figplay,anchor=west] at (2.952,0.62) {both legal};
  \node[title] at (7.959,1.95) {(b) Regions reach both peaks};
  \draw[fignavy] (5.55,0)--(10.367,0);
  \draw[fignavy!60] (5.55,-0.08)--(5.55,1.5);
  \draw[fignavy,thick] (5.55,1.2)--(5.679,0.28)--(8.123,0.28)--(8.252,1.2)--(8.382,0.28)--(10.367,0.28);
  \node[fignavy!60,anchor=west,font=\scriptsize] at (5.58,1.42) {boundary of $\X$};
  \node[below,font=\scriptsize] at (5.55,-0.02) {$0$};
  \node[below,font=\scriptsize] at (8.252,-0.02) {$\rho+s$};
  \draw[figcell,line width=3.2pt,opacity=.55] (5.55,0.1)--(6.138,0.1);
  \node[cen,figcell] at (5.55,0.1) {};
  \draw[figcell,line width=3.2pt,opacity=.55] (8.018,0.1)--(9.192,0.1);
  \node[cen,figcell] at (8.605,0.1) {};
  \draw[figcol,<->,thick] (5.55,-0.62)--(8.605,-0.62) node[midway,fill=white,inner sep=1pt] {$<\rho+2r$};
  \node[figcol,anchor=west] at (8.502,0.62) {not safe};
  \node[title] at (13.509,1.95) {(c) Safe regions};
  \draw[fignavy] (11.1,0)--(15.918,0);
  \draw[fignavy!60] (11.1,-0.08)--(11.1,1.5);
  \draw[fignavy,thick] (11.1,1.2)--(11.229,0.28)--(13.673,0.28)--(13.802,1.2)--(13.932,0.28)--(15.918,0.28);
  \node[fignavy!60,anchor=west,font=\scriptsize] at (11.13,1.42) {boundary of $\X$};
  \node[below,font=\scriptsize] at (11.1,-0.02) {$0$};
  \node[below,font=\scriptsize] at (13.802,-0.02) {$\rho+s$};
  \draw[figcell,line width=3.2pt,opacity=.55] (11.1,0.1)--(11.688,0.1);
  \node[cen,figcell] at (11.1,0.1) {};
  \draw[figcell,line width=3.2pt,opacity=.55] (14.178,0.1)--(15.354,0.1);
  \node[cen,figcell] at (14.766,0.1) {};
  \draw[fignavy,<->,thick] (11.1,-0.62)--(14.766,-0.62) node[midway,fill=white,inner sep=1pt] {$>\rho+2r$};
  \node[figcol,font=\normalsize] at (13.802,0.28) {$\times$};
  \node[figcol,anchor=west] at (14.052,0.62) {peak missed};
\end{tikzpicture}%
%
\caption{Fixed safe regions can miss a legal action. The peaks are $\rho+s$
apart with $0<s<r$, so the exact points form a legal action (a). Bars are
radius-$r$ regions and dots their centers. Regions that reach both peaks have
centers less than $\rho+2r$ apart (b); centers more than $\rho+2r$ apart
leave the second peak uncovered (c).}
\label{fig:safe-region-dilemma}
\end{figure*}
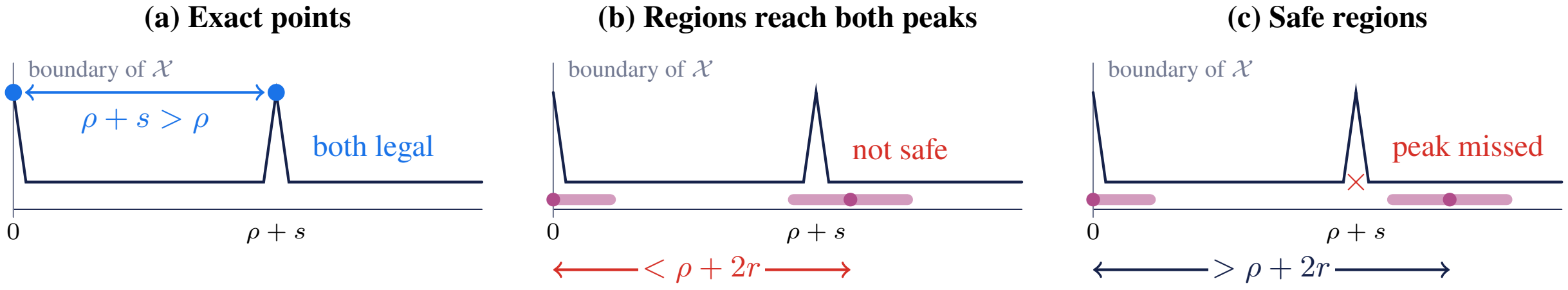

This construction also gives a fixed-resolution baseline. Partition $\X$
into $K=O_d(r^{-d})$ cells of diameter $r$, maintain one confidence bound per
cell, and apply \eqref{eq:finite-selection} to feasible collections of cells.
The $NT$ successful observations give a finite semi-bandit term of order
\[
\widetilde O\!\left(\sqrt{KNT}\right),
\]
and Lipschitz continuity contributes at most $Lr$ per selected point, or
$NLrT$ over the horizon. Thus
\[
\Reg_T(r)
\le
\widetilde O\!\left(
\sqrt{r^{-d}NT}+NLrT\right).
\]
Choosing $r\asymp(L^2NT)^{-1/(d+2)}$ balances the two terms and gives
$\widetilde O(L^{d/(d+2)}(NT)^{(d+1)/(d+2)})$. The adaptive algorithm below
recovers this worst-case balance while refining fewer cells when the reward
function and the separation constraint leave only a small collection of
plausible locations.

The freedom to choose a played point inside each cell matters near the
collision threshold. If every point in two radius-$r$ regions must be safe,
their centers need separation greater than $\rho+2r$.
The stability-barrier result (Theorem~\ref{thm:barrier}) constructs two
peaks just beyond the collision distance and, for $r<\rho/10$, proves a
per-round loss of $\Omega(\min\{1,Lr\})$ for this restriction. Choosing the played points
freely inside their cells retains both peaks whenever their true separation
is greater than $\rho$. Figure~\ref{fig:safe-region-dilemma} shows the
tradeoff.

\section{\OCZ{}}
\label{sec:algo}

We first describe a shared statistical process in which one controller sees
all rewards. Section~\ref{sec:toolbox} implements this process using the
agents' private feedback.

\paragraph{Adaptive partition.}
The algorithm maintains a dyadic tree whose active leaves partition $\X$. A
node $v$ represents a cube $C(v)$ of diameter $r(v)$. Every sample taken in
$C(v)$ updates $v$ and its existing ancestors. Thus observations collected
before a split remain available to the children through their parent.

For a node $u$, let $n(u)$ be its sample count and $\hat\mu(u)$ its sample
average. Set $B=NT$,
$\rad(n)=\sqrt{8\log(2B^3)/n}$, and
\begin{equation}
\label{eq:index}
U(u)=
\begin{cases}
\hat\mu(u)+\rad(n(u))+2Lr(u),&n(u)\ge1,\\
1+2Lr(u),&n(u)=0.
\end{cases}
\end{equation}
The confidence radius accounts for sampling error, and the term $2Lr(u)$
accounts for reward variation within the cell. An active leaf $v$ uses
\[
\bar U(v):=\min_{u\supseteq v}U(u),
\]
so a newly created leaf inherits every upper bound already established along
its ancestor path.

\paragraph{Optimistic placement.}
Let $\cA$ be the active leaves. At the start of an episode the algorithm solves
\begin{equation}
\label{eq:selection}
\sup_{\substack{v_1,\ldots,v_N\in\cA,\ y_j\in C(v_j)\\
\norm{y_i-y_j}>\rho}}
\sum_{j=1}^N\bar U(v_j).
\end{equation}
It returns cells and played points whose score is within
$\zeta=1/(NT)$ of the supremum. The selected points are pairwise separated,
so every play round in the episode supplies $N$ reward observations.

\begin{assumption}[Configuration solver]
\label{ass:oracle}
There is a deterministic rule, common to all agents, that returns a feasible
choice in \eqref{eq:selection} whose score is at least the supremum minus
$\zeta$.
\end{assumption}

The optimization in \eqref{eq:selection} is NP-hard for $d\ge2$, even when
the active cells are small and their scores are zero or one. This places
Assumption~\ref{ass:oracle} in the statement of our regret result.
Appendix~\ref{app:computation} proves the hardness result and analyzes a
polynomial-time greedy rule. With this rule, the bound of
Section~\ref{sec:complexity} holds for $\alpha$-regret, the regret against
$\alpha\OPT_{N,\rho}$ with $\alpha=(3^d+1)^{-1}$, after the profile is
defined from $\alpha$-near-optimal placements (Theorem~\ref{thm:alpha}).

\paragraph{Episodes and refinement.}
Every reward updates the statistical count $n(v)$ of its active cell and all
existing ancestors. Refinement uses a separate public count
$n_{\mathrm{ch}}(v)$. A sample advances this count only when its selected
cell is \emph{coarse} relative to the current placement:
\[
r(v_j)\ge \frac{1}{2N}\sum_i r(v_i).
\]
The selected cells, their multiplicities, and the number of repetitions are
public, so $n_{\mathrm{ch}}(v)$ is known to every agent and does not depend on
the observed rewards. A cell of diameter $r$ is split when its charged count
reaches
\[
n_{\mathrm{split}}(r)
=\left\lceil\frac{8\log(2B^3)}{L^2r^2}\right\rceil
\!.
\]
Because $n(v)\ge n_{\mathrm{ch}}(v)$, the cell's statistical radius is then at
most $Lr$. The episode lasts for the smallest positive number of repetitions that
brings at least one selected coarse cell to its threshold, accounting for
cells selected more than once. Thus every completed episode causes a split.
The coarse cells account for a constant fraction of the spatial uncertainty
of the placement. The rule allows a coarse exploratory cell to be paired
repeatedly with a small, well-estimated cell without forcing the smaller cell
to split at the same rate. Figure~\ref{fig:story}(d) shows the update and
split operations.

\begin{algorithm}[t]
\caption{\OCZ{} as a shared process.}
\label{alg:ocz}
\begin{algorithmic}[1]
\STATE Initialize the root cell.
\FOR{episodes $k=1,2,\ldots$}
\STATE Compute optimistic cells and legal played points using
\eqref{eq:selection}.
\STATE Repeat the selected points until a coarse selected cell reaches its
split threshold.
\STATE Update every played cell and its ancestors; update charged counts and
split cells at their thresholds.
\ENDFOR
\end{algorithmic}
\end{algorithm}

\paragraph{A two-agent example.}
Consider three narrow reward peaks at $a,b,c$ with heights $1,.95,.6$, where
$a$ and $b$ are within collision distance and $c$ is separated from both. At
a coarse resolution several cells cover each peak, and their upper bounds may
all be close to one. The solver compares legal pairs of cells, so it may
explore a cell near $b$ together with one near $c$, or a cell near $a$ with
one near $c$. Cells around $a$ and $b$ can be paired only through other
separated points inside them, and their incompatibility becomes explicit as
the cells shrink. If an episode pairs a cell of diameter $.1$ near $a$ with a
cell of diameter $.001$ near $c$, only the larger cell is coarse. It reaches
its split threshold first, and its children inherit the observations stored
at the parent. The best pair involving $b$ approaches $.95+.6$ and the pair
around $a$ and $c$ approaches $1+.6$, so fine-scale samples concentrate near
$a$ and $c$. The moderate peak at $c$ remains important because it is the
best legal companion of the highest peak.

\section{Configuration Gaps and Regret}
\label{sec:complexity}

For one agent, the gap of $x$ is the difference between the best mean reward
and $\mu(x)$. With several agents, we ask how close to optimal a strict
placement can be while using points that approach $x$. For $\epsilon\ge0$,
define
\begin{align}
\cC_\epsilon
  &:=\{X\in\cF_\rho:F_\mu(X)\ge\OPT_{N,\rho}-\epsilon\},\nonumber\\
\cP_\epsilon
  &:=\overline{\bigcup_{X\in\cC_\epsilon}\{x_1,\ldots,x_N\}},\nonumber\\
\dpack(x)&:=\inf\{\epsilon\ge0:x\in\cP_\epsilon\}.
\label{eq:configuration-gap}
\end{align}
The closure includes limits of strictly feasible placements whose separation
approaches $\rho$; here $\inf\emptyset=+\infty$. Thus $\dpack(x)$ is the
infimum of the $\epsilon$ values for which $x$ is a limit of locations
occurring in $\epsilon$-near-optimal strict placements.

Return to the three finite locations from Section~\ref{sec:construction}, and
suppose their true rewards are $1,.95,.6$. Let $a$ conflict with $b$, while
$c$ can accompany either. The optimal pair $(a,c)$ has reward $1.6$.
Thus $a$ and $c$ have configuration gap zero, while $b$ has gap $.05$. The
value $.6$ at $c$ is well below the value at $b$, but $c$ remains part of the
optimum because it can accompany $a$.

Let $N_r(A)$ be the smallest number of radius-$r$ Euclidean balls that cover
$A$.

\begin{definition}[Configuration covering profile]
\label{def:packgap}
For $r>0$, define
\[
H_\mu(r):=N_r(\cP_{48NLr}).
\]
\end{definition}

Every point in $\cP_{48NLr}$ has configuration gap at most $48NLr$. The factor
$NLr$ is the accuracy of an $N$-point placement whose selected cells have
diameter of order $r$. If $H_\mu(r)\le Cr^{-z}$, the locations relevant at scale
$r$ have the covering behavior of a $z$-dimensional set. Isolated
neighborhoods give $z=0$, a curve gives $z=1$, and the inclusion
$\cP_\epsilon\subseteq\X$ always gives $z\le d$. This profile can be loose on
flat instances; Appendix~\ref{app:examples} develops several examples and records this limitation.

When $N=1$, the configuration gap reduces to
$\max_x\mu(x)-\mu(x)$, so the definition covers the same near-optimal
locations that drive single-agent zooming. For several agents it also records
geometric compatibility. If the best placement consists of $N$ isolated
peaks with a fixed reward gap away from their neighborhoods, then sufficiently
small scales require only a constant number of balls and give $z=0$. If good
placements draw their points from a curve, the covering number grows like
$r^{-1}$ and gives $z=1$.

The projection can include locations with small individual reward. Suppose
one sharp peak supplies all positive reward and the remaining $N-1$ points
may be placed anywhere outside its collision ball. Every such location occurs
in an optimal placement, so the profile covers a full-dimensional region.
The corresponding bound uses $z=d$, even though learning this particular
reward function may be easier. The profile therefore measures the cells
certified by the general optimism argument. It gives instance-dependent rates
on separated peaks and low-dimensional families. Degenerate placements may
require a sharper analysis.

Let $\mathcal I_{\mathrm{play}}$ be the rounds spent playing the legal
placements selected by \OCZ{}, excluding rank assignment and the reporting
rounds described in Section~\ref{sec:toolbox}. We write
\[
\Reg_T^{\mathrm{play}}
:=
\E\!\left[
\sum_{t\in\mathcal I_{\mathrm{play}}}
\left(\OPT_{N,\rho}(\mu)-\sum_{j=1}^N\mu(X_t^{(j)})\right)
\right].
\]

\begin{theorem}[Regret bound for \OCZ{}]
\label{thm:ub}
Under Assumptions~\ref{ass:feasible} and~\ref{ass:oracle}, suppose
$C\ge1$, $z\in[0,d]$, and $H_\mu(r)\le Cr^{-z}$ for all $r\in(0,1]$. Define
\[
A_T:=
C^{\frac1{z+2}}L^{\frac z{z+2}}
(NT)^{\frac{z+1}{z+2}} .
\]
The play rounds and the full decentralized implementation satisfy
\begin{align*}
\Reg_T^{\mathrm{play}}&\le\widetilde O(A_T+NL E_T),\\
\Reg_T&\le\widetilde O\big(A_T+N(N+L)E_T+N^2\big),
\end{align*}
where
\[
E_T=\widetilde O\!\left(
C^{2/(z+2)}(L^2NT)^{z/(z+2)}+1\right)
\]
bounds the number of episodes. The additive terms are lower order when
\[
T\ge
C L^zN^{z+1}(N+L)^{z+2}\polylog(NT).
\]
\end{theorem}

\paragraph{Proof idea.}
On the concentration event, $\bar U(v)$ bounds the reward of every point in
$C(v)$. Fix $\eta>0$ and choose a strictly feasible placement whose value is
at least $\OPT_{N,\rho}-\eta$. Its cells and points form a feasible candidate
in \eqref{eq:selection}, so the selected score is at least
$\OPT_{N,\rho}-\eta-\zeta$. Letting $\eta$ decrease to zero gives the needed
optimism without assuming that the strict supremum is attained.

After the root is divided, every active leaf has a parent that reached its
split threshold. The upper bound inherited from that parent differs from the
reward at any point in the leaf by at most a constant times $Lr(v)$. Hence the
one-round regret of the selected placement is controlled by
$L\sum_jr(v_j)$. At least half of this sum belongs to the selected cells whose
diameters are at least half the average diameter. Assigning the placement regret to
these larger cells prevents a small, familiar companion cell from receiving
the charge generated by a large exploratory cell.

Consider one charged cell of diameter $r$ and its played point $y$. The selected
points form a legal placement, and the preceding width bound shows that this
placement is within $48NLr$ of optimal. It follows directly from the
definition that $y\in\cP_{48NLr}$. Thus every cell charged at scale $r$
intersects the set counted by $H_\mu(r)$. Active dyadic cells at one scale
have disjoint interiors, so a radius-$r$ cover of this set bounds their number
by $O_d(H_\mu(r))$.

Each such cell receives at most
$O(\log B/(Lr)^2)$ charged observations before it splits. Multiplying its
sample budget by the $O(Lr)$ regret charged to one observation gives
$O(\log B/(Lr))$ per cell at scale $r$. Summing this quantity over the
$O_d(H_\mu(r))$ cells and over the dyadic scales gives the play-regret bound.
The same count bounds the number of splits and episodes, which later controls
communication. Appendix~\ref{app:ub} supplies the concentration argument, the treatment of the root, and the full scale-by-scale sum.

The rate can be recovered from the usual grid balance. If
$H_\mu(r)\asymp Cr^{-z}$, learning all relevant cells to accuracy $Lr$
requires about $Cr^{-z}/(Lr)^2$ observations. Equating this quantity with the
available budget $NT$ gives
$r\asymp(C/(L^2NT))^{1/(z+2)}$. The residual error over all agent-rounds is
$NT\cdot Lr$, which yields the first term in Theorem~\ref{thm:ub}.

\begin{corollary}[Worst-case rate]
\label{cor:minimax-match}
Under Assumptions~\ref{ass:feasible} and~\ref{ass:oracle} and the long-horizon condition of Theorem~\ref{thm:ub} with $z=d$ and a dimension-dependent constant $C$, every
reward function satisfies
\[
\Reg_T
\le
\widetilde O\!\left(
L^{\frac d{d+2}}(NT)^{\frac{d+1}{d+2}}\right).
\]
\end{corollary}

This is total team regret. In the worst case, the average loss per
agent-round is
\[
\widetilde O\!\left(
L^{\frac d{d+2}}(NT)^{-\frac1{d+2}}\right).
\]
For comparison, $N$ agents that each learned the same function from only their
own $T$ samples would have a combined statistical term proportional to
$N T^{(d+1)/(d+2)}$. Pooling the observations replaces this by
$(NT)^{(d+1)/(d+2)}$, an improvement by a factor
$N^{1/(d+2)}$. The lower bound below shows that the pooled rate is the correct
worst-case scale even when the controller receives all observations directly.

\subsection{A centralized lower bound}
\label{sec:minimax}

To measure the statistical difficulty alone, consider a centralized
controller that chooses all $N$ points and observes every reward and collision
indicator. Any lower bound for this controller applies to the decentralized
agents.

\begin{theorem}[Global minimax lower bound]
\label{thm:lb}
There are constants $c_d,C_d>0$ depending only on $d$ such that, with
$\Lrho:=\min\{1,L\rho\}$, for all $\rho\le c_dN^{-1/d}$ and $T\ge1$, every
policy satisfies
\[
\begin{aligned}
\sup_{\mu\ L\text{-Lipschitz}}\Reg_T(\pi;\mu)
\ge c_d\min\!\Big\{&
L^{\frac d{d+2}}(NT)^{\frac{d+1}{d+2}},\\[-2pt]
&\Lrho NT\Big\}.
\end{aligned}
\]
The first expression applies whenever
\[
NT\ge C_d(L^{-2}\rho^{-(d+2)}\vee L^d).
\]
\end{theorem}

The construction divides part of the cube into $N$ separated blocks. In each
block it hides a reward bump of height $\epsilon$ at one of many candidate
locations. The bump radius is of order $\epsilon/L$ and is smaller than
$\rho/2$, so two agents searching the same bump would collide. The benchmark
places one agent at the rewarding location in every block.

The total number of candidate locations across all blocks is of order
$(L/\epsilon)^d$. Distinguishing a bump of height $\epsilon$ requires order
$\epsilon^{-2}$ observations at its possible locations. Even a centralized
controller has only $NT$ observations, so the hard scale is determined by
\[
(L/\epsilon)^d\epsilon^{-2}\asymp NT.
\]
This gives
$\epsilon\asymp L^{d/(d+2)}(NT)^{-1/(d+2)}$. Failing to locate the bumps costs
order $\epsilon$ over $NT$ agent-rounds, which yields the first expression in
Theorem~\ref{thm:lb}. The restrictions involving $\rho$ ensure that all
candidate supports fit and that the bumps remain deep enough to distinguish.
For this long-horizon branch, the lower bound matches
Corollary~\ref{cor:minimax-match} up to logarithmic factors. The proof and
additional lower bounds for restricted geometric classes appear in Appendix~\ref{app:lb}.

The exponent in the instance-dependent bound is also sharp at the class
level. For every integer $z\in\{1,\ldots,d\}$, Appendix~\ref{app:zlb} constructs instances with projected dimension at most $z$ and profile
constant polynomial in $N$. Its conditions include $L\le N^{1/d}$, sparse
geometry, and a long horizon. When
$N\le c_d\rho^{-z}$, every policy, including a centralized one, incurs
\[
\Omega_d\!\left(
L^{\frac z{z+2}}(NT)^{\frac{z+1}{z+2}}
\right).
\]
This matches the dependence on $L$ and $T$ in Theorem~\ref{thm:ub}; it does
not claim a pointwise match of the profile constant and does not cover
$z=0$ or noninteger $z$.

\section{Decentralized Implementation}
\label{sec:toolbox}

The shared process above uses all observations after each episode. The agents
reproduce it in two stages. First they run musical chairs on a public ordered
set of $N$ separated points. An unassigned agent samples points from this set
with its private randomness until it experiences a collision-free round, after which the point's public
index becomes its rank
\citep{rosenski2016multi,amitrege2026multiplayer_lipschitz}. Ranks assign the
$N$ played points and determine the communication schedule.

At the end of an episode, every agent clips its reward sum to $[-B^2,B^2]$,
rounds it to a multiple of $B^{-2}$, and encodes it in $O(\log B)$ bits. The
rounding moves any stored mean by at most $B^{-1}$, which the confidence
radius absorbs. To send one bit, a receiver waits at a public
meeting point. The sender moves to the same point for bit one and to a
separated point for bit zero. The receiver's collision indicator recovers the
bit exactly. Several disjoint sender-receiver pairs communicate in parallel
at separated meeting points. A scheduled sequence of these transmissions
gives every agent every report.

All agents then possess the same transcript and apply the same deterministic
updates to their trees. They also run the same configuration solver with the
same tie-breaking rule. Rank $j$ plays the $j$th point returned by that rule,
so the joint action is executed simultaneously. Coordinates and tree
descriptions need no transmission because they are deterministic functions of
the shared transcript.

The length of an episode is determined from public split counters before its
first play round. During the episode, an agent stores its private reward sum
without using that sum to change its actions. Every agent therefore reaches
the reporting phase at the same time. Counts and quantized reward sums are
sufficient to update all selected cells and their ancestors, after which the
agents again have identical states. This batching turns many reward
observations into one synchronization event.

An episode ends when a selected coarse cell's charged counter reaches its split
threshold, and an episode cut short by the horizon needs no report. The
cell-counting argument in Theorem~\ref{thm:ub} bounds the number $E_T$ of
episodes. Up to logarithmic factors, rank assignment
contributes $N^2$, reward reports contribute $N^2E_T$, and the lower-order
play-regret term contributes $NL E_T$.
Appendices~\ref{app:ck} and~\ref{app:toolbox} give the protocols, and Appendix~\ref{app:ub} gives the complete accounting.

\section{Related Work}
\label{sec:related}

Uniform discretization and adaptive refinement are standard approaches to
continuum-armed and Lipschitz bandits
\citep{agrawal1995continuum,kleinberg2004nearly,Kleinberg,bubeck2011xarmed,
slivkins2019introduction}, with extensions to contexts
\citep{slivkins2011contextual_full}, instance-dependent rates
\citep{magureanu2014lipschitz,potfer2026instance}, and unknown smoothness
\citep{bubeck2011lipschitz_noconstant,locatelli2018adaptivity}. Our
cell-level confidence bounds follow this line. Lipschitz and non-stationary
bandits have also been studied under incentivized exploration
\citep{chakraborty2025incentivized,chakraborty2024incentivized}. In bandits on
dynamic graphs, the learner's feasible actions depend on its position and on
edges that change over time
\citep{chakraborty2026flickering,chakraborty2026learning}; in our model the
constraint couples the positions of different agents. Selecting several cells
with individual feedback relates to combinatorial semi-bandits
\citep{chen2013combinatorial,kveton2015tight,nika2020adaptive}, where an
offline routine combines reward estimates into an action, and pooling
observations across agents relates to collaborative and federated bandits
\citep{tao2019collaborative,li2024federated}, where agents do not interfere.

Finite-armed multiplayer bandits use collisions both as feedback and as a
communication signal
\citep{rosenski2016multi,besson2018multi,boursier2019sic,wang2020optimal};
\citet{boursier2020survey} survey this literature. Later work removes
collision sensing \citep{shi2020no_sensing,lugosi2022multiplayer} and lets
arm means differ across players
\citep{mehrabian2020practical,shi2021heterogeneous,mirfakhar2025heterogeneous}.
In our model a collision is caused by proximity in a continuous space, and the
agents must maintain a reward-dependent partition in addition to choosing
distinct actions. Our earlier work \citep{amitrege2026multiplayer_lipschitz}
uses a fixed public partition and, for distance-based collisions, assigns
agents to safe balls of radius $r$ whose centers are more than $\rho+2r$
apart, with regret measured against the best assignment to those balls. Theorem~\ref{thm:barrier}
shows that for $r<\rho/10$ this restricted optimum can fall below
$\OPT_{N,\rho}$ by $\Omega(\min\{1,Lr\})$ per round. \OCZ{} selects points
inside adaptive cells, so the minimum separation can approach $\rho$.
\citet{chang2025multiplayer_lipschitz} study players with asymmetric
information in metric spaces, without geometric interference.

Payoff-based learning in continuous games studies equilibria of smooth
utilities \citep{bravo2018bandit,marden2012state}, and adaptive sensor
placement \citep{grant2019adaptive} and multi-robot coverage with learning
\citep{prajapat2022near} choose several sensing locations in a continuum.
In these models no observation is lost to a
collision. The placement step is a maximum-weight independent set problem in
a geometric intersection graph, for which approximation schemes are known
when the candidate points are given in advance
\citep{hochbaum1985approximation,erlebach2005polynomial}.
Appendix~\ref{app:related} gives a longer comparison.

\section{Discussion}
\label{sec:discussion}

\OCZ{} assigns two roles to its continuous action: cells carry reward
estimates, and the points selected inside them certify that the joint action
is legal. The partition can therefore adapt to the reward function without
extra separation at the collision boundary. Each observation updates a cell
in the original $d$-dimensional space, and configuration gaps keep the
relevant dimension at most $d$ even though an action contains $N$ points. In the sparse, long-horizon regime, the regret rate
matches a centralized lower bound, and anonymous agents reproduce the shared
process through intentional collisions at lower-order cost.
Appendix~\ref{app:experiments} illustrates the stability barrier and the
coordination cost numerically.

The results have limits. The rate assumes an exact placement solver, but exact
placement is NP-hard; the greedy rule guarantees only $\alpha$-regret, and
$\alpha=(3^d+1)^{-1}$ shrinks with the dimension. The extension condition
excludes crowded domains, where parking surplus agents can be optimal. The
coordination terms are lower order only for long horizons, and the
configuration profile can be loose on flat instances. The model assumes exact
coordinates, movement, synchronization, and collision sensing, and a reward
function shared by all agents; relaxing any of them would change the
algorithm, and some would also change the benchmark.

\onecolumn
\appendix
\numberwithin{equation}{section}
\renewcommand{\thefigure}{\thesection.\arabic{figure}}
\renewcommand{\thetable}{\thesection.\arabic{table}}
\setcounter{figure}{0}
\setcounter{table}{0}
\providecommand{\EqComment}[1]{&&\quad\text{\footnotesize (#1)}}
\providecommand{\stephead}[1]{\par\smallskip\noindent\textbf{#1}\ \ignorespaces}
\makeatletter
\@ifundefined{claim}{\newtheorem*{claim}{Claim}}{}
\makeatother

\section*{Appendix Overview}
Appendix~\ref{app:benchmark} proves the results about the one-round benchmark
and regions separated in advance. Appendix~\ref{app:lb} proves the lower
bounds for a centralized learner. Appendix~\ref{app:examples} works through
several examples of the relevant-location count. Appendix~\ref{app:ck}
describes what agents must already know before they can meet at the same point,
and Appendix~\ref{app:toolbox} gives the collision-based messaging protocol.
Appendix~\ref{app:ub} specifies \OCZ{} fully and proves its regret bound.
Appendix~\ref{app:zlb} gives lower bounds for classes with a specified
dimension. Appendix~\ref{app:computation} proves that finding the best current
placement is hard and analyzes a polynomial-time greedy alternative.
Appendix~\ref{app:related} gives a longer comparison with prior work.
Finally, Appendix~\ref{app:experiments} reports numerical experiments
illustrating the stability barrier and the lower-order coordination cost.

Throughout the appendix, $c,c',c_1,c_2,\dots$ denote positive constants that may depend only on the dimension $d$ and may change from line to line; $B:=NT$; and $\log$ denotes natural logarithm. We write $\cF_\rho$ for the strictly feasible configurations and $\overline{\cF_\rho}$ for the closure of $\cF_\rho$ in $\X^N$.

\section{Benchmark Completion and Fixed Safe Regions}
\label{app:benchmark}

\subsection{Proof of the exact benchmark}

For $0\le m\le N$, let $\cF_{\rho,m}$ be the set of strict
$\rho$-separated $m$-tuples and define
\begin{align}
\label{eq:opt}
\OPT_{m,\rho}(\mu)
  &:=\sup_{(x_1,\dots,x_m)\in\cF_{\rho,m}}
      \sum_{j=1}^m\mu(x_j),\\
\OPT_{\le N,\rho}(\mu)
  &:=\max_{0\le m\le N}\OPT_{m,\rho}(\mu),
\end{align}
with $\OPT_{0,\rho}:=0$ and $\sup\emptyset:=-\infty$.

\begin{proof}[Proof of Theorem~\ref{thm:survivor}]
Fix a joint action and let $S$ be the locations of its noncolliding agents.
These locations form a strict packing and earn exactly
$\sum_{x\in S}\mu(x)$. If a collision occurs, at least two agents collide,
so $|S|\le N-2$. The location of any colliding agent is more than $\rho$
from every noncolliding agent and therefore parks $S$.

Conversely, every strict $N$-packing can be played without collisions. Given
a parkable $m$-packing with $m\le N-2$, place one agent at each point of the
packing and co-locate all remaining agents at a parking point. The latter
agents collide with one another, while the $m$ separated agents receive their
rewards.
\end{proof}

The extension condition (Assumption~\ref{ass:feasible}) is needed because the second term
in Theorem~\ref{thm:survivor} can be larger than the first. For example, take
$\X=[0,1]$, $N=3$, $\rho=0.4$, and
\[
\mu(x)=(1-200|x-0.205|)_+.
\]
Its support is $(0.2,0.21)$. A strictly $0.4$-separated sorted triple
$x_1<x_2<x_3$ satisfies $x_3>x_1+0.8$, hence $x_1<0.2$. Its middle and
largest coordinates cannot lie in $(0.2,0.21)$ either: $x_2<0.21$ would force
$x_1<x_2-0.4<0$, while $x_3<0.21$ is impossible. Thus every feasible triple
has value zero. The joint action $(0.205,0.8,0.8)$ gives reward one to its
first agent while the other two agents collide.

\subsection{Strict packings and attainment}

\begin{lemma}[Attainment]
\label{lem:attain}
If $\cF_\rho\ne\emptyset$, the supremum in \eqref{eq:opt} for $m=N$ equals the maximum of $F_\mu(X)=\sum_j\mu(x_j)$ over the closure $\overline{\cF_\rho}\subseteq\X^N$, and that maximum is attained.
\end{lemma}

\begin{proof}
The map $F_\mu$ is continuous on compact $\X^N$. For any subset $S$ of a metric space and any continuous $f$,
\begin{align*}
\sup_S f\ &=\ \sup_{\overline S}f:
\end{align*}
one inequality follows from $S\subseteq\overline S$, and the other by approximating each point of $\overline S$ with a sequence from $S$ and using continuity. Apply this with $S=\cF_\rho$. Its closure is compact, so Weierstrass gives attainment there.
\end{proof}

\begin{remark}[Closure is not weak feasibility]
\label{rem:closure-vs-weak}
Writing $W_\rho:=\{X:\norm{x_i-x_j}\ge\rho\}$, one always has $\overline{\cF_\rho}\subseteq W_\rho$, but equality can fail. For $\X=[0,1]$, $N=3$, and $\rho=1/2$, $W_\rho$ contains the permutations of $(0,1/2,1)$ while $\cF_\rho=\emptyset$. This is why the projected sets in \eqref{eq:configuration-gap} are built from strict near-optimal configurations and only then closed.
\end{remark}

\subsection{Proof of the benchmark-completion theorem}

\begin{lemma}[Sparse completion implies $N$-completability]
\label{lem:completion}
If $3^dN<M(\X,\rho)$, then every strictly $\rho$-separated set of cardinality less than $N$ can be extended to a strictly $\rho$-separated $N$-point set.
\end{lemma}

\begin{proof}
Fix a strictly separated set $S$ with $|S|<N$, and let $Q$ be a strictly $\rho$-separated set of cardinality $M(\X,\rho)$. For any $s\in S$, at most $3^d$ points of $Q$ lie within distance $\rho$ of $s$: the open balls of radius $\rho/2$ around those points have disjoint interiors and lie inside $B(s,3\rho/2)$, so a volume comparison gives $3^d$. Hence all points of $S$ exclude at most
\[
3^d|S|<3^dN<M(\X,\rho)=|Q|
\]
points of $Q$. Some $q\in Q$ is farther than $\rho$ from every point of $S$, so $S\cup\{q\}$ is strictly separated. Iterate until its cardinality is $N$.
\end{proof}

\begin{proof}[Proof of Theorem~\ref{thm:benchmark}]
Any strictly feasible $N$-tuple is collision-free, so $\Vcol\ge\OPT_{N,\rho}$.

For the reverse inequality under the completion property, fix an arbitrary joint action $(x_1,\ldots,x_N)$ and let
\[
G:=\{j:\norm{x_j-x_k}>\rho\ \text{for every }k\ne j\}
\]
be its noncolliding survivors. The set $\{x_j:j\in G\}$ is strictly $\rho$-separated. Complete it to an $N$-point packing. Since $\mu\ge0$, the value of the completion is at least $\sum_{j\in G}\mu(x_j)$, which is exactly the expected reward of the original joint action. The completion has value at most $\OPT_{N,\rho}$. Taking the supremum over joint actions gives $\Vcol\le\OPT_{N,\rho}$. Lemma~\ref{lem:completion} proves the stated sufficient condition.

\end{proof}

\subsection{Comparing safe regions with the packing benchmark}

For $r\ge0$, define the best reward attainable from radius-$r$ regions whose
centers provide a uniform collision buffer:
\begin{equation}
\label{eq:safe-opt}
\Vsafe(r;\mu):=
\max_{0\le m\le N}
\sup_{\substack{c_1,\ldots,c_m\in\X\\
\norm{c_i-c_j}>\rho+2r}}
\sum_{i=1}^m\sup_{x\in B(c_i,r)\cap\X}\mu(x).
\end{equation}
Call a policy $r$-safe if, whenever an agent receives reward, its played point
can be assigned to one of a collection of regions appearing in
\eqref{eq:safe-opt}.

\begin{theorem}[Fixed regions can cause linear regret]
\label{thm:barrier}
(a) Every $r$-safe policy has expected reward at most $\Vsafe(r;\mu)$ per
round. Under Assumption~\ref{ass:feasible}, its regret is at least
$T(\OPT_{N,\rho}-\Vsafe(r;\mu))$.

(b) There is $c_d>0$ such that for every
$\rho\in(0,\tfrac14)$, $r\in(0,\tfrac\rho{10})$, $L>0$, and
$2\le N\le c_d\rho^{-d}$, some $L$-Lipschitz reward function satisfies
\[
\OPT_{N,\rho}(\mu)-\Vsafe(r;\mu)
\ge\frac1{100}\min\{1,Lr\}.
\]
\end{theorem}

\begin{lemma}[Safe-region comparison]
\label{lem:sandwich}
For every $r\ge0$,
\[
\OPT_{\le N,\rho+2r}(\mu)\le\Vsafe(r;\mu)\le\OPT_{\le N,\rho}(\mu).
\]
If the system is $N$-completable, then $\Vsafe(0;\mu)=\OPT_{N,\rho}(\mu)$. If
$r>0$ and an optimal configuration in $\overline{\cF_\rho}$ has all
separations at least $\rho+4r$, then
$\Vsafe(r;\mu)=\OPT_{N,\rho}(\mu)$ in the completion regime.
\end{lemma}

\begin{proof}
For the lower inequality, any strictly $(\rho+2r)$-separated tuple can be used as the safe centers, and each center belongs to its own radius-$r$ ball.

For the upper inequality, fix $m$ safe centers and $\eta>0$. In each ball choose $y_i$ with
\[
\mu(y_i)\ge\sup_{B(c_i,r)\cap\X}\mu-\eta.
\]
Then
\[
\norm{y_i-y_j}\ge\norm{c_i-c_j}-\norm{y_i-c_i}-\norm{y_j-c_j}>\rho,
\]
so the $y_i$ form a strictly $\rho$-separated $m$-tuple. Its value is at most $\OPT_{\le N,\rho}$; let $\eta\downarrow0$ and take the supremum over centers. Under the completion property, nonnegative rewards imply $\OPT_{\le N,\rho}=\OPT_{N,\rho}$, proving the $r=0$ statement.

For the final claim, use the well-separated optimal points themselves as
centers. Every pair of points chosen from their radius-$r$ balls remains more
than $\rho$ apart, and the balls contain the optimal points. Hence
$\Vsafe(r;\mu)\ge\OPT_{N,\rho}$; the preceding upper bound gives equality.
\end{proof}

\subsection{Proof of the loss from fixed safe regions}

\begin{proof}[Proof of Theorem~\ref{thm:barrier}(a)]
Fix a realized round of an $r$-safe-ball policy and its noncolliding agents $G$. By definition there are centers $(c_j)_{j\in G}$, pairwise more than $\rho+2r$ apart, with $X^{(j)}\in B(c_j,r)$. Conditional on the actions,
\[
\sum_{j=1}^N\E[R^{(j)}\mid X]
=\sum_{j\in G}\mu(X^{(j)})
\le\sum_{j\in G}\sup_{x\in B(c_j,r)\cap\X}\mu(x)
\le\Vsafe(r;\mu).
\]
Take expectations and sum over $T$ rounds. The sandwich is Lemma~\ref{lem:sandwich}; under the completion property Theorem~\ref{thm:benchmark} identifies the regret benchmark with $\OPT_{N,\rho}$.
\end{proof}

\begin{proof}[Proof of Theorem~\ref{thm:barrier}(b)]
Take $c_d=24^{-d}$ and set
\[
s:=\frac r{100},\qquad
\Delta:=\min\!\left\{1,\frac{Lr}{100}\right\},\qquad
w:=\frac\Delta L\le\frac r{100}.
\]
Put the two peaks at the corner and along its first edge,
\[
a:=0,\qquad b:=(\rho+s)e_1,
\]
and define the maximum of two radial cones
\[
\mu(x):=\max\{0,\Delta-L\norm{x-a}\}\ \vee\ \max\{0,\Delta-L\norm{x-b}\}.
\]
Because $\rho<1/4$ and $s<1/400$, both peaks lie in $\X$. The function is $L$-Lipschitz, takes values in $[0,1]$, and is positive only in $B^\circ(a,w)\cup B^\circ(b,w)$.

\stephead{The exact packing earns both peaks.}
The peaks are strictly feasible because $\norm{a-b}=\rho+s>\rho$. We complete them with zero-reward points. Let
\[
Q:=(2\rho\Z)^d\cap[0,1]^d.
\]
It has $|Q|\ge(2\rho)^{-d}$ points, pairwise at distance at least $2\rho$. At most $2^d$ grid points lie within distance $\rho$ of either peak: radius-$\rho$ balls around such grid points have disjoint interiors and fit inside a radius-$2\rho$ ball about the peak. Discarding at most $2^{d+1}$ points leaves at least
\[
|Q|-2^{d+1}\ge12^dN-2^{d+1}\ge N-2
\]
survivors, where $N\le24^{-d}\rho^{-d}$. Choose any $N-2$ of them. Together with $a,b$ they form a strict $N$-packing, so
\[
\OPT_{N,\rho}(\mu)\ge2\Delta.
\]

\stephead{No pair of safe balls reaches both supports.}
Suppose a radius-$r$ safe ball centered at $c_a$ has positive supremum on the cone at $a$. Compactness and continuity give a positive-reward point in the ball, hence
\[
\norm{c_a-a}<r+w=:R\le1.01r.
\]
The analogous conclusion holds for a center $c_b$ whose ball reaches the cone at $b$.

Two distinct safe balls cannot reach the same cone, since their centers would be less than $2R\le2.02r<\rho+2r$ apart. They also cannot reach different cones. Write $c_a=u$ and $c_b=b+v$, with $\norm{u},\norm{v}<R$. Because both centers lie in the cube and $a,b$ have zero coordinates $2,\ldots,d$, the perpendicular vectors $u_\perp,v_\perp$ are coordinatewise nonnegative. Moreover the first-coordinate difference is positive because $\rho+s-2R>0$. Therefore
\begin{align*}
\norm{c_b-c_a}^2
&=(\rho+s+v_1-u_1)^2+\norm{v_\perp-u_\perp}^2\\
&\le(\rho+s+R)^2+\norm{v_\perp}^2+\norm{u_\perp}^2\\
&\le(\rho+1.02r)^2+2(1.01r)^2\\
&<(\rho+2r)^2.
\end{align*}
This contradicts the required center separation. Thus at most one safe ball has positive value, and
\[
\Vsafe(r;\mu)\le\Delta.
\]

Combining the two values,
\[
\OPT_{N,\rho}(\mu)-\Vsafe(r;\mu)\ge\Delta
=\min\!\left\{1,\frac{Lr}{100}\right\}
\ge\frac1{100}\min\{1,Lr\}.
\]
Finally, the same grid lower bound gives $3^dN<M(\X,\rho)$ under the chosen $c_d$, so Theorem~\ref{thm:benchmark} identifies the collision benchmark with $\OPT_{N,\rho}$ on this instance.
\end{proof}

\section{Centralized Lower Bounds}
\label{app:lb}

The global minimax theorem and the construction with one sample per region follow the same template: a family of instances indexed by needle positions $\theta$, an information bound tied to a sample budget, and a change of measure relative to environments without needles. The budget enters in two different ways, and we prepare one lemma for each. In the first construction, every region has diameter $\rho$ and therefore receives at most one informative sample per round under every environment. A separate null environment for each region then suffices (Lemma~\ref{lem:needle}). In the global theorem, and again in Theorem~\ref{thm:zlb}, we control only the total budget $NT$. The argument uses a product prior with an \emph{empty symbol}, which makes every comparison for an individual block a conditioning of the same mixture measure. Lemma~\ref{lem:needle-prior} gives the result, and Remark~\ref{rem:empty-symbol} explains the role of the empty symbol.

Throughout this appendix, needle \emph{supports} are open balls $B^\circ(q,w):=\{x:\norm{x-q}<w\}$, on which the corresponding cone $(\eps-\tfrac L2\norm{x-q})_+$ of height $\eps=\tfrac L2 w$ is strictly positive; sites at pairwise distance $\ge2w$ therefore have pairwise \emph{disjoint} supports, and any two points of one support are at distance $<2w$.

We prove every lower bound for a \emph{centralized} controller that chooses the
full joint action $(X^{(1)}_t,\dots,X^{(N)}_t)$ and observes all $N$ feedback
pairs $(\Col^{(j)}_t,R^{(j)}_t)$. This controller has at least as much
information as the decentralized agents, so its lower bounds apply to them as
well. We use $\mathcal{N}(0,1)$ reward noise, which satisfies the model's
$1$-sub-Gaussian assumption.

\begin{lemma}[Needle detection with budgeted samples]
\label{lem:needle}
Fix $K\ge2$ disjoint measurable sets $A_1,\dots,A_K\subseteq\X$ and $\eps\in(0,1]$. Consider environments $\{\nu_\theta\}_{\theta\in[K]}$ and a null $\nu_0$ such that: under any environment, at each round the controller's observation is a vector of rewards-and-flags whose joint law, conditionally on the actions, differs between $\nu_\theta$ and $\nu_0$ only in the Gaussian mean of samples taken at points of $A_\theta$, and there by at most $\eps$. Let $H_\theta$ be the number of rounds in which at least one \emph{informative} sample lands in $A_\theta$, and $n_\theta$ the total number of informative samples landing in $A_\theta$ over the horizon. Then
\begin{align*}
\frac1K\sum_{\theta=1}^K\E_{\nu_\theta}[H_\theta]
  \ \le\ \frac1K\sum_{\theta}\E_{\nu_0}[H_\theta]
       \ +\ T\,\eps\,\sqrt{\frac{\sum_\theta\E_{\nu_0}[n_\theta]}{2K}} .
\end{align*}
In particular, suppose $\sum_\theta n_\theta\le n_{\max}$ almost surely under $\nu_0$. For example, $n_{\max}=T$ when at most one informative sample per round can land in $\bigcup_\theta A_\theta$. Using also $H_\theta\le n_\theta$ pathwise for the first term,
\begin{align*}
\frac1K\sum_{\theta}\E_{\nu_\theta}[H_\theta]
  \ \le\ \frac{n_{\max}}K+T\eps\sqrt{\frac{n_{\max}}{2K}} .
\end{align*}
\end{lemma}

\begin{proof}

\stephead{Per-needle KL bound.}
Fix $\theta$, and let $\PP_\theta,\PP_0$ denote the transcript laws under $\nu_\theta$ and $\nu_0$. Conditionally on the actions, the two transcript distributions differ only in the means of the Gaussian rewards from informative samples in $A_\theta$, and those means differ by at most $\eps$. Each such sample contributes at most $\eps^2/2$ to the divergence, which is the KL divergence between two unit-variance Gaussians whose means differ by at most $\eps$. Hence the chain rule for KL over rounds gives
\begin{align*}
\mathrm{KL}(\PP_0,\PP_\theta)\ \le\ \E_{\nu_0}[n_\theta]\cdot\frac{\eps^2}{2} .
\end{align*}

\stephead{Pinsker step.}
Since $0\le H_\theta\le T$, the count $H_\theta$ is a $[0,T]$-bounded functional of the transcript, so
\begin{align*}
\E_{\nu_\theta}[H_\theta]-\E_{\nu_0}[H_\theta]
  &\le T\cdot\mathrm{TV}(\PP_0,\PP_\theta)
     \EqComment{$H_\theta\in[0,T]$}\\
  &\le T\sqrt{\tfrac12\mathrm{KL}(\PP_0,\PP_\theta)}
     \EqComment{Pinsker's inequality}\\
  &\le \frac{T\eps}{2}\sqrt{\E_{\nu_0}[n_\theta]}
     \EqComment{KL bound above}\\
  &\le T\eps\sqrt{\E_{\nu_0}[n_\theta]/2} .
     \EqComment{$\tfrac12\sqrt{a}=\sqrt{a/4}\le\sqrt{a/2}$}
\end{align*}

\stephead{Averaging over $\theta$.}
Average this bound over $\theta\in[K]$ and apply Jensen's inequality to the concave square root:
\begin{align*}
\frac1K\sum_\theta\E_{\nu_\theta}[H_\theta]
  &\le \frac1K\sum_\theta\E_{\nu_0}[H_\theta]
       +T\eps\sqrt{\frac{1}{2K}\cdot\frac{\sum_\theta\E_{\nu_0}[n_\theta]}{K}}\cdot\sqrt{K}
     \EqComment{average of the Pinsker bound; Jensen on $\sqrt{\cdot}$}\\
  &= \frac1K\sum_\theta\E_{\nu_0}[H_\theta]
       +T\eps\sqrt{\frac{\sum_\theta\E_{\nu_0}[n_\theta]}{2K}} ,
     \EqComment{$\sqrt{\tfrac{1}{2K}\cdot\tfrac{\sum_\theta\E_{\nu_0}[n_\theta]}{K}}\cdot\sqrt{K}=\sqrt{\tfrac{\sum_\theta\E_{\nu_0}[n_\theta]}{2K}}$}
\end{align*}
which is the first claim.

\stephead{Specialization.}
Suppose $\sum_\theta n_\theta\le n_{\max}$ almost surely under $\nu_0$. Bound the first term using $H_\theta\le n_\theta$ pathwise:
\begin{align*}
\frac1K\sum_\theta\E_{\nu_0}[H_\theta]
  &= \frac1K\,\E_{\nu_0}\Big[\sum_\theta H_\theta\Big]
     \EqComment{linearity of expectation}\\
  &\le \frac1K\,\E_{\nu_0}\Big[\sum_\theta n_\theta\Big]
     \EqComment{$H_\theta\le n_\theta$ pathwise}\\
  &\le \frac{n_{\max}}K .
     \EqComment{$\sum_\theta n_\theta\le n_{\max}$}
\end{align*}
For the radicand, $\sum_\theta\E_{\nu_0}[n_\theta]=\E_{\nu_0}\big[\sum_\theta n_\theta\big]\le n_{\max}$, whence $T\eps\sqrt{\sum_\theta\E_{\nu_0}[n_\theta]/(2K)}\le T\eps\sqrt{n_{\max}/(2K)}$. Substituting both bounds into the first claim gives the specialized form.
\end{proof}

\begin{lemma}[Planted needles under a product prior]
\label{lem:needle-prior}
Fix $J\ge1$ blocks and, for each $i\in[J]$, $K\ge2$ candidate sets $\{A_{i,m}\}_{m\in[K]}$, all $JK$ sets pairwise disjoint and measurable, and $\eps\in(0,1]$. Consider environments $\{\nu_\theta\}_{\theta\in\Theta}$, $\Theta:=(\{0\}\cup[K])^J$, such that for every $i\in[J]$, $m\in[K]$, and $\theta_{-i}$, the transcript laws under $\nu_{(0,\theta_{-i})}$ and $\nu_{(m,\theta_{-i})}$ differ, conditionally on the actions, only in the Gaussian means of informative samples landing in $A_{i,m}$, and there by at most $\eps$. Draw $\theta\sim\pi:=\bigotimes_{i}\pi_i$ with $\pi_i(\{0\})=\tfrac12$ and $\pi_i(\{m\})=\tfrac1{2K}$ for $m\in[K]$. Let $H_{i,m}$ (resp.\ $n_{i,m}$) denote the number of rounds with at least one informative sample in $A_{i,m}$ (resp.\ the total number of such samples), and $n_{(i)}:=\sum_{m\in[K]}n_{i,m}$. If $\sum_{i=1}^Jn_{(i)}\le n_{\mathrm{tot}}$ almost surely under every $\nu_\theta$, then
\begin{align*}
\sum_{i=1}^J\E_\pi\big[\1\{\theta_i\ne0\}\,H_{i,\theta_i}\big]
  \ \le\ \frac{n_{\mathrm{tot}}}{K}\ +\ \frac{T\eps}{4}\sqrt{\frac{2J\,n_{\mathrm{tot}}}{K}}\,,
\end{align*}
where $\E_\pi$ averages over both $\theta$ and the transcript.
\end{lemma}

\begin{proof}

\stephead{Joint mixture law and per-block conditionals.}
Let $\overline{\PP}$ be the joint law obtained by first drawing
$\theta\sim\pi$ and then drawing the transcript according to $\PP_\theta$.
Its transcript marginal is $\bar P:=\E_{\theta\sim\pi}[\PP_\theta]$.  For
$m\in\{0\}\cup[K]$, let
\begin{align*}
\bar P_{i,m}\ :=\ \mathcal L_{\overline{\PP}}(\text{transcript}\mid\theta_i=m)
\ =\ \E_{\theta_{-i}\sim\pi_{-i}}[\PP_{(m,\theta_{-i})}] ,
\end{align*}
the second equality because the prior is a product, so conditioning on $\theta_i=m$ leaves $\theta_{-i}\sim\pi_{-i}$. Write $a_i:=\E_{\bar P_{i,0}}[n_{(i)}]$.

The core of the argument is a per-block detection bound.

\begin{claim}[Per-block bound]
For every $i\in[J]$,
\begin{align*}
\frac1K\sum_{m=1}^K\E_{\bar P_{i,m}}[H_{i,m}]\ \le\ \frac{a_i}{K}+\frac{T\eps}2\sqrt{\frac{a_i}{K}} .
\end{align*}
\end{claim}

\begin{proof}[Proof of Claim]
Fix $i$ and $m\in[K]$. For every $\theta_{-i}$, exactly as in Lemma~\ref{lem:needle}, the KL chain rule over rounds gives
\begin{align*}
\mathrm{KL}\big(\PP_{(0,\theta_{-i})},\PP_{(m,\theta_{-i})}\big)\ \le\ \frac{\eps^2}2\,\E_{(0,\theta_{-i})}[n_{i,m}] .
\end{align*}
Since $\bar P_{i,0}$ and $\bar P_{i,m}$ are mixtures of these pairs under the \emph{common} weights $\pi_{-i}$,
\begin{align*}
\mathrm{KL}\big(\bar P_{i,0},\bar P_{i,m}\big)
  &\le \E_{\theta_{-i}\sim\pi_{-i}}\Big[\mathrm{KL}\big(\PP_{(0,\theta_{-i})},\PP_{(m,\theta_{-i})}\big)\Big]
     \EqComment{joint convexity of KL in both arguments}\\
  &\le \frac{\eps^2}2\,\E_{\bar P_{i,0}}[n_{i,m}] .
     \EqComment{per-$\theta_{-i}$ bound; $\bar P_{i,0}=\E_{\pi_{-i}}[\PP_{(0,\theta_{-i})}]$}
\end{align*}

Since $0\le H_{i,m}\le T$, Pinsker's inequality gives
\begin{align*}
\E_{\bar P_{i,m}}[H_{i,m}]-\E_{\bar P_{i,0}}[H_{i,m}]
  &\le T\cdot\mathrm{TV}\big(\bar P_{i,0},\bar P_{i,m}\big)
     \EqComment{$H_{i,m}\in[0,T]$}\\
  &\le T\sqrt{\tfrac12\mathrm{KL}\big(\bar P_{i,0},\bar P_{i,m}\big)}
     \EqComment{Pinsker's inequality}\\
  &\le \frac{T\eps}2\sqrt{\E_{\bar P_{i,0}}[n_{i,m}]} ,
     \EqComment{KL bound above}
\end{align*}
that is, $\E_{\bar P_{i,m}}[H_{i,m}]\le\E_{\bar P_{i,0}}[H_{i,m}]+\frac{T\eps}2\sqrt{\E_{\bar P_{i,0}}[n_{i,m}]}$.

Average over $m\in[K]$, using $\sum_mH_{i,m}\le\sum_mn_{i,m}=n_{(i)}$ pathwise for the first terms and Jensen's inequality (concavity of $\sqrt{\cdot}$) for the second:
\begin{align*}
\frac1K\sum_{m=1}^K\E_{\bar P_{i,m}}[H_{i,m}]
  &\le \frac1K\,\E_{\bar P_{i,0}}\Big[\sum_{m}H_{i,m}\Big]
       +\frac{T\eps}2\cdot\frac1K\sum_{m}\sqrt{\E_{\bar P_{i,0}}[n_{i,m}]}
     \EqComment{average of the per-$m$ bound}\\
  &\le \frac1K\,\E_{\bar P_{i,0}}[n_{(i)}]
       +\frac{T\eps}2\sqrt{\frac1K\sum_{m}\E_{\bar P_{i,0}}[n_{i,m}]}
     \EqComment{$\sum_mH_{i,m}\le n_{(i)}$; Jensen on $\sqrt{\cdot}$}\\
  &= \frac{a_i}{K}+\frac{T\eps}2\sqrt{\frac{a_i}{K}} .
     \EqComment{$\sum_m\E_{\bar P_{i,0}}[n_{i,m}]=a_i$}
\end{align*}
\end{proof}

\stephead{Two consequences of the common mixture.}
First, since $\pi_i(\{m\})=\tfrac1{2K}$ for $m\in[K]$,
\begin{align*}
\E_\pi\big[\1\{\theta_i\ne0\}H_{i,\theta_i}\big]
  &= \sum_{m\in[K]}\pi_i(\{m\})\,\E_{\bar P_{i,m}}[H_{i,m}]
     \EqComment{condition on $\theta_i=m$}\\
  &= \frac12\cdot\frac1K\sum_{m}\E_{\bar P_{i,m}}[H_{i,m}] .
     \EqComment{$\pi_i(\{m\})=\tfrac1{2K}$}
\end{align*}

Second, the empty symbol makes each $a_i$ a conditional expectation under the same joint measure $\overline{\PP}$. Since $\overline{\PP}(\theta_i=0)=\tfrac12$ and $n_{(i)}\ge0$,
\begin{align*}
a_i\ =\ \E_{\overline{\PP}}\big[n_{(i)}\,\big|\,\theta_i=0\big]\ \le\ 2\,\E_{\overline{\PP}}\big[n_{(i)}\big] ,
\end{align*}
and therefore, summing over blocks,
\begin{align*}
\sum_{i=1}^Ja_i\ \le\ 2\,\E_{\overline{\PP}}\Big[\sum_{i}n_{(i)}\Big]\ \le\ 2\,n_{\mathrm{tot}} .
\end{align*}

\stephead{Summation and Cauchy--Schwarz.}
Combine the first identity above with the Claim, then apply Cauchy--Schwarz in
the form $\sum_i\sqrt{a_i}\le\sqrt{J\sum_ia_i}$:
\begin{align*}
\sum_{i=1}^J\E_\pi\big[\1\{\theta_i\ne0\}H_{i,\theta_i}\big]
  &= \frac12\cdot\frac1K\sum_{i=1}^J\sum_{m=1}^K\E_{\bar P_{i,m}}[H_{i,m}]
     \EqComment{first service, summed over $i$}\\
  &\le \frac12\sum_{i=1}^J\Big(\frac{a_i}K+\frac{T\eps}2\sqrt{\frac{a_i}K}\Big)
     \EqComment{per-block Claim}\\
  &= \frac{\sum_ia_i}{2K}+\frac{T\eps}4\sum_{i=1}^J\sqrt{\frac{a_i}K}
     \EqComment{regroup}\\
  &\le \frac{\sum_ia_i}{2K}+\frac{T\eps}{4}\sqrt{\frac{J\sum_ia_i}{K}}
     \EqComment{Cauchy--Schwarz, $\sum_i\sqrt{a_i}\le\sqrt{J\sum_ia_i}$}\\
  &\le \frac{n_{\mathrm{tot}}}K+\frac{T\eps}4\sqrt{\frac{2J\,n_{\mathrm{tot}}}K} .
     \EqComment{$\sum_ia_i\le2\,n_{\mathrm{tot}}$}
\end{align*}
This is the asserted bound.
\end{proof}

\begin{remark}[Role of the empty blocks]
\label{rem:empty-symbol}
The empty symbol lets us perform all sample accounting under one probability
measure. A direct argument would fix a block $i$, compare the true environment
with a null having no needle in block $i$, and then sum over $i$. The expected
sample count $\E[n_{(i)}]$ would be taken under a different null measure for
each block. Although $\sum_i n_{(i)}\le n_{\mathrm{tot}}$ holds pathwise, it
does not control this sum of expectations under different measures.

With the empty symbol, every null $\bar P_{i,0}$ is a conditional transcript
law of the same joint mixture $\overline{\PP}$. The inequality
\[
\E_{\overline{\PP}}[n_{(i)}\mid\theta_i=0]
\le2\,\E_{\overline{\PP}}[n_{(i)}]
\]
then restores pooled accounting at the price of a factor $2$.
Theorem~\ref{thm:lb-capacity} does not need this construction because it has
the pathwise bound $n_{(i)}\le T$ for each region.
\end{remark}

\subsection{Regions with at most one sample per round}
\label{app:lb-throughput}

\begin{theorem}[One sample per region]
\label{thm:lb-capacity}
There are constants $c_d,C_d>0$ depending only on $d$ such that, for all
$N\le c_d\rho^{-d}$ and
$T\ge C_d(L\rho)^{-2}\vee2$, there is a family whose reward is confined to
$N$ pairwise $4\rho$-separated regions of diameter at most $\rho$, and every
policy satisfies
\[
\sup_{\mu\in\mathrm{family}}\Reg_T(\pi;\mu)
\ge
c_dN\min\{1,L\rho\}^{\frac d{d+2}}T^{\frac{d+1}{d+2}}.
\]
\end{theorem}

We prove Theorem~\ref{thm:lb-capacity} first; its construction is also reused in the profile calculation following Theorem~\ref{thm:ub}. The global minimax theorem follows in Appendix~\ref{app:lb-global}.

\stephead{Construction.}
Let $R:=\rho/4$ and $\bar\eta:=\min\{1,LR\}$. Choose $N$ centers $u_1,\dots,u_N\in[\tfrac18,\tfrac78]^d$ with pairwise distances $\ge4\rho$; a rectangular grid of spacing $4\rho$ inside $[\tfrac18,\tfrac78]^d$ provides $\lfloor\tfrac{3}{16\rho}\rfloor^d\ge N$ such points provided $N\le c_d\rho^{-d}$ with $c_d:=(3/32)^d$ (we may assume $\rho\le3/32$, since otherwise the hypothesis $N\le c_d\rho^{-d}$ admits no $N\ge1$ and the statement is vacuous).

Define the \emph{regions} $\Omega_i:=B(u_i,2R)$ and note:
\begin{itemize}
\item any two points of the same $\Omega_i$ are within $4R=\rho$, hence \emph{always collide} if played simultaneously by two agents;
\item any two points in distinct regions are at distance $\ge4\rho-8R=2\rho>\rho$, hence \emph{never collide};
\item a point in $\Omega_i$ and a point outside all regions may or may not collide; this is immaterial below.
\end{itemize}

Let $\beta:=\bar\eta/2$ and define the base (plateau) function
\begin{align*}
g(x):=\beta\cdot\max\Big\{0,\ \min\Big\{1,\ 2-\frac{\dist(x,\{u_1,\dots,u_N\})}{R}\Big\}\Big\},
\end{align*}
so $g\equiv\beta$ on each $B(u_i,R)$, $g\equiv0$ outside $\bigcup_i\Omega_i$, and $g$ is $(\beta/R)$-Lipschitz with $\beta/R\le L/2$.

Fix $\eps\in(0,\beta/2]$ to be chosen and let $w:=2\eps/L$; note $w\le R/2$ always, since $\eps\le\beta/2\le LR/4$. Inside each $B(u_i,R/2)$ place $K$ needle sites $p_{i,1},\dots,p_{i,K}$ with pairwise distances $\ge2w$, so that their open supports $B^\circ(p_{i,\theta},w)$ are pairwise disjoint: for $K=2$ the two sites $u_i\pm\tfrac R2e_1$ always suffice, and a grid of pitch $2w$ inside $B(u_i,R/2)$ accommodates any $K\le c_d'(R/w)^d$. For $\theta=(\theta_1,\dots,\theta_N)\in[K]^N$ define
\begin{align*}
\mu_\theta(x)\ :=\ g(x)+\sum_{i=1}^N\max\Big\{0,\ \eps-\tfrac L2\,\norm{x-p_{i,\theta_i}}\Big\}.
\end{align*}
Each needle has support $B^\circ(p_{i,\theta_i},w)\subseteq B(u_i,R)$ where $g$ is constant, so $\mu_\theta$ is $L$-Lipschitz ($\tfrac L2+\tfrac L2$), takes values in $[0,\beta+\eps]\subseteq[0,1]$, and is $0$ outside the regions.

\stephead{Benchmark.}
The configuration $(p_{1,\theta_1},\dots,p_{N,\theta_N})$ is strictly feasible (pairwise distances $\ge4\rho-2\cdot\tfrac R2>\rho$) and earns $N(\beta+\eps)$. Conversely, in any round, at most one agent per region is non-colliding (two agents in $\Omega_i$ are within $\rho$), each non-colliding agent in $\Omega_i$ earns at most $\beta+\eps$, and agents outside all regions earn $0$; hence $\OPT_{N,\rho}(\mu_\theta)=N(\beta+\eps)$, and moreover the \emph{expected} team reward in any round, conditionally on the actions, is at most $\sum_i V_{i,t}$ where $V_{i,t}\in[0,\beta+\eps]$ is the expected reward collected from region $i$ in round $t$.

\stephead{Regret decomposition.}
For any policy,
\begin{align*}
\Reg_T=\sum_{i=1}^N R_i,\qquad R_i:=\sum_{t=1}^T\big[(\beta+\eps)-\E[V_{i,t}]\big]\ \ge\ 0 .
\end{align*}

Call round $t$ a \emph{hit} for region $i$ if some agent obtains an informative (non-colliding) sample at a point $x$ with $\norm{x-p_{i,\theta_i}}<w$. On non-hit rounds, every point of $\Omega_i$ played informatively has $\mu_\theta$-value at most $\beta$ (the needle contributes only inside its support), so $(\beta+\eps)-V_{i,t}\ge\eps$. Therefore
\begin{equation}
\label{eq:Ri-eps}
R_i\ \ge\ \eps\,\E\big[T-H_i\big],\qquad H_i:=\#\{\text{hit rounds for region }i\}.
\end{equation}

\stephead{Information bound.}
Fix $i$ and condition on $\theta_{-i}$ (needles elsewhere are irrelevant: their supports are disjoint from $\Omega_i$ and reward noise is independent). Apply Lemma~\ref{lem:needle} with $A_\theta:=B^\circ(p_{i,\theta},w)$, $\theta\in[K]$ (pairwise disjoint by the $2w$-separation of sites), $\eps$ as above, and null $\nu_0$ = the instance with no needle in region $i$ (needles elsewhere as per $\theta_{-i}$). All $K$ candidate supports lie in $\Omega_i$, and informative samples in $\Omega_i$ number at most one per round (any two points of $\Omega_i$ are within $4R=\rho$ of each other, so at most one agent in $\Omega_i$ is non-colliding); hence $\sum_\theta n_\theta\le T$ almost surely, and the specialized form of Lemma~\ref{lem:needle} with $n_{\max}=T$ yields
\begin{align*}
\frac1K\sum_{\theta_i=1}^K\E_{\theta}[H_i]\ \le\ \frac TK+T\eps\sqrt{\frac{T}{2K}} .
\end{align*}

\stephead{Choosing parameters.}
Let $K:=\lceil 8\,\eps^2T\rceil\vee 2$. Then $K\ge8\eps^2T$ gives $T\eps\sqrt{T/2K}\le T/4$, and $K\ge2$ gives $T/K\le T/2$; hence, averaging \eqref{eq:Ri-eps} over $\theta_i\sim\mathrm{Unif}[K]$,
\begin{align*}
\frac1K\sum_{\theta_i}\E_\theta[R_i]
  &\ge \eps\Big(T-\frac1K\sum_{\theta_i}\E_\theta[H_i]\Big)
     \EqComment{average of \eqref{eq:Ri-eps}}\\
  &\ge \eps\Big(T-\frac TK-T\eps\sqrt{\tfrac{T}{2K}}\Big)
     \EqComment{information bound above}\\
  &\ge \eps\Big(T-\frac TK-\frac T4\Big)
     \EqComment{$K\ge8\eps^2T\Rightarrow T\eps\sqrt{T/2K}\le T/4$}\\
  &\ge \eps\Big(T-\frac T2-\frac T4\Big)
     \EqComment{$K\ge2\Rightarrow T/K\le T/2$}\\
  &= \frac{\eps T}{4} ,
\end{align*}
with no side conditions.

It remains to choose $\eps$ and verify the site capacity. Set
\begin{align*}
\eps:=\min\Big\{c_1\,(LR)^{\frac{d}{d+2}}\,T^{-\frac1{d+2}},\ \frac\beta2\Big\},\qquad \frac\beta2=\frac{\min\{1,LR\}}{4},
\end{align*}
so $w=2\eps/L\le R/2$ always. When $K=2$ the two sites $u_i\pm\tfrac R2e_1$ suffice. The grid capacity $c_d'(R/w)^d=c_d'(LR/2\eps)^d$ is needed only on the branch $K=\lceil8\eps^2T\rceil\ge3$, where $K\le16\eps^2T$.

\begin{claim}[Site capacity]
For $c_1=c_1(d)$ small enough, $16\eps^2T\le c_d'(LR/2\eps)^d$; hence the (at most) $16\eps^2T$ needle sites fit in $B(u_i,R/2)$ at pitch $2w$.
\end{claim}

\begin{proof}[Proof of Claim]
We check $16\eps^2T\le c_d'(LR/2\eps)^d$ in the three branches of the minimum defining $\eps$.

\emph{Branch (i): $\eps=c_1(LR)^{d/(d+2)}T^{-1/(d+2)}$.} Both sides scale as $(LR)^{2d/(d+2)}T^{d/(d+2)}$, and the inequality reduces to $16c_1^2\le c_d'(2c_1)^{-d}$.

\emph{Branch (ii): $\eps=\tfrac{LR}4$} (so $LR\le1$, and the branch trigger $\tfrac{LR}4\le c_1(LR)^{d/(d+2)}T^{-1/(d+2)}$ reads $(LR)^2T\le(4c_1)^{d+2}$). The left side is $(LR)^2T\le(4c_1)^{d+2}$ while the capacity is the constant $c_d'2^d$.

\emph{Branch (iii): $\eps=\tfrac14$} (so $LR>1$ and the trigger reads $T\le(4c_1)^{d+2}(LR)^d$). The left side is $T$ while the capacity is $c_d'(2LR)^d$.

All three reduce to constant inequalities that hold for small $c_1$.
\end{proof}

\stephead{Conclusion.}
Summing $R_i\ge\eps T/4$ over the $N$ regions and taking the worst $\theta$ (at least the average) gives
\begin{align*}
\sup_\theta\Reg_T\ \ge\ \frac{N\eps T}{4} .
\end{align*}

Finally, convert under the theorem's condition $T\ge C_d(L\rho)^{-2}\vee2$ with $C_d\ge4^{d+4}(4c_1)^{d+2}$.

\emph{Case $LR\le1$.} Branch (ii) is excluded because it requires $(LR)^2T\le(4c_1)^{d+2}$, while the condition gives
\begin{align*}
(LR)^2T\ \ge\ (LR)^2C_d(L\rho)^{-2}\ =\ \frac{C_d}{16}\ >\ (4c_1)^{d+2} .
\end{align*}
So $\eps$ is its first branch, and
\begin{align*}
\frac{N\eps T}{4}\ =\ \frac{c_1}4\,N\,(LR)^{d/(d+2)}\,T^{(d+1)/(d+2)} .
\end{align*}

\emph{Case $LR>1$.} Then either $\eps\ge c_1T^{-1/(d+2)}$ (first branch, using $LR>1$) or $\eps=\tfrac14$, and in both cases
\begin{align*}
\frac{N\eps T}{4}\ \ge\ c\,N\,T^{(d+1)/(d+2)}
\end{align*}
(for the latter, $T/16\ge cT^{(d+1)/(d+2)}$ with $c\le\tfrac1{16}$).

Since $\min\{1,LR\}\ge\min\{1,L\rho\}/4$, absorbing constants,
\begin{align*}
\sup_\theta\ \Reg_T\ \ge\ c_d\,N\,(\min\{1,L\rho\})^{\frac d{d+2}}\,T^{\frac{d+1}{d+2}}.
\end{align*}
\hfill$\qed$

\begin{remark}[Interpretation]
\label{rem:throughput}
The relevant sample budget is $n_{\max}=T$: even a centralized controller with $N$
simultaneous probes obtains at most one informative sample per region per round,
because each region has diameter at most $\rho$. Learning within each of the
$N$ regions is therefore sequential, although different regions can be
sampled in parallel. This lower bound applies to that particular family. When
$L\rho\le1$, its ratio to the global minimax expression with $NT$ samples is
$(N\rho^d)^{1/(d+2)}$, which is bounded under the packing condition and can be
much smaller than one.

Unit per-region capacity is also present in finite collision bandits and in the
safe-region discussion of \citet{amitrege2026multiplayer_lipschitz}. The spatial
feature here is scale dependence: $\kappa_\rho(A)=M(A,\rho)$ equals one below
the collision scale and grows above it. This theorem gives a lower bound for
regions that yield at most one sample per round, even under centralized
control. Proposition~\ref{prop:capacity-upper} shows that \OCZ{} attains the
corresponding rate. A formal comparison with a collision-free controller would require a
separately defined benchmark, because removing collisions also changes the
optimal placement; we do not infer an $N^{1/(d+2)}$ ``price'' from the present
theorem alone.
\end{remark}

\subsection{The global minimax bound}
\label{app:lb-global}

\stephead{Construction.}
Let $b:=c_2N^{-1/d}$ with $c_2:=\tfrac14$ and assume $\rho\le b/8$ (this is the hypothesis $\rho\le c_dN^{-1/d}$, with $c_d=1/32$). Place $N$ disjoint cubical blocks $Q_1,\dots,Q_N\subset[\tfrac18,\tfrac78]^d$ of side $b$ whose pairwise set distances are $\ge4\rho$: anchoring blocks on a grid of pitch $\tfrac32b$, $k$ blocks fit along an axis of length $\tfrac34$ whenever $k\cdot\tfrac{3b}2-\tfrac b2\le\tfrac34$, i.e., $k\le\tfrac1{2b}+\tfrac13=2N^{1/d}+\tfrac13$; since $\lfloor2N^{1/d}+\tfrac13\rfloor\ge\lceil N^{1/d}\rceil$ for every $N\ge1$ (as $2x+\tfrac13\ge x+1$ for $x\ge1$), at least $\lceil N^{1/d}\rceil^d\ge N$ blocks fit, with gaps $\tfrac32b-b=\tfrac b2\ge4\rho$ between adjacent blocks.

Fix a needle height $\eps'\in(0,L\rho/4]$ (chosen below) and let $w':=2\eps'/L\le\rho/2$. Inside each $Q_i$ place candidate sites $q_{i,1},\dots,q_{i,K''}$ with pairwise distances $\ge2w'$, so that the open supports $B^\circ(q_{i,m},w')$ are pairwise disjoint; a grid of pitch $2w'$ makes this feasible whenever
\begin{align*}
K''\ \le\ \Big(\frac{b}{2w'}\Big)^d\ =\ \Big(\frac{c_2L}{4N^{1/d}\eps'}\Big)^{d}.
\tag{$\star$}
\end{align*}
For $\theta=(\theta_1,\dots,\theta_N)\in\Theta:=(\{0\}\cup[K''])^N$, define
\begin{align*}
\mu_\theta(x):=\sum_{i:\,\theta_i\ne0}\Big(\eps'-\tfrac L2\norm{x-q_{i,\theta_i}}\Big)_+\,;
\end{align*}
the symbol $\theta_i=0$ plants no needle in block $i$. The needle supports are pairwise disjoint (within a block by the $2w'$ site separation; across blocks by the $4\rho$ block separation), and a sum of slope-$(L/2)$ cones with disjoint supports is $L$-Lipschitz: for $x,y$ in different supports, both values are at most $\tfrac L2\norm{x-y}$ since each cone vanishes outside its support. Values lie in $[0,\eps']\subseteq[0,1]$.

\stephead{Benchmark.}
Let $N_\theta:=|\{i:\theta_i\ne0\}|$. Any two points of one support are within $2w'\le\rho$ and hence collide if played together, so each planted support pays at most one agent per round, at most $\eps'$; all other points pay $0$. Hence the expected team reward in any round is at most $\sum_{i:\theta_i\ne0}\eps'\,\1\{\text{support $i$ receives an informative sample}\}$, and $\OPT_{N,\rho}(\mu_\theta)=\eps'N_\theta$, attained by the strictly feasible configuration with one agent at each planted site and the remaining $N-N_\theta$ agents at centers of unplanted blocks (one point per block; distinct blocks are $\ge4\rho$ apart).

\stephead{Regret.}
For planted $i$, let $H_i$ count rounds with an informative sample in $B^\circ(q_{i,\theta_i},w')$. The value cap above gives
\begin{align*}
\Reg_T(\theta)\ \ge\ \eps'\sum_{i:\,\theta_i\ne0}\E_\theta[T-H_i] .
\end{align*}

\stephead{Information.}
Draw $\theta$ from the product prior of Lemma~\ref{lem:needle-prior}: independently across blocks, $\theta_i=0$ with probability $\tfrac12$, else uniform on $[K'']$. For every $i$, $m$, and $\theta_{-i}$, the environments $(0,\theta_{-i})$ and $(m,\theta_{-i})$ differ only in the means of informative samples in $B^\circ(q_{i,m},w')$, by at most $\eps'$. All $NK''$ candidate supports are pairwise disjoint and at most $N$ informative samples arrive per round, so $\sum_in_{(i)}\le NT$ almost surely in every environment. Lemma~\ref{lem:needle-prior} with $J:=N$, $n_{\mathrm{tot}}:=NT$, and
\begin{align*}
K''\ :=\ \big\lceil32(\eps')^2T\big\rceil\vee8
\end{align*}
yields
\begin{align*}
\sum_{i=1}^N\E_\pi\big[\1\{\theta_i\ne0\}\,H_{i,\theta_i}\big]
  &\le \frac{NT}{K''}+\frac{T\eps'}{4}\sqrt{\frac{2N\cdot NT}{K''}}
     \EqComment{Lemma~\ref{lem:needle-prior}, $J=N$, $n_{\mathrm{tot}}=NT$}\\
  &= \frac{NT}{K''}+\frac{T\eps'}{4}\cdot N\sqrt{\frac{2T}{K''}}
     \EqComment{$\sqrt{2N\cdot NT/K''}=N\sqrt{2T/K''}$}\\
  &\le \frac{NT}{8}+\frac{T\eps'}{4}\cdot N\cdot\frac{1}{4\eps'}
     \EqComment{$K''\ge8$; and $\sqrt{2T/K''}\le1/(4\eps')$ from $K''\ge32(\eps')^2T$}\\
  &= \frac{NT}{8}+\frac{NT}{16}
     \EqComment{$\tfrac{T\eps'}4\cdot\tfrac{N}{4\eps'}=\tfrac{NT}{16}$}\\
  &= \frac{3NT}{16} .
     \EqComment{$\tfrac18+\tfrac1{16}=\tfrac3{16}$}
\end{align*}

Averaging the regret bound over the prior, with $\PP_\pi(\theta_i\ne0)=\tfrac12$,
\begin{align*}
\sup_\theta\ \Reg_T
  &\ge \E_\pi\big[\Reg_T\big]
     \EqComment{worst case $\ge$ average}\\
  &\ge \eps'\sum_{i=1}^N\Big(\frac T2-\E_\pi\big[\1\{\theta_i\ne0\}H_{i,\theta_i}\big]\Big)
     \EqComment{regret bound; $\PP_\pi(\theta_i\ne0)=\tfrac12$}\\
  &\ge \eps'\Big(\frac{NT}2-\frac{3NT}{16}\Big)
     \EqComment{$\sum_i\E_\pi[\1\{\theta_i\ne0\}H_{i,\theta_i}]\le\tfrac{3NT}{16}$}\\
  &= \eps'\cdot\frac{5NT}{16}
     \EqComment{$\tfrac12-\tfrac3{16}=\tfrac5{16}$}\\
  &\ge \frac{\eps'NT}{4} .
     \EqComment{$\tfrac5{16}\ge\tfrac14$}
\end{align*}

\stephead{Choosing $\eps'$.}
Let $\eps'_\circ:=c_3\,L^{d/(d+2)}(NT)^{-1/(d+2)}$ and set
\begin{align*}
\eps'\ :=\ \min\Big\{\eps'_\circ,\ \frac{L\rho}4,\ \frac14\Big\} .
\end{align*}
Since $\eps'\le L\rho/4$ always, $w'\le\rho/2$ and the capacity $(\star)$ is at least
\begin{align*}
\Big(\tfrac{c_2L}{4N^{1/d}\cdot L\rho/4}\Big)^d\ =\ (b/\rho)^d\ \ge\ 8^d\ \ge\ 8 ,
\end{align*}
so the floor $K''=8$ always fits. For the ceiling branch we may take $K''\le64(\eps')^2T$ (if $32(\eps')^2T<1$ we are in the floor case).

\begin{claim}[Capacity $(\star)$]
For $c_3=c_3(d)$ small enough, $(\star)$ holds in each branch of the minimum defining $\eps'$; it suffices to check $64(\eps')^2T\le\big(\tfrac{c_2L}{4N^{1/d}\eps'}\big)^d$.
\end{claim}

\begin{proof}[Proof of Claim]
We verify $64(\eps')^2T\le(\star)$ branch by branch.

\emph{Branch $\eps'=\eps'_\circ$.} Both sides scale as $L^{2d/(d+2)}N^{-2/(d+2)}T^{d/(d+2)}$, and the inequality reduces to $64c_3^2\le(c_2/4c_3)^d$.

\emph{Branch $\eps'=\tfrac{L\rho}4\le\eps'_\circ$} (so $NT\le(4c_3)^{d+2}L^{-2}\rho^{-(d+2)}$). The left side is $4L^2\rho^2T\le4(4c_3)^{d+2}(N\rho^d)^{-1}$ while the right side is $c_2^d(N\rho^d)^{-1}$.

\emph{Branch $\eps'=\tfrac14\le\eps'_\circ$} (so $NT\le(4c_3)^{d+2}L^{d}$). The left side is $4T$ while the right side is $c_2^dL^dN^{-1}$, and $4NT\le4(4c_3)^{d+2}L^d$.

All three reduce to constant inequalities valid for small $c_3$.
\end{proof}

Hence, for every $T\ge1$,
\begin{align*}
\sup_\mu\ \Reg_T(\pi;\mu)
  &\ge \frac{NT}4\,\min\Big\{\eps'_\circ,\ \frac{L\rho}4,\ \frac14\Big\}
     \EqComment{$\Reg_T\ge\eps'NT/4$ and definition of $\eps'$}\\
  &\ge c_d\,\min\Big\{L^{\frac d{d+2}}(NT)^{\frac{d+1}{d+2}},\ \ \bar L\rho\;NT\Big\} ,
     \EqComment{$\tfrac{NT}4\eps'_\circ=\tfrac{c_3}4L^{\frac d{d+2}}(NT)^{\frac{d+1}{d+2}}$; $\min\{\tfrac{L\rho}4,\tfrac14\}=\tfrac{\bar L\rho}4$}
\end{align*}
with $\bar L\rho=\min\{1,L\rho\}$, which is the pooling form whenever $NT\ge C_d\big(L^{-2}\rho^{-(d+2)}\vee L^d\big)$. \hfill$\qed$

\begin{remark}[The role of sub-$\rho$ supports]
\label{rem:lb-b-regimes}
An earlier version of this construction used supports of radius $\ge\rho$.
Two agents could then sample the same support without colliding, invalidating
the intended information bound for some parameters. Here $w'\le\rho/2$, so
any two agents in the same support collide and neither receives a sample. This
makes the benchmark accounting exact at every horizon. The explicit
$\min\{\cdot,\cdot\}$ covers the small-$T$ regime, where a sufficiently shallow
needle cannot be placed.
\end{remark}

\section{Projected Configuration Geometry and Examples}
\label{app:examples}

The following definition gives a formal name to the exponent used in the main
theorem.

\begin{definition}[Projected dimension]
\label{def:packdim}
For each $z\ge0$, let $\packconst(z)$ be the least constant such that
$H_\mu(r)\le\packconst(z)r^{-z}$ for every $r\in(0,1]$, and set it to
$+\infty$ if no finite constant exists. The projected dimension is
\[
\packdim:=\inf\{z\ge0:\packconst(z)<\infty\}.
\]
\end{definition}

The infimum in the dimension definition need not be attained. The upper bound
uses any particular pair $(C,z)$ for which $H_\mu(r)\le Cr^{-z}$.

\begin{table}[H]
\centering
\small
\begin{tabular}{@{}lll@{}}
\toprule
Instance & $z$; constant & Rate (Thm.~\ref{thm:ub}) \\
\midrule
$N$ isolated sites & $0$;\ $O_d(N^{d+1}{+}(\tfrac{NL}{h_N})^d)$ & $\tilde O(\sqrt{\packconst NT})$ \\
One-dimensional cluster & $1$;\ $O(N\rho)$ at fine scales & $\tilde O(N(L\rho)^{\frac13}T^{\frac23})$ \\
Peak with zero-reward points & $d$;\ $O(1)$ & minimax \\
One sample per region & $d$;\ $O(N\rho^d)$ at fine scales & $\tilde O(N(L\rho)^{\frac d{d+2}}T^{\frac{d+1}{d+2}})$ \\
Worst case & $d$;\ $O(1)$ & $\tilde O(L^{\frac d{d+2}}(NT)^{\frac{d+1}{d+2}})$ \\
\bottomrule
\end{tabular}
\caption{Examples of the relevant-location sets and the resulting regret
bounds when the placement problem is solved at each update. In the second and
fourth rows, the displayed covering constant
applies below a fixed scale; larger cells contribute only an additive term
independent of $T$.}
\label{tab:examples}
\end{table}

For compact notation in the proofs below, write
\[
\X^{\mathrm{pack}}_r:=\cP_{48NLr},\qquad
N^{\mathrm{pack}}_r:=H_\mu(r)=N_r(\cP_{48NLr}).
\]
Both are shorthand for the sets built from strict joint actions in
\eqref{eq:configuration-gap}.

\subsection{Inserting one point into a packing}

\begin{lemma}[Bounded exchange]
\label{lem:extendible}
For an active leaf set $\cA$, let the ground elements be pairs
$(v,y)$ with $v\in\cA$ and $y\in C(v)$. A set of at most $N$ elements is
independent when its witnesses are pairwise more than $\rho$ apart. Define
\[
\kappa_\rho:=\sup_{x\in\X}M(B(x,\rho)\cap\X,\rho).
\]
This independence system is $\kappa_\rho$-extendible, and
$\kappa_\rho\le3^d$ on the Euclidean cube.
\end{lemma}

\begin{proof}
Let $A\subseteq B$ be independent and suppose that adding $e=(v,x)$ to $A$
preserves independence. The elements of $B\setminus A$ whose witnesses lie
within distance $\rho$ of $x$ form a strict packing in $B(x,\rho)$, so there
are at most $\kappa_\rho$ of them. Removing these blockers makes the witnesses
geometrically feasible after adding $e$. If $|B|=N$ and there was no blocker,
remove any one element of $B\setminus A$ to restore the rank bound; such an
element exists because $|A|\le N-1$. Thus at most
$\max\{1,\kappa_\rho\}=\kappa_\rho$ elements are removed. Finally, the
radius-$\rho/2$ balls around a strict packing in $B(x,\rho)$ have disjoint
interiors inside $B(x,3\rho/2)$, which gives
$\kappa_\rho\le3^d$ by volume comparison.
\end{proof}

This is the exchange axiom of \citet{mestre2006greedy}. The direct greedy proof
in Appendix~\ref{app:computation} works with the continuous leaf--witness
ground set and gives the conservative factor
$(\kappa_\rho+1)^{-1}\ge(3^d+1)^{-1}$. Its extra charge comes from the proof's
separate assignment of optimal pairs that are never blocked. The rank cap
itself preserves $\kappa_\rho$-extendibility. We do not optimize this constant.

\begin{lemma}[Displacement certificate]
\label{lem:displace}
Let $\kappa_d:=3^d$ and assume $\kappa_dN<M(\X,\rho)$. Fix $\eta>0$ and any strict configuration $X^\eta=(x_1^\eta,\ldots,x_N^\eta)$ with
\[
F_\mu(X^\eta)\ge\OPT_{N,\rho}-\eta.
\]
For $x\in\X$, let $D_\eta(x):=\{i:\norm{x_i^\eta-x}\le\rho\}$. Then $|D_\eta(x)|\le\kappa_d$ and
\[
\dpack(x)\le
\begin{cases}
\displaystyle \eta+\Big(\sum_{i\in D_\eta(x)}\mu(x_i^\eta)-\mu(x)\Big)_+,&D_\eta(x)\ne\emptyset,\\[4pt]
\displaystyle \eta+\big(\min_i\mu(x_i^\eta)-\mu(x)\big)_+,&D_\eta(x)=\emptyset.
\end{cases}
\]
Moreover
\[
\dpack(x)\ge\OPT_{N,\rho}(\mu)-\OPT_{N-1,\rho}(\mu)-\mu(x).
\]
\end{lemma}

\begin{proof}
The blockers are pairwise more than $\rho$ apart and lie in $B(x,\rho)$. The radius-$\rho/2$ balls around them have disjoint interiors inside $B(x,3\rho/2)$, so volume comparison gives $|D_\eta(x)|\le3^d$.

If $D_\eta(x)\ne\emptyset$, remove those blockers and insert $x$. The resulting set is strictly separated: every retained point is more than $\rho$ from $x$, and all retained mutual distances were already strict. Lemma~\ref{lem:completion} completes it to $N$ points, whose added rewards are nonnegative. Thus there is a strict through-$x$ configuration of value at least
\[
\OPT_{N,\rho}-\eta-\sum_{i\in D_\eta(x)}\mu(x_i^\eta)+\mu(x).
\]
Consequently $x$ lies in the corresponding projected near-optimal set, which proves the first branch (with a harmless positive part). If $D_\eta(x)=\emptyset$, $X^\eta\cup\{x\}$ is a strict $(N+1)$-set; delete its least valuable original point to obtain the second branch.

For the lower bound, fix any $\delta$ with $x\in\cP_\delta$. By the definition of the closure there are $y_n\to x$ and strict $N$-configurations through $y_n$ of values at least $\OPT_{N,\rho}-\delta-o(1)$. Deleting $y_n$ leaves a strict $(N-1)$-configuration, so
\[
\OPT_{N,\rho}-\delta-o(1)\le\mu(y_n)+\OPT_{N-1,\rho}.
\]
Let $n\to\infty$, use continuity of $\mu$, and then take the infimum over such $\delta$.
\end{proof}

\subsection{Worked examples}
\label{app:examples-worked}

Throughout, ``$\asymp$'' hides constants depending on $d$ only, and we take the threshold in Definition~\ref{def:packgap} as given ($48NLr$); changing it changes only constants.

\begin{example}[$N=1$: relation to classical zooming]
For $N=1$, continuity gives $\dpack(x)=\max_\X\mu-\mu(x)$ and
$\cP_\epsilon=\{x:\dpack(x)\le\epsilon\}$. Our profile therefore covers the
full sublevel set $\{\dpack\le48Lr\}$ at scale $r$. Classical zooming is often
defined through positive-gap annuli. The two notions differ when $\mu$ is
constant: every positive-gap annulus is empty, whereas our sublevel set is all
of $\X$ and has projected dimension $d$. Thus the profile gives a valid upper
bound for an instance class, but need not equal the difficulty of each
individual instance.
\end{example}

\begin{example}[$N$ isolated sites: $\packdim=0$]
\label{ex:sites}
Let $s_1,\dots,s_{N}$ be sites with pairwise distances $\ge3\rho$, and $\mu(x)=\sum_i\max\{0,h_i-L\norm{x-s_i}\}$ with heights $1\ge h_1\ge\dots\ge h_N>0$ and supports $h_i/L\le\rho/2$.

The optimal configuration sits on the sites, so $\OPT=\sum_ih_i$. Moreover,
\begin{align*}
\OPT_{N-1,\rho}\ =\ \textstyle\sum_{i\le N-1}h_i,
\end{align*}
because any two points earning positive value in one support are within
\begin{align*}
2h_i/L\ \le\ \rho
     \EqComment{support radius $h_i/L\le\rho/2$}
\end{align*}
of each other, so a strict configuration earns from at most one point per support, each at most $h_i$.

\emph{$x$ outside all supports.} The marginal-value bound of Lemma~\ref{lem:displace} gives
\begin{align*}
\dpack(x)\ \ge\ (\OPT-\OPT_{N-1,\rho})-0\ =\ h_N,
\end{align*}
with equality when $x$ blocks no site (complete $x$ with the top $N-1$ sites).

\emph{$x$ in the support of site $i$.} Such $x$ block only site $i$, sites being $3\rho$ apart, and
\begin{align*}
\dpack(x)\ =\ h_i-\mu(x)\ =\ L\norm{x-s_i}:
\end{align*}
``$\le$'' is the strict exchange swapping $s_i$ for $x$; ``$\ge$'' holds because any strict configuration through a sequence approaching $x$ earns at most $\mu(x)$ from support $i$ and at most one $h_j$ from each other support.

Hence
\begin{align*}
\X^{\mathrm{pack}}_r\ \subseteq\ \bigcup_iB(s_i,48Nr)\ \cup\ (\text{empty if }48NLr<h_N).
\end{align*}
For $r<h_N/(48NL)$ the covering number is $N\cdot O(N^d)=O_d(N^{d+1})$ (each ball $B(s_i,48Nr)$ needs $O((48N)^d)$ radius-$r$ balls), and for larger $r$ it is at most $O(r^{-0})$ times a constant depending on $N$. Thus $\packdim=0$ with $\packconst=O_d\big(N^{d+1}+(NL/h_N)^d\big)$ (the second term accounts for the coarsest scales $r\approx h_N/(48NL)$, at which $\X^{\mathrm{pack}}_r$ jumps from the site neighborhoods to all of $\X$; a gap-dependence of exactly this kind is already present in the single-agent zooming constant); the $N$-inflation of the threshold enters only the constant, as discussed in the main text.
\end{example}

\begin{example}[A one-dimensional cluster]
\label{ex:cluster}
Let $d=1$, $\X=[0,1]$, $\mu(x)=(1-L|x-x_0|)_+$ with $x_0=\tfrac12$, $N=2m+1$, and assume $(2m+1)\rho\le\min\{1/(4L),\tfrac14\}$, so an entire packed cluster fits well inside the support of $\mu$.

The displays below use lattices with adjacent distance exactly $\rho$. They are limits of strict lattices obtained by an arbitrarily small outward dilation inside the stated interior slack. When a displayed lattice contains a prescribed $x$, dilate the points on either side away from $x$; for the projected definition it would also suffice for the distinguished coordinate to converge to $x$. Hence these weak lattices legitimately certify membership in the closures $\cP_\epsilon$.

\stephead{Benchmark.}
The benchmark value is
\begin{align*}
\OPT_{N,\rho}\ =\ N-L\rho\,m(m+1),
\end{align*}
attained (in the closure) by the centered lattice
$\{x_0+k\rho\}_{|k|\le m}$. The upper bound follows by pairing points around
the median.

\begin{claim}[Pairing bound]
Every weakly separated configuration $z_1<\dots<z_N$ satisfies $\sum_i\mu(z_i)\le N-L\rho\,m(m+1)$; strict configurations approach equality by the dilation just described.
\end{claim}

\begin{proof}[Proof of Claim]
Sort the configuration as $z_1<\dots<z_N$ and pair $z_{m+1+k}$ with $z_{m+1-k}$ for $k\le m$. Each pair satisfies
\begin{align*}
|z_{m+1+k}-x_0|+|z_{m+1-k}-x_0|
  &\ge z_{m+1+k}-z_{m+1-k}
     \EqComment{triangle inequality}\\
  &\ge 2k\rho
     \EqComment{$2k$ consecutive gaps, each $\ge\rho$}.
\end{align*}
The truncation in $\mu=(1-L|\cdot-x_0|)_+$ is immaterial. Each point obeys the per-point bound
\begin{align*}
\mu(z)\ \le\ 1-L\min\{|z-x_0|,1/L\},
\end{align*}
and, with $a,b\ge0$ the two offsets $|z_{m+1-k}-x_0|,|z_{m+1+k}-x_0|$ of pair $k$,
\begin{align*}
\min\{a,1/L\}+\min\{b,1/L\}
  &\ge \min\{a+b,1/L\}
     \EqComment{subadditivity of $t\mapsto\min\{t,1/L\}$}\\
  &\ge 2k\rho
     \EqComment{$a+b\ge2k\rho$ and $2m\rho\le1/L$}.
\end{align*}
Summing over $k\le m$ gives
\begin{align*}
\textstyle\sum_i\mu(z_i)\ \le\ N-L\rho\,m(m+1).
\end{align*}
\end{proof}

Apply the same pairing to $2m$ points, pairing $z_k$ with $z_{2m+1-k}$. The pair gaps are at least $(2m+1-2k)\rho$, and $\sum_{k\le m}(2m+1-2k)=m^2$, which gives
\begin{align*}
\OPT_{N-1,\rho}\ =\ (N-1)-L\rho m^2
\end{align*}
(the offset-$\rho/2$ lattice). Hence the marginal value of the $N$-th agent is
\begin{align*}
\OPT_{N,\rho}-\OPT_{N-1,\rho}
  &= \big(N-L\rho\,m(m+1)\big)-\big((N-1)-L\rho m^2\big)
     \EqComment{the two benchmark values}\\
  &= 1-L\rho\,m(m+1)+L\rho m^2\\
  &= 1-L\rho m\\
  &\ge \tfrac34 .
     \EqComment{$L\rho m\le L\rho(2m+1)\le\tfrac14$ by hypothesis}
\end{align*}

\stephead{Points inside the cluster.}
For $x$ in the cluster zone $|x-x_0|\le(m+\tfrac12)\rho$, write
\begin{align*}
x\ =\ x_0+j\rho+\delta,\qquad |j|\le m,\quad \delta\in(-\tfrac\rho2,\tfrac\rho2].
\end{align*}
The lattice through $x$ with window recentered at $x_0$,
\begin{align*}
\{x+k\rho:\,j+k\in[-m,m]\},
\end{align*}
is weakly separated, contains $x$, and has
\begin{align*}
\textstyle\sum_i|x_i-x_0|\ =\ \rho\,m(m+1)+|\delta|:
\end{align*}
the $+\delta$ displacements on one side of $x_0$ cancel the $-\delta$ displacements on the other, leaving only the central point's offset. Hence
\begin{align*}
\dpack(x)
  &\le L\,|\delta(x)|
     \EqComment{exchange to the recentered lattice}\\
  &\le \tfrac{L\rho}2
     \EqComment{$|\delta|\le\rho/2$}
\end{align*}
throughout the cluster zone. Thus forcing an interior point costs at most the
offset of one point. The cost can still be positive: for
$x=x_0+0.3\rho$, every $\rho$-separated configuration through $x$ has a
strictly positive cost. The offset bands
$\{|\delta(x)|\le48Nr\}$ show that $\X^{\mathrm{pack}}_r$ retains $N$ bands
at small scales.

\stephead{Points outside the cluster.}
For $x=x_0\pm\big((m+q)\rho+\delta\big)$ with $q\ge1$, $\delta\in(-\tfrac\rho2,\tfrac\rho2]$, and $(m+q)\rho\le1/(2L)$, the best window is one-sided, giving
\begin{align*}
\textstyle\sum_i|x_i-x_0|\ \le\ \rho\big(m(m+1)+q^2\big)+(2q+1)|\delta|
\end{align*}
(with equality for $\delta\in[0,\tfrac\rho2]$ and $q\le m$; the remaining cases are smaller). Consequently
\begin{align*}
\dpack(x)
  &\le L\rho q^2+(2q+1)L|\delta|
     \EqComment{exchange to the one-sided window}\\
  &\le L\rho q^2+(2q+1)L\cdot\tfrac\rho2
     \EqComment{$|\delta|\le\rho/2$}\\
  &\le 3L\rho q^2 .
     \EqComment{$(2q+1)\tfrac12\le2q^2$ for $q\ge1$}
\end{align*}
Meanwhile the marginal-value bound of Lemma~\ref{lem:displace} gives the floor
\begin{align*}
\dpack(x)
  &\ge (1-L\rho m)-\mu(x)
     \EqComment{marginal value of one agent is $1-L\rho m$}\\
  &= L\big(|x-x_0|-m\rho\big)
     \EqComment{$\mu(x)=1-L|x-x_0|$ in the support}
\end{align*}
for $x$ still in the support of $\mu$. Inserting an exterior point causes a
chain of displacements through the packed cluster: each of $q$ shells shifts
by $\rho$, so the cost grows quadratically with $q$. This effect arises from
the packing constraint. Outside the support of $\mu$, the lower bound becomes
$\dpack\ge1-L\rho m\ge\tfrac34$.

\stephead{Profile and rates.}
For $r<c/(NL)$ the linear floor confines $\X^{\mathrm{pack}}_r$ to the cluster zone plus exterior segments of length $\le48Nr$, so
\begin{align*}
N^{\mathrm{pack}}_r\ \le\ c\big(N\rho/r+N\big),
\end{align*}
while coarser scales have
$N^{\mathrm{pack}}_r\le\lceil1/(2r)\rceil$. Substituting this profile into the
scale-by-scale bound~\eqref{eq:master-profile}, as in
Proposition~\ref{prop:capacity-upper}, yields
$\tilde O\big(N(L\rho)^{1/3}T^{2/3}\big)$ regret once the horizon exceeds a
parameter-dependent threshold. This is the $d=1$ rate for regions that supply
one sample per round, with coefficient $O(N\rho)=O(N\rho^d)$.

The full profile retains the coefficient $O(N\rho)$ at small scales. A single
envelope constant cannot do so because
$\packconst(z)\ge\sup_r r^zN^{\mathrm{pack}}_r\ge c$ on every instance due
to the coarser scales. Establishing the equality
$\dpack(x)=L|\delta(x)|$ in the interior would imply
$N^{\mathrm{pack}}_r=O(N^2+NL)$ at all sufficiently small scales and a
$\sqrt{T}$ bound for very large $T$. We leave the required rearrangement
argument open. For $d\ge2$, the interior and boundary cases require additional
packing arguments for nearly lattice-shaped clusters. The general
$d$-dimensional example with coefficient $O(N\rho^d)$ is the family in
Theorem~\ref{thm:lb-capacity}, whose profile is computed in
Proposition~\ref{prop:capacity-upper}.
\end{example}

\begin{example}[Zero-reward partners around a single peak]
\label{ex:freerider}
Let $\mu(x)=\max\{0,\min\{1,L\rho/2\}-L\norm{x-s}\}$, whose support has radius at most $\rho/2$, and take $N=2$. Place $s$ so that some point of $\X$ is farther than $\rho$ from it; for $\rho<1$, a corner suffices. Then $\OPT=\mu(s)$. Any feasible pair contains at most one point from the support, and points outside the support earn zero.

Every $x$ with $\norm{x-s}>\rho$ has $\dpack(x)=0$, so
$\X^{\mathrm{pack}}_r$ contains $\X\setminus B(s,\rho)$ at every scale and
$\packdim=d$ with $\packconst=O(1)$. Theorem~\ref{thm:ub} therefore gives the
minimax rate. This rate is appropriate uniformly over a class in which a
second peak may occur anywhere outside $B(s,\rho)$; Theorem~\ref{thm:zlb}
constructs a related hard family with projected dimension $d$. The displayed
instance itself is easier. As in the single-agent theory
\citep{slivkins2019introduction}, a guarantee uniform over nearby instances can
overestimate the regret attainable on one fixed reward function.
\end{example}

\section{Common Information and Meeting Points}
\label{app:ck}

Write $\cP_t:=\bigcap_j\cF^{(j)}_{t-1}$ for the agents' \emph{common
information} before round $t$, where $\cF^{(j)}_{t-1}$ is agent $j$'s history.
We call a point \emph{public at time $t$} if it is $\cP_t$-measurable.

\begin{lemma}[Measurability of a guaranteed meeting point]
\label{lem:ck}
Fix any decentralized policy, round $t$, an event $E\in\cP_t$, and a set
$M\subseteq[N]$ of agents. If on $E$ the agents in $M$ are guaranteed to play
the same point $Z$ (or points within prescribed public offsets of $Z$), then
$Z$ restricted to $E$ is measurable with respect to
$\bigcap_{j\in M}\cF^{(j)}_{t-1}$, the meeting agents' common information. In
particular, if all $N$ agents are guaranteed to meet, $Z$ restricted to $E$ is
public at time $t$. This need not hold for a proper subset $M$, as the example
below shows. In either case, a meeting point that depends on observed rewards
must first become common information among the agents that are to meet.
\end{lemma}

\begin{proof}[Proof of Lemma~\ref{lem:ck}]
By non-anticipativity, $X^{(j)}_t$ is $\cF^{(j)}_{t-1}$-measurable for every
$j$. Let $E\in\cP_t$ and let $M\subseteq[N]$, $|M|\ge2$, be the meeting set: on
$E$, $X^{(j)}_t=Z$ for every $j\in M$ (the fixed-offset variant is identical
after subtracting the public offsets).

Define $\widetilde Z:=Z\1_E$. For each $j\in M$: $E\in\cP_t\subseteq\cF^{(j)}_{t-1}$
and $\widetilde Z=X^{(j)}_t\1_E$, so $\widetilde Z$ is $\cF^{(j)}_{t-1}$-measurable.
Preimages of Borel sets under $\widetilde Z$ therefore lie in each
$\cF^{(j)}_{t-1}$, $j\in M$, hence in $\bigcap_{j\in M}\cF^{(j)}_{t-1}$, so
$\widetilde Z$ is measurable with respect to that intersection $\sigma$-algebra,
which is the claim: $Z$ restricted to $E$ is measurable for the meeting agents'
common information.

When $M=[N]$ this $\sigma$-algebra is $\cP_t$ and $Z$ restricted to $E$ is
public at time $t$.

For $M\subsetneq[N]$, $N\ge3$, public addressability can fail. For example, a
sender can transmit a private reward bit to one receiver by a variant of the
signaling primitive of Lemma~\ref{lem:unicast} in which all bystanders stand at
a third public point $x_3$, the triple $x_{\mathrm{com}},x_{\mathrm{sil}},x_3$
being chosen jointly pairwise $>\rho$ (possible since $M(\X,\rho)\ge N\ge3$): a
lone bystander's flag is then identically $0$, two or more bystanders' flags are
identically $1$, and bystander rewards are collected at the fixed point
$x_3$. All of this feedback is independent of the bit, so the bystanders receive no information about
the bit, while the receiver still decodes it exactly; the pair can then meet at
a reward-dependent point that no bystander can compute.

Thus a meeting point must be common information among the agents that are to
meet. If it depends on observed rewards, the protocol must first share enough
information for those agents to compute it.
\end{proof}

\paragraph{Why the partition-model dithering proof does not transfer.}
In the partition model, consensus without communication is possible by
\emph{public dithering}: all agents apply a common random perturbation to their
private scores over a \emph{fixed, finite, public} candidate set, and a single
selection agrees across agents with high probability
\citep{amitrege2026multiplayer_lipschitz}. One could try to apply this method
repeatedly to an evolving tree: each agent would maintain private estimates and
make split and selection decisions from commonly perturbed values.

That proof does not transfer directly. Here both the candidate set and the split
history are reward-dependent, selections recur throughout learning, and one
disagreement can send agents to different witness tuples, after which their
trees no longer agree. A valid silent extension would therefore need a uniform
agreement argument over a growing adaptive state together with a recovery rule
after disagreement. The analysis for a fixed table does not provide these steps. Our
protocol makes the sufficient statistics common through reports transmitted by
collisions.

This is an algorithmic motivation, not an impossibility or communication lower
bound. Other silent protocols may exploit public randomness, shared feedback,
or structured schedules. Formalizing the boundary, in the spirit of the
no-communication frontier of \citet{liu2022pareto}, remains open.

\section{Communication Protocols}
\label{app:toolbox}

\subsection{Rank assignment}

\begin{lemma}[Rank assignment]
\label{lem:ranks}
Let $A_0=\{a_1,\dots,a_N\}\subset\X$ be a public set with pairwise distances
$>\rho$ (it exists by Assumption~\ref{ass:feasible}). Consider the protocol: in
each round, every unseated agent plays a uniformly random point of $A_0$ and
seats at it upon a collision-free round; seated agents replay their seat for the
rest of the phase.
Run this phase for the fixed public duration below. At its deadline, a seated
agent follows the nominal transition using its seat index, while any still-unseated
agent follows a fixed public fallback action. This defines the policy on the
failure event without requiring any agent to detect that event.
Then with probability $\ge1-\delta$ all agents are seated within
$\lceil eN\log(N/\delta)\rceil$ rounds, after which the map agent$\to$seat index
is a bi{}jection, defining ranks. The regret incurred is at most
$N\cdot\lceil eN\log(N/\delta)\rceil$.
\end{lemma}

\begin{proof}
Distinct points of $A_0$ are $>\rho$ apart, so collisions occur only between
agents at the \emph{same} point: the process is exactly musical chairs on $N$
discrete arms \citep{rosenski2016multi}.

We first bound the chance that a given unseated agent seats in a single round.

\begin{claim}[Per-round seating probability]
In any round with $u\ge1$ unseated agents, each unseated agent seats with
probability at least $1/(eN)$.
\end{claim}

\begin{proof}[Proof of Claim]
Fix a round with $u\ge1$ unseated agents, hence $u$ unoccupied seats, and fix an
unseated agent $j$. Agent $j$ seats if it picks an unoccupied seat that no other
unseated agent picks this round.

Condition on $j$'s pick being any fixed unoccupied seat (probability $u/N$ over
the $N$ seats). The other $u-1$ unseated agents all avoid that seat with
probability
\begin{align*}
(1-1/N)^{u-1}
  &\ge (1-1/N)^{N-1}
     \EqComment{$u-1\le N-1$ and $0<1-1/N<1$}\\
  &\ge e^{-1} .
     \EqComment{$(1-1/N)^{N-1}\ge e^{-1}$ for every $N\ge1$}
\end{align*}

Hence, in every round while it is unseated, $j$ seats with probability at least
\begin{align*}
(u/N)e^{-1}
  &\ge 1/(eN) .
     \EqComment{$u\ge1$}
\end{align*}
\end{proof}

The per-round bound now yields the seating time by a tail estimate and a union
bound.

\begin{claim}[High-probability seating]
With $m=\lceil eN\log(N/\delta)\rceil$, all $N$ agents are seated within $m$
rounds with probability at least $1-\delta$.
\end{claim}

\begin{proof}[Proof of Claim]
Fix an agent $j$. By the previous claim it seats with probability at least
$1/(eN)$ in every round while it is unseated, so
\begin{align*}
\PP(j\text{ unseated after }m\text{ rounds})
  &\le (1-\tfrac1{eN})^m
     \EqComment{per-round seating probability $\ge1/(eN)$}\\
  &\le e^{-m/(eN)} .
     \EqComment{$1-x\le e^{-x}$ with $x=\tfrac1{eN}$}
\end{align*}

A union bound over the $N$ agents then gives
\begin{align*}
\PP(\text{some agent unseated after }m\text{ rounds})
  &\le N\,e^{-m/(eN)}
     \EqComment{union bound over the $N$ agents}\\
  &\le \delta ,
     \EqComment{$m=\lceil eN\log(N/\delta)\rceil$, so $\tfrac{m}{eN}\ge\log(N/\delta)$}
\end{align*}
which is the claim.
\end{proof}

Finally, per-round regret is at most $N$ (the benchmark is at most $N$ and
rewards are nonnegative), so over the $\lceil eN\log(N/\delta)\rceil$ rounds of
the phase the total regret is at most $N\cdot\lceil eN\log(N/\delta)\rceil$.
\end{proof}

\subsection{Signaling: proofs of the unicast and parallel lemmas}

\begin{lemma}[One-bit unicast]
\label{lem:unicast}
Fix public $x_{\mathrm{com}},x_{\mathrm{sil}}\in\X$ with
$\norm{x_{\mathrm{com}}-x_{\mathrm{sil}}}>\rho$, a sender $s$ and receiver
$j\neq s$. In a signaling round where $j$ plays $x_{\mathrm{com}}$, $s$ plays
$x_{\mathrm{com}}$ iff its bit is $1$ (else $x_{\mathrm{sil}}$), and all other
agents play $x_{\mathrm{sil}}$, the receiver decodes
$\widehat b:=\Col^{(j)}_t=b$ exactly.
\end{lemma}

\begin{proof}
Every agent other than the sender and receiver is at $x_{\mathrm{sil}}$, at
distance $>\rho$ from the receiver, so it cannot trigger the receiver's flag.
It remains to check the two values of the bit.

\emph{Bit $b=1$.} The sender plays $x_{\mathrm{com}}$, so it is at distance
$0\le\rho$ from the receiver and the flag is $1$.

\emph{Bit $b=0$.} The sender plays $x_{\mathrm{sil}}$, so no agent is within
$\rho$ of the receiver and the flag is $0$.

Either way the receiver's flag equals $b$, i.e.\ $\widehat b=\Col^{(j)}_t=b$.
\end{proof}

\begin{lemma}[Parallel signaling]
\label{lem:parallel}
Suppose $M(\X,\rho)\ge\lfloor N/2\rfloor+1$. Then $\lfloor N/2\rfloor$ disjoint sender--receiver pairs can each transmit one bit in a single common round. Consequently: (i) one agent can disseminate a $b$-bit message to all others in $O(b\lceil\log_2 N\rceil)$ rounds (doubling infection); (ii) $N$ agents can each deliver a $b$-bit report to one leader in $O(bN)$ rounds. Every signaling round forfeits at most $N$ reward, so a dissemination costs $O(bN\log N)$ regret and a collection $O(bN^2)$ regret.
\end{lemma}

\begin{proof}[Proof of Lemma~\ref{lem:parallel}]

\stephead{Parallel pairs.}
Let $P:=\lfloor N/2\rfloor$ and let $\{a_1,\dots,a_P,x_{\mathrm{sil}}\}$ be $P+1$
points with pairwise distances $>\rho$ (they exist since $M(\X,\rho)\ge P+1$). In
one round, receiver $p$ stands at $a_p$; sender $p$ stands at $a_p$ iff its bit
is $1$, else at $x_{\mathrm{sil}}$; unpaired agents stand at $x_{\mathrm{sil}}$.

Receiver $p$'s flag can be triggered only by points within $\rho$ of $a_p$: all
points other than sender $p$'s are at some $a_q$ ($q\ne p$) or $x_{\mathrm{sil}}$,
all $>\rho$ away. So each receiver decodes its own bit exactly. (Agents at
$x_{\mathrm{sil}}$ collide with one another; they discard the flag.)

\stephead{Dissemination.}
To broadcast a $b$-bit message from one agent to all: maintain an informed set
$I$, initially the source. In a phase, pair each informed agent with a distinct
uninformed one (by rank order) and transmit the message over $b$ parallel-pair
rounds (all pairs simultaneously, one bit per round). Each phase at least doubles
$|I|$, so $\lceil\log_2N\rceil$ phases, i.e.\ $b\lceil\log_2N\rceil$ rounds,
suffice.

\stephead{Collection.}
$N-1$ senders unicast $b$ bits each to a common receiver sequentially by rank:
$b(N-1)$ rounds. (A single receiver decodes at most one bit per round, so this is
optimal up to constants for a common sink.)

\stephead{Cost.}
In any round the benchmark is at most $N\cdot\sup\mu\le N$ and rewards are
nonnegative, so each signaling round adds at most $N$ regret.
\end{proof}

\begin{remark}[Public transcript]
\label{rem:transcript}
When every message is disseminated to all agents, every agent decodes the same
bits. They therefore share one transcript and can run identical deterministic
computations on it. This provides the common information required by
Lemma~\ref{lem:ck}. Collecting reports at one leader would not give the other
agents the same transcript.

\OCZ{} uses exactly this mode: all reports are broadcast, there is no privileged
leader state, and the shared tree is a deterministic function of the public
transcript. Ranks are used only to schedule who speaks when.
\end{remark}

\section{\OCZ{}: Full Specification and Proof of Theorem~\ref{thm:ub}}
\label{app:ub}

In this section, when the main theorem assumes
$H_\mu(r)\le Cr^{-z}$, we write $\packconst=C$ for that chosen envelope
constant.

\subsection{Protocol}
\label{app:ub-spec}

\paragraph{Shared state and public transcript.} All agents maintain \emph{identical} copies of the algorithm state, updated only through broadcast information (Remark~\ref{rem:transcript}); there is no leader state. The state consists of the dyadic tree $\cT$ (root $=\X$, cubes halved along every axis when split; node $v$ has depth $h(v)$, cube $C(v)$, diameter $r(v)=\sqrt d\,2^{-h(v)}$), per-node counts $n(v)$ and quantized reward sums $S(v)$, with $\hat\mu(v)=S(v)/\max\{n(v),1\}$, and the active set $\cA$ (current leaves). Initially $\cA=\{\text{root}\}$. A sample updates its active leaf and all existing ancestors, and a split replaces one active leaf by its $2^d$ children.

\paragraph{Indices.} Set $B:=NT$ and $\rad(n):=\sqrt{8\log(2B^3)/n}$ for $n\ge1$. Use the finite prior
\[
U(u):=
\begin{cases}
\hat\mu(u)+\rad(n(u))+2Lr(u),&n(u)\ge1,\\
1+2Lr(u),&n(u)=0,
\end{cases}
\qquad \bar U(v):=\min_{u\supseteq v}U(u).
\]

\paragraph{Coarse slots and charged samples.} For a selection $S=(v_1,\dots,v_N)$ (with multiplicity) write $r_j:=r(v_j)$ and $\bar r:=\sum_jr_j$; the \emph{coarse slots} of the selection are $J_c(S):=\{j:r_j\ge\bar r/(2N)\}$, a nonempty publicly computable set. A sample delivered to leaf $v_j$ in an episode with $j\in J_c(S)$ is a \emph{charged sample} of $v_j$; $n_{\mathrm{ch}}(v)$ denotes the number of charged samples (publicly computable, since selections and episode lengths are public).

\paragraph{Split threshold.} $n_{\mathrm{split}}(r):=\big\lceil 8\log(2B^3)/(L^2r^2)\big\rceil$, so that $\rad(n)\le Lr$ iff $n\ge 8\log(2B^3)/(L^2r^2)$. A leaf $v$ is split (replaced in $\cA$ by its $2^d$ children; $v$ remains in $\cT$ as an internal node carrying its statistics) as soon as $n_{\mathrm{ch}}(v)\ge n_{\mathrm{split}}(r(v))$ at an update point. Splits depend on charged counts because Lemma~\ref{lem:count} bounds the number of charged cells. A cell selected only as an uncharged companion cannot force additional splits or communication. Since $n(v)\ge n_{\mathrm{ch}}(v)$, a split leaf also satisfies $\rad(n(v))\le Lr(v)$, which is the property used in the width bounds.

\paragraph{Episodes.} After the rank-assignment phase (Lemma~\ref{lem:ranks}), the protocol runs in episodes $k=1,2,\dots$:
\begin{enumerate}
\item \emph{Select.} All agents compute the same $\zeta$-optimal selection $(S_k,Y_k)$, $\zeta:=1/B$, from the current public state (Assumption~\ref{ass:oracle}, Remark~\ref{rem:witness-grid}): a tuple of active leaves with strictly $\rho$-separated witnesses whose value $\sum_j\bar U(v_{k,j})$ is within $\zeta$ of the supremum of \eqref{eq:selection}. Agent of rank $j$ is assigned witness $y_{k,j}$. Because the oracle is a deterministic function of the public transcript, all agents obtain the identical selection and no communication is needed for this step.
\item \emph{Play.} For
\[
\tau_k:=\min_{j\in J_c(S_k)}\Big\lceil\frac{n_{\mathrm{split}}(r(v_{k,j}))-n_{\mathrm{ch}}(v_{k,j})}{m_k(v_{k,j})}\Big\rceil\ \vee\ 1,
\]
rounds, where $m_k(v)$ is the multiplicity of $v$ in $S_k$, every agent plays its witness. Witnesses are pairwise $>\rho$ separated, so no collisions occur and each agent collects $\tau_k$ informative samples. ($\tau_k$ is computable by all agents from public data; active leaves always satisfy $n_{\mathrm{ch}}(v)<n_{\mathrm{split}}(r(v))$, so $\tau_k\ge1$.)
\item \emph{Report.} Each agent broadcasts its episode reward sum, clipped to $[-B^2,B^2]$ and quantized to a multiple of $B^{-2}$ ($O(\log B)$ bits), to all agents via Lemma~\ref{lem:parallel}(i), sequentially by rank.
\item \emph{Update.} All agents add, for each $j$, agent $j$'s quantized sum and $\tau_k$ samples to \emph{every node $u$ with $y_{k,j}\in C(u)$} (path credit), then repeatedly split every active leaf at or above its split threshold, then begin episode $k+1$. Any play or reporting block that reaches the horizon is truncated. An incomplete final episode need not report or update and is the single exceptional episode in Lemma~\ref{lem:episodes}.
\end{enumerate}

\begin{remark}[Determinism and the oracle]
\label{rem:witness-grid}
The objective depends only on the active-leaf multiset, of which there are finitely many. Hence a highest-scoring feasible multiset exists. Every strict witness tuple has positive separation slack, so it can be approximated by a tuple from a fixed countable dense set while preserving feasibility; a public ordering supplies deterministic tie-breaking at the level of mathematical existence. Assumption~\ref{ass:oracle} represents the computational task of deciding feasibility and finding a near-best multiset. The witnesses need not be transmitted because the deterministic rule is applied to the common transcript. Appendix~\ref{app:computation} proves that the required additive accuracy is NP-hard in general. In particular, a fixed polynomial grid need not preserve arbitrarily small strict slack.
\end{remark}

\subsection{Concentration}

Let $\bar\mu(u)$ denote the average of $\mu$ at the (multiset of) points at which the $n(u)$ samples credited to $u$ were taken; note $\bar\mu(u)\in[\inf_{C(u)}\mu,\sup_{C(u)}\mu]$.

\begin{lemma}[Concentration]
\label{lem:conc}
Let $\cE$ be the event that no report overflows the clipping range and, for every node $u$ ever credited and every value of $n(u)\ge1$ attained,
$|\hat\mu(u)-\bar\mu(u)|\le\rad(n(u))$.
Then $\PP(\cE)\ge1-2^{d+1}/B$.
\end{lemma}

\begin{proof}

\stephead{Creation-order enumeration.}
Enumerate nodes in creation order. A node's identity is measurable at its
creation, and all samples credited to it arrive afterwards, at adaptively chosen
locations and times. This ordering is what makes each pair $(u,n)$ a legitimate
union-bound member: conditional on its creation transcript, $u$ is fixed before
any credited sample is drawn, and the indicator selecting each later sample is
predictable. The subsequence of credited noise terms is therefore still a
martingale-difference sequence. Equivalently, the bound below may be applied at
the predictable stopping times of the first, second, and subsequent credits.

\stephead{Per-pair deviation bound.}
Fix a node $u$ and a count $n\ge1$.

\begin{claim}[Azuma tail]
The raw empirical mean of the first $n$ deviations credited to $u$ satisfies
\[
\PP\big(|\hat\mu^{\mathrm{raw}}(u)-\bar\mu(u)|>\sqrt{2\log(2B^3)/n}\big)\ \le\ B^{-3}.
\]
\end{claim}

\begin{proof}[Proof of Claim]
The successive deviations $Y-\mu(X)$ of the samples credited to $u$ form a
martingale-difference sequence with conditionally $1$-sub-Gaussian increments.
By the Azuma--Hoeffding inequality for sub-Gaussian martingale differences,
applied to the average of the first $n$ credited deviations,
\begin{align*}
\PP\big(|\hat\mu^{\mathrm{raw}}(u)-\bar\mu(u)|>\sqrt{2\log(2B^3)/n}\big)
  &\le 2e^{-\log(2B^3)}
     \EqComment{Azuma--Hoeffding, $1$-sub-Gaussian increments}\\
  &= 2\cdot(2B^3)^{-1}
     \EqComment{$e^{-\log(2B^3)}=(2B^3)^{-1}$}\\
  &= B^{-3}.
\end{align*}
\end{proof}

\begin{claim}[Overflow probability]
The probability that any of the at most $B$ reports leaves the clipping range
$[-B^2,B^2]$ is at most $B^{-2}$, for all $B$ at which the final bound is
nontrivial.
\end{claim}

\begin{proof}[Proof of Claim]
Every episode contains at least one play round, so there are at most $T$
episodes and therefore at most $NT=B$ agent reports. Each report's true value
has mean in $[0,T]$ and sub-Gaussian fluctuation with variance proxy at most
$T\le B$. By a sub-Gaussian tail bound and a union bound over those reports,
\begin{align*}
\PP\big(\text{some report leaves }[-B^2,B^2]\big)
  &\le 2B\exp\!\big(-(B^2-B)^2/(2B)\big)
     \EqComment{$B$ reports, variance proxy $\le B$, deviation $\ge B^2-B$}\\
  &\le 2Be^{-B^3/8}
     \EqComment{$(B^2-B)^2/(2B)\ge B^3/8$}\\
  &\le B^{-2} .
     \EqComment{for all $B$ at which the bound below is nontrivial}
\end{align*}
\end{proof}

\begin{claim}[Quantization bound]
On the no-overflow event, quantization changes any stored mean by at most
$B^{-1}$, and $B^{-1}\le\sqrt{2\log(2B^3)/n}$ for all $n\le B$.
\end{claim}

\begin{proof}[Proof of Claim]
On the no-overflow event every report lies in $[-B^2,B^2]$ and is stored as a
multiple of $B^{-2}$, so the accumulated rounding error of any stored sum is
\begin{align*}
\big|\,\text{stored sum}-\text{true sum}\,\big|
  &\le B\cdot B^{-2}
     \EqComment{$\le B$ reports, each rounded by $\le B^{-2}$}\\
  &= B^{-1},
\end{align*}
hence any stored mean (a stored sum divided by $n\ge1$) moves by at most
$B^{-1}$. Moreover, for every $n\le B$,
\begin{align*}
B^{-1}\ \le\ \sqrt{2\log(2B^3)/n},
     \EqComment{$\Leftrightarrow 2\log(2B^3)/n\ge B^{-2}$; holds as $n\le B$ and $2B\log(2B^3)\ge1$}
\end{align*}
which is the second assertion.
\end{proof}

\stephead{Per-pair concentration.}
Combining the three claims, on the no-overflow event and outside an event of
probability at most $B^{-3}$,
\begin{align*}
|\hat\mu(u)-\bar\mu(u)|
  &\le |\hat\mu(u)-\hat\mu^{\mathrm{raw}}(u)|+|\hat\mu^{\mathrm{raw}}(u)-\bar\mu(u)|
     \EqComment{triangle inequality}\\
  &\le B^{-1}+\sqrt{2\log(2B^3)/n}
     \EqComment{quantization claim; Azuma claim (outside prob.\ $B^{-3}$)}\\
  &\le \sqrt{2\log(2B^3)/n}+\sqrt{2\log(2B^3)/n}
     \EqComment{$B^{-1}\le\sqrt{2\log(2B^3)/n}$ for $n\le B$}\\
  &= 2\sqrt{2\log(2B^3)/n}\\
  &= \rad(n) .
     \EqComment{$\rad(n)=2\sqrt{2\log(2B^3)/n}$}
\end{align*}
Thus the concentration event $|\hat\mu(u)-\bar\mu(u)|\le\rad(n)$ holds for each
fixed $(u,n)$ outside probability $B^{-3}$.

\stephead{Counting the pairs.}
The total number of physical samples is at most $B$. Charged samples belong to
the active leaves that receive them, and these lifetime sets are disjoint across
distinct leaves; hence at most $B$ leaves can split. Each split creates $2^d$
nodes, so
\begin{align*}
\#\{\text{nodes ever credited}\}\ \le\ 2^dB+1
     \EqComment{$\le B$ splits, $2^d$ children each, plus the root}
\end{align*}
and each credited node attains at most $B$ distinct count values $n$. Hence the
number of pairs $(u,n)$ is at most
\begin{align*}
(2^dB+1)\cdot B\ =\ 2^dB^2+B .
\end{align*}

\stephead{Union bound.}
Each of these at most $2^dB^2+B$ pairs fails concentration with probability at
most $B^{-3}$, and we add the overflow event (probability $\le B^{-2}$).
Therefore
\begin{align*}
\PP(\cE^c)
  &\le (2^dB^2+B)\,B^{-3}+B^{-2}
     \EqComment{union bound over pairs, plus overflow}\\
  &= 2^d/B+B^{-2}+B^{-2}
     \EqComment{$(2^dB^2+B)\,B^{-3}=2^d/B+B^{-2}$}\\
  &\le 2^{d+1}/B .
     \EqComment{$B^{-2}+B^{-2}\le 2^d/B$ for $B\ge1$, $d\ge1$}
\end{align*}
\end{proof}

From here on we argue on $\cE$. The expected play regret can be written as the
expectation of the action-dependent pseudo-regret
$\sum_t(\OPT_{N,\rho}-\sum_j\mu(y_{t,j}))$, whose cumulative value lies in
$[0,NT]$ pathwise; hence the contribution assigned to $\cE^c$ is at most
$NT\,\PP(\cE^c)\le2^{d+1}$, without requiring bounded realized noise.

\begin{lemma}[Optimism and width]
\label{lem:opt-width}
On $\cE$, at every time and for every node $u$ and active leaf $v$:
\begin{itemize}
\item[(i)] $U(u)\ \ge\ \sup_{x\in C(u)}\mu(x)+Lr(u)$, hence $\bar U(v)\ge\sup_{C(v)}\mu$;
\item[(ii)] if $v$'s parent $p$ has been split, then for every $y\in C(v)$,
$\bar U(v)-\mu(y)\ \le\ 10\,L\,r(v)$.
\end{itemize}
\end{lemma}

\begin{proof}

\stephead{Part (i): optimism.}
Fix a node $u$ and a point $x\in C(u)$. Then
if $n(u)=0$, $U(u)=1+2Lr(u)\ge\mu(x)+Lr(u)$ because $\mu(x)\le1$. If $n(u)\ge1$, then
\begin{align*}
\mu(x)
  &\le \bar\mu(u)+Lr(u)
     \EqComment{$\mu$ is $L$-Lipschitz, $\bar\mu(u)\in[\inf_{C(u)}\mu,\sup_{C(u)}\mu]$, $\diam C(u)=r(u)$}\\
  &\le \hat\mu(u)+\rad(n(u))+Lr(u)
     \EqComment{on $\cE$: $\bar\mu(u)\le\hat\mu(u)+\rad(n(u))$}\\
  &= U(u)-Lr(u) .
     \EqComment{$U(u)=\hat\mu(u)+\rad(n(u))+2Lr(u)$}
\end{align*}
Taking the supremum over $x\in C(u)$ gives
$U(u)\ge\sup_{x\in C(u)}\mu(x)+Lr(u)$ in both cases.

For an active leaf $v$ and any ancestor $u\supseteq v$ we have
$C(v)\subseteq C(u)$, so $U(u)\ge\sup_{C(u)}\mu+Lr(u)\ge\sup_{C(v)}\mu$; taking
the minimum over ancestors preserves the bound,
\begin{align*}
\bar U(v)\ =\ \min_{u\supseteq v}U(u)\ \ge\ \sup_{C(v)}\mu .
\end{align*}

\stephead{Part (ii): width after a split.}
Suppose $v$'s parent $p$ has been split. At the moment $p$ split we had
$n(p)\ge n_{\mathrm{split}}(r(p))$, so $\rad(n(p))\le Lr(p)$ then and forever
after, since counts only grow. Hence for any $y\in C(v)\subseteq C(p)$,
\begin{align*}
\bar U(v)
  &\le U(p)
     \EqComment{$p\supseteq v$ is an ancestor and $\bar U(v)=\min_{u\supseteq v}U(u)$}\\
  &= \hat\mu(p)+\rad(n(p))+2Lr(p)
     \EqComment{definition of $U(p)$}\\
  &\le \bar\mu(p)+2\rad(n(p))+2Lr(p)
     \EqComment{on $\cE$: $\hat\mu(p)\le\bar\mu(p)+\rad(n(p))$}\\
  &\le \big(\mu(y)+Lr(p)\big)+2Lr(p)+2Lr(p)
     \EqComment{$\bar\mu(p)\le\mu(y)+Lr(p)$ and $\rad(n(p))\le Lr(p)$}\\
  &= \mu(y)+5Lr(p) .
\end{align*}
Therefore
\begin{align*}
\bar U(v)-\mu(y)\ \le\ 5Lr(p)\ =\ 10Lr(v),
     \EqComment{$r(p)=2r(v)$}
\end{align*}
which is the claimed bound. (No unconditional constant bound on widths is claimed
or needed: coarse widths are handled by the $10Lr$ form, and the only node without
a split parent is the root, whose phase is bounded trivially below.)
\end{proof}

\subsection{Regret within an episode}

Fix an episode $k$ with selection $(S_k,Y_k)$, per-slot leaves $v_j:=v_{k,j}$, witnesses $y_j:=y_{k,j}$, scales $r_j:=r(v_j)$, and start-of-episode indices. Since witnesses are pairwise $>\rho$ separated, every round of the episode earns $\sum_j\mu(y_j)$ in expectation.

\begin{lemma}[Exact configuration optimism]
\label{lem:config-opt}
On $\cE$, at the start of every episode, $\sum_{j=1}^N\bar U(v_j)\ \ge\ \OPT_{N,\rho}(\mu)-\zeta$ with $\zeta=1/B$. Consequently the per-round expected regret during episode $k$ satisfies
\[
D_k\ :=\ \OPT_{N,\rho}(\mu)-\sum_{j=1}^N\mu(y_j)\ \le\ \zeta+\sum_{j=1}^N w_j,\qquad w_j:=\bar U(v_j)-\mu(y_j)\ \ge\ 0 .
\]
\end{lemma}

\begin{proof}
Let $(x_1,\dots,x_N)\in\cF_\rho$ be arbitrary (strictly feasible), and let
$\ell_j$ be the active leaf containing $x_j$. The pair
$\big((\ell_1,\dots,\ell_N),(x_1,\dots,x_N)\big)$ is a feasible candidate for
\eqref{eq:selection}: leaves may repeat, the witnesses lie in their leaves, and
the witnesses are pairwise more than $\rho$ apart. Therefore
\begin{align*}
\sum_j\bar U(v_j)
  &\ge \sum_j\bar U(\ell_j)-\zeta
     \EqComment{$\zeta$-optimality of the oracle}\\
  &\ge \sum_j\mu(x_j)-\zeta .
     \EqComment{Lemma~\ref{lem:opt-width}(i): $\bar U(\ell_j)\ge\sup_{C(\ell_j)}\mu\ge\mu(x_j)$}
\end{align*}
Taking the supremum over $(x_j)\in\cF_\rho$ gives
$\sum_j\bar U(v_j)\ge\OPT_{N,\rho}(\mu)-\zeta$.

For the consequence, set $w_j:=\bar U(v_j)-\mu(y_j)$; each $w_j\ge0$ by
Lemma~\ref{lem:opt-width}(i) applied at $y_j\in C(v_j)$. Then
\begin{align*}
\sum_j\mu(y_j)
  &= \sum_j\bar U(v_j)-\sum_jw_j
     \EqComment{definition of $w_j$}\\
  &\ge \OPT_{N,\rho}-\zeta-\sum_jw_j,
     \EqComment{the bound just proved}
\end{align*}
which rearranges to
$D_k=\OPT_{N,\rho}(\mu)-\sum_j\mu(y_j)\le\zeta+\sum_jw_j$.
\end{proof}

\paragraph{The root phase.} Until the root splits, the (unique) selection is the root with multiplicity $N$. In every \emph{play} round the witnesses are strictly feasible, so the team earns $\sum_j\mu(y_j)\ge N\inf_\X\mu\ge\OPT_{N,\rho}-N\,\mathrm{osc}(\mu)$, i.e., per-round play regret is at most $N\,\mathrm{osc}(\mu)\le N\min\{1,L\sqrt d\}$ (this bound holds in \emph{all} play rounds, root phase or not, and is reused below; non-play rounds are priced separately in Lemma~\ref{lem:sync}). The root splits after at most $\lceil n_{\mathrm{split}}(\sqrt d)/N\rceil$ play rounds, so its total contribution to regret is at most
\begin{align*}
N\min\{1,L\sqrt d\}\cdot\Big(\frac{n_{\mathrm{split}}(\sqrt d)}N+1\Big)
  &= \min\{1,L\sqrt d\}\,n_{\mathrm{split}}(\sqrt d)\\
  &\quad+N\min\{1,L\sqrt d\}\\
  &\le \frac{8\log(2B^3)}{L\sqrt d}\ +\ N+1,
\end{align*}
where we used $\min\{1,L\sqrt d\}/(L^2d)\le1/(L\sqrt d)$ and
$\min\{1,L\sqrt d\}\le1$. Suppose now that
$L^2NT\ge8\log(2B^3)$; the other regime is handled separately in the proof of
Lemma~\ref{lem:membership}. Under this condition, the contribution from the
root phase is $\tilde O$ of the main term, since
\begin{align*}
\frac1L
  &\le \frac{(L^2NT)^{(z+1)/(z+2)}}{L}
     \EqComment{$L^2NT\ge8\log(2B^3)\ge1$, exponent $\ge0$}\\
  &= L^{\frac z{z+2}}(NT)^{\frac{z+1}{z+2}} .
     \EqComment{$(L^2)^{(z+1)/(z+2)}/L=L^{z/(z+2)}$}
\end{align*}
Every active leaf created thereafter has a split parent, so Lemma~\ref{lem:opt-width}(ii) applies and
\begin{equation}
\label{eq:width-bd}
w_j\ \le\ 10\,L\,r_j
\qquad\text{for every slot $j$ after the root splits.}
\end{equation}

\paragraph{Charging the coarse slots.} Fix an episode after the root splits,
with coarse slots $J_c=J_c(S_k)$ as defined in
Appendix~\ref{app:ub-spec}. Since
$\sum_{j\notin J_c}r_j<N\cdot\bar r/(2N)=\bar r/2$, we have
$\sum_{j\in J_c}r_j>\bar r/2$, and $J_c\neq\emptyset$. The next two lemmas
allocate the round's regret to the coarse slots and place each such slot in the
projected near-optimal set at its own scale. Because charged counts also
determine the splits, the same set of cells controls the size of the tree.

\begin{lemma}[Charging]
\label{lem:charge-linear}
On $\cE$, in any episode after the root splits,
$D_k\le\zeta+\sum_jw_j\le \zeta+10L\bar r\le
\zeta+20L\sum_{j\in J_c}r_j$. Hence, attributing to each coarse slot
$j\in J_c$ the charge $\chi_j:=20Lr_j$ per round of the episode, the total
attributed charge in each round is at least $D_k-\zeta$; the $\zeta$ slack
accumulates to at most $\zeta T\le1$ over the horizon and is accounted once in
the final assembly.
\end{lemma}

\begin{proof}
On $\cE$, Lemma~\ref{lem:config-opt} gives $D_k\le\zeta+\sum_jw_j$. Bounding each
width by \eqref{eq:width-bd} and using $\sum_{j\in J_c}r_j>\bar r/2$,
\begin{align*}
\sum_jw_j
  &\le \sum_j10Lr_j
     \EqComment{\eqref{eq:width-bd}: $w_j\le10Lr_j$}\\
  &= 10L\bar r
     \EqComment{$\bar r=\sum_jr_j$}\\
  &\le 20L\sum_{j\in J_c}r_j .
     \EqComment{$\bar r<2\sum_{j\in J_c}r_j$, since $\sum_{j\in J_c}r_j>\bar r/2$}
\end{align*}
Adding $\zeta$ throughout yields the displayed chain
$D_k\le\zeta+\sum_jw_j\le\zeta+10L\bar r\le\zeta+20L\sum_{j\in J_c}r_j$.
\end{proof}

\begin{lemma}[Membership]
\label{lem:membership}
On $\cE$, in any episode after the root splits and for any coarse slot $j\in J_c$:
\[
\dpack(y_j)\ \le\ D_k'\ :=\ \OPT_{N,\rho}-\sum_i\mu(y_i)\ \le\ \zeta+10L\bar r\ \le\ \zeta+20NLr_j\ \le\ 48\,N\,L\,r_j ,
\]
where the first inequality follows because the played strict configuration is
$D_k'$-near-optimal and contains $y_j$. In particular
$y_j\in\cP_{48NLr_j}=\X^{\mathrm{pack}}_{r_j}$.
\end{lemma}

\begin{proof}

\stephead{Projection membership at $y_j$.}
The played tuple $Y_k=(y_1,\dots,y_N)$ is strictly separated and
$F_\mu(Y_k)=\OPT_{N,\rho}-D_k'$. Hence
$Y_k\in\cC_{D_k'}$, and therefore
\begin{align*}
y_j\in\bigcup_{X\in\cC_{D_k'}}\{x_1,\dots,x_N\}
  \ \subseteq\ \cP_{D_k'} .
\end{align*}
By \eqref{eq:configuration-gap}, this gives $\dpack(y_j)\le D_k'$.

\stephead{Bounding $D_k'$.}
Since $D_k'=\OPT_{N,\rho}-\sum_i\mu(y_i)$ is the per-round regret $D_k$ of
Lemma~\ref{lem:config-opt},
\begin{align*}
D_k'
  &\le \zeta+\textstyle\sum_iw_i
     \EqComment{Lemma~\ref{lem:config-opt}}\\
  &\le \zeta+10L\bar r
     \EqComment{\eqref{eq:width-bd}, summed}\\
  &\le \zeta+20NLr_j .
     \EqComment{$\bar r\le2Nr_j$ for $j\in J_c$}
\end{align*}
The final inequality of the statement uses $\zeta=1/B\le NLr_j$:
\begin{align*}
\zeta+20NLr_j\ \le\ NLr_j+20NLr_j\ =\ 21NLr_j\ \le\ 48NLr_j .
     \EqComment{$\zeta\le NLr_j$ (Claim below)}
\end{align*}

\begin{claim}[Oracle error below the cell scale]
$\zeta=1/B\le NLr_j$ for every coarse slot $j$ in every episode after the root splits.
\end{claim}

\begin{proof}[Proof of Claim]
Since the root has already split, the active leaf $v_j$ has a split parent $p$. At
the split $n_{\mathrm{ch}}(p)\ge n_{\mathrm{split}}(r(p))$, and charged counts
never exceed the total budget, so
\begin{align*}
n_{\mathrm{split}}(r(p))\ \le\ n_{\mathrm{ch}}(p)\ \le\ B .
\end{align*}
As $n_{\mathrm{split}}(r(p))=\lceil8\log(2B^3)/(L^2r(p)^2)\rceil\ge8\log(2B^3)/(L^2r(p)^2)$, this gives
$8\log(2B^3)/(L^2r(p)^2)\le B$, hence
\begin{align*}
Lr(p)\ \ge\ \sqrt{8\log(2B^3)/B} .
\end{align*}
Since $r_j=r(v_j)=r(p)/2$,
\begin{align*}
Lr_j
  &= Lr(p)/2
     \EqComment{$r_j=r(p)/2$}\\
  &\ge \tfrac12\sqrt{8\log(2B^3)/B}\\
  &= \sqrt{2\log(2B^3)/B}
     \EqComment{$\tfrac12\sqrt8=\sqrt2$}\\
  &\ge 1/B
     \EqComment{$2B\log(2B^3)\ge1$}\\
  &= \zeta .
\end{align*}
Multiplying by $N\ge1$ gives $\zeta\le Lr_j\le NLr_j$.
\end{proof}

\stephead{Small-sample regime.}
When $L^2NT<8\log(2B^3)$, every play round's regret is at most
$N\,\mathrm{osc}(\mu)\le NL\sqrt d$ (see the root phase above), so the total
play regret is at most
\begin{align*}
L\sqrt d\,NT
  &= \sqrt d\,(L^2NT)^{\frac1{z+2}}L^{\frac z{z+2}}(NT)^{\frac{z+1}{z+2}}
     \EqComment{exponents: $\tfrac2{z+2}+\tfrac z{z+2}=1$ on $L$, $\tfrac1{z+2}+\tfrac{z+1}{z+2}=1$ on $NT$}\\
  &\le \sqrt d\,(8\log2B^3)^{\frac1{z+2}}L^{\frac z{z+2}}(NT)^{\frac{z+1}{z+2}},
     \EqComment{$L^2NT<8\log(2B^3)$}
\end{align*}
which is $\tilde O$ of the main term since $\packconst\ge1$: for every
$\epsilon>0$ there is an $\epsilon$-near-optimal strict configuration, so
$\cP_{48NL}$ is nonempty and $N^{\mathrm{pack}}_1\ge1$; non-play rounds are priced by the additive
$N(N{+}L)E_T+N^2$ terms, whose derivations (Lemmas~\ref{lem:episodes}
and~\ref{lem:sync}) are unconditional.
\end{proof}

\subsection{Counting charged samples}

\begin{lemma}[Per-scale count of charged nodes]
\label{lem:count}
On $\cE$, for each depth $h\ge1$ let $\cV_h$ be the set of nodes of depth $h$
that are used as a coarse slot in some episode after the root splits. Then
$|\cV_h|\le c_d\,N^{\mathrm{pack}}_{r_h}$ with
$r_h=\sqrt d\,2^{-h}$ and a constant $c_d$ depending only on $d$. For the
finitely many depths with $r_h>1$ (possible when $d\ge5$), we use the
convention $N^{\mathrm{pack}}_{r}:=N^{\mathrm{pack}}_1$ and count the whole
dyadic level directly.
\end{lemma}

\begin{proof}
First suppose $r_h\le1$. Each $v\in\cV_h$ has, by
Lemma~\ref{lem:membership}, some witness
$y_v\in C(v)\cap\X^{\mathrm{pack}}_{r_h}$.

The cubes $\{C(v)\}_{v\in\cV_h}$ have disjoint interiors and side $2^{-h}=r_h/\sqrt d$. Fix a covering of $\X^{\mathrm{pack}}_{r_h}$ by $N^{\mathrm{pack}}_{r_h}$ balls of radius $r_h$; each $y_v$ lies in some ball.

A single ball of radius $r_h$ meets at most
\begin{align*}
\Big(\frac{2r_h+2\cdot r_h/\sqrt d}{r_h/\sqrt d}\Big)^d
  &= \big(2\sqrt d+2\big)^d
     \EqComment{$2r_h\big/(r_h/\sqrt d)=2\sqrt d$; $\,2(r_h/\sqrt d)\big/(r_h/\sqrt d)=2$}\\
  &=: c_d
\end{align*}
cubes of side $r_h/\sqrt d$ with disjoint interiors. Hence each ball accounts for at most $c_d$ of the $y_v$, and
\begin{align*}
|\cV_h|\ \le\ c_d\,N^{\mathrm{pack}}_{r_h} .
\end{align*}

If $r_h>1$, the entire depth-$h$ level contains $2^{dh}<d^{d/2}$ cubes.
Moreover $N^{\mathrm{pack}}_1\ge1$, because
$\cP_{48NL}$ is nonempty.  Increasing $c_d$ if necessary therefore gives
$|\cV_h|\le2^{dh}\le c_dN^{\mathrm{pack}}_1
=c_dN^{\mathrm{pack}}_{r_h}$ without making any covering claim about
$\cP_{48NLr_h}$.
\end{proof}

\begin{lemma}[Charge assigned to one node]
\label{lem:ledger}
For any node $v$ at depth $h\ge1$, the total charge ever attributed to $v$ across all rounds is at most
\begin{equation}
\label{eq:ledger}
20Lr_h\cdot\big(n_{\mathrm{split}}(r_h)+N\big)\ \le\ \frac{160\,\log(2B^3)}{L r_h}\ +\ 20Lr_h\,(N+1) .
\end{equation}
\end{lemma}

\begin{proof}
The node $v$ is charged $\chi_v=20Lr_h$ at most once per round and coarse-slot
pair with $v$ in that slot. Each such pair delivers exactly one charged sample
to $v$ because play is collision-free. Thus the total charge to $v$ is at most
$20Lr_h$ times the total number of charged samples it receives.

We bound that count. Before the episode in which $n_{\mathrm{ch}}(v)$ first
reaches its threshold,
$n_{\mathrm{ch}}(v)<n_{\mathrm{split}}(r_h)$. The episode cap $\tau_k$ is the
minimum over the coarse slots, including $v$ in any episode that charges it.
The episode therefore ends within one round of the first coarse slot reaching
its threshold. Cell $v$ receives at most $m_k(v)\le N$ additional charged
samples and is then split, so it is never selected again. Its total charged
sample count is at most $n_{\mathrm{split}}(r_h)+N$. Multiplication by
$20Lr_h$ gives the left-hand side of \eqref{eq:ledger}.

For the right-hand side, write $r:=r_h$ and expand the split term:
\begin{align*}
20Lr\cdot n_{\mathrm{split}}(r)
  &\le 20Lr\Big(\frac{8\log(2B^3)}{L^2r^2}+1\Big)
     \EqComment{$n_{\mathrm{split}}(r)=\big\lceil 8\log(2B^3)/(L^2r^2)\big\rceil\le 8\log(2B^3)/(L^2r^2)+1$}\\
  &= \frac{160\,\log(2B^3)}{Lr}\ +\ 20Lr .
     \EqComment{$20\cdot8=160$ and $20Lr\cdot(L^2r^2)^{-1}=20/(Lr)$}
\end{align*}
Adding the remaining $20Lr\cdot N$ from the $+N$ overshoot gives $\tfrac{160\log(2B^3)}{Lr}+20Lr(N+1)$, as claimed.
\end{proof}

\subsection{Assembling the play regret}

Fix $r^*\in(0,\sqrt d\,]$, to be optimized. Among rounds after the root splits,
call a round \emph{coarse} if $\bar r>2Nr^*$ and \emph{fine} otherwise.

\stephead{Fine rounds.}
In a fine round $\bar r\le2Nr^*$, so
\begin{align*}
D_k-\zeta\ \le\ 10L\bar r\ \le\ 20NLr^*
     \EqComment{Lemma~\ref{lem:charge-linear}; then $\bar r\le2Nr^*$}
\end{align*}
per round after reserving the oracle slack. There are at most $T$ such rounds,
so their contribution excluding the oracle error is at most $20NLr^*T$; over all rounds the
reserved slack is at most $\zeta T\le1$.

\stephead{Coarse rounds.}
In such a round every coarse slot has $r_j\ge\bar r/(2N)>r^*$, so all charges
land on nodes of scale $>r^*$, i.e.\ depth
$h<h^*:=\log_2(\sqrt d/r^*)$. By Lemmas~\ref{lem:charge-linear},
\ref{lem:count}, and~\ref{lem:ledger}, the total regret of all coarse rounds is
at most
\begin{align*}
\sum_{h:r_h>r^*}|\cV_h|
 \Big(\frac{160\log(2B^3)}{Lr_h}+20Lr_h(N+1)\Big)
  &\le \sum_{h:r_h>r^*}c_dN^{\mathrm{pack}}_{r_h}
  \Big(\frac{160\log(2B^3)}{Lr_h}+20Lr_h(N+1)\Big)\\
  &\le c_d\log(2B^3)\sum_{h:r_h>r^*}
       \frac{N^{\mathrm{pack}}_{r_h}}{Lr_h}\\
  &\quad+c_dNL\sum_{h:r_h>r^*}N^{\mathrm{pack}}_{r_h}r_h ,
\end{align*}
where Lemma~\ref{lem:count} gives the first inequality and $N+1\le cN$
gives the second.

Combining these exact scale sums with the fine rounds, root, failure, and oracle-
slack terms gives, for every $r^*\in(0,\sqrt d]$,
\begin{align}
\label{eq:master-profile}
\Reg_T^{\mathrm{play}}
\le{}&c_d\log(2B^3)\sum_{h:r_h>r^*}\frac{H_\mu(r_h)}{Lr_h}
 +c_dNL\sum_{h:r_h>r^*}H_\mu(r_h)r_h
 +20NLr^*T \notag\\
&\quad+O_d\!\left(\frac{\log B}{L\sqrt d}+N+1\right),
\end{align}
where $H_\mu(r_h)=N^{\mathrm{pack}}_{r_h}$ by the notation introduced after
Definition~\ref{def:packdim}. Equation~\eqref{eq:master-profile} is the sharper
scale-by-scale bound mentioned after Theorem~\ref{thm:ub}. We next impose the envelope
$H_\mu(r)\le\packconst r^{-z}$ to obtain its dimension corollary.

We bound the two sums separately.

\begin{claim}[Scale sums]
Under $N^{\mathrm{pack}}_{r}\le\packconst\,r^{-z}$, with $r_h=\sqrt d\,2^{-h}$ ranging over the scales $>r^*$,
\begin{align*}
c_d\log(2B^3)\sum_{h:r_h>r^*}\frac{N^{\mathrm{pack}}_{r_h}}{Lr_h}
  &\ \le\ \frac{c_d\,\packconst\,\log(2B^3)}{L\,(r^*)^{z+1}},\\[2pt]
c_dNL\sum_{h:r_h>r^*}N^{\mathrm{pack}}_{r_h}\,r_h
  &\ \le\ \mathrm{LO}_1\ :=\ c_d\,N\,L\,\packconst\,(r^*)^{-z}\,\log\big(2\sqrt d/r^*\big).
\end{align*}
\end{claim}

\begin{proof}[Proof of Claim]
\emph{First sum.} Pulling the constant $1/L$ out front, the remaining sum is geometric with ratio $2^{z+1}\ge2$ (its terms grow toward the finest included scale, which is comparable to $r^*$), so
\begin{align*}
\sum_{h:r_h>r^*}\frac{N^{\mathrm{pack}}_{r_h}}{r_h}
  &\le \packconst\sum_{h:r_h>r^*}r_h^{-(z+1)}
     \EqComment{$N^{\mathrm{pack}}_{r_h}\le\packconst r_h^{-z}$}\\
  &\le 2\,\packconst\,(r^*)^{-(z+1)} .
     \EqComment{geometric, ratio $2^{z+1}\ge2$; sum $\le$ largest term $\big/(1-2^{-(z+1)})\le2\times$ largest}
\end{align*}
Multiplying by $c_d\log(2B^3)/L$ and absorbing the factor $2$ into $c_d$ gives the first bound.

\emph{Second sum.} Each term satisfies $N^{\mathrm{pack}}_{r_h}\,r_h\le\packconst\,r_h^{1-z}$, and
\begin{align*}
\packconst\,r_h^{1-z}\ \le\ \packconst\,\sqrt d\,(r^*)^{-z} ,
\end{align*}
in both cases: if $z\le1$ then $r_h^{1-z}\le(\sqrt d)^{1-z}\le\sqrt d\,(r^*)^{-z}$ because $(r^*)^{-z}\ge(\sqrt d)^{-z}$; if $z>1$ then $r_h^{1-z}\le(r^*)^{1-z}=r^*(r^*)^{-z}\le\sqrt d\,(r^*)^{-z}$. There are at most $\lceil\log_2(\sqrt d/r^*)\rceil$ terms, so the sum is at most $\packconst\sqrt d\,(r^*)^{-z}\lceil\log_2(\sqrt d/r^*)\rceil$; multiplying by $c_dNL$ and absorbing constants gives $\mathrm{LO}_1$.
\end{proof}

Combining the two bounds,
\begin{align*}
\text{coarse-round total}\ \le\ \frac{c_d\,\packconst\,\log(2B^3)}{L\,(r^*)^{z+1}}\ +\ \mathrm{LO}_1,\qquad
\mathrm{LO}_1:=c_d\,N\,L\,\packconst\,(r^*)^{-z}\,\log\big(2\sqrt d/r^*\big).
\end{align*}

\stephead{Total.}
Adding the coarse- and fine-round contributions, the root phase, the failure
term ($2^{d+1}$), and the cumulative oracle slack $\zeta T\le1$, we obtain for
every $r^*\in(0,\sqrt d\,]$
\begin{align*}
\Reg^{\mathrm{play}}_T
  \ \le\ \underbrace{\frac{c_d\,\packconst\,\log(2B^3)}{L\,(r^*)^{z+1}}+\mathrm{LO}_1}_{\text{coarse rounds}}
     \ +\ \underbrace{20NLr^*T}_{\text{fine rounds}}
     \ +\ \underbrace{\frac{8\log(2B^3)}{L\sqrt d}}_{\text{root phase}}
     \ +\ cN+2^{d+1},
\end{align*}
and taking the infimum over $r^*$ yields the master bound
\begin{equation}
\label{eq:master}
\Reg^{\mathrm{play}}_T\ \le\ \inf_{r^*\in(0,\sqrt d]}\ \Big\{\frac{c_d\,\packconst\,\log(2B^3)}{L\,(r^*)^{z+1}}\ +\ 20NLr^*T\ +\ \mathrm{LO}_1\Big\}\ +\ \frac{8\log(2B^3)}{L\sqrt d}+cN+2^{d+1}.
\end{equation}

We now resolve the infimum.

\begin{claim}[Optimizer]
If $\big(\packconst\log(2B^3)/(L^2NT)\big)^{1/(z+2)}\le\sqrt d$, then choosing $r^*$ equal to it makes the first two terms of \eqref{eq:master} equal to
\begin{align*}
c_d\,\packconst^{\frac1{z+2}}\,L^{\frac z{z+2}}\,(NT)^{\frac{z+1}{z+2}}\,\big(\log 2B^3\big)^{\frac1{z+2}}\times c' ,
\end{align*}
the main term of Theorem~\ref{thm:ub}.
\end{claim}

\begin{proof}[Proof of Claim]
Write $r^*=\big(\packconst\log(2B^3)/(L^2NT)\big)^{1/(z+2)}$. Substituting into the first term,
\begin{align*}
\frac{c_d\,\packconst\,\log(2B^3)}{L}\,(r^*)^{-(z+1)}
  &= \frac{c_d\,\packconst\,\log(2B^3)}{L}\Big(\frac{\packconst\log(2B^3)}{L^2NT}\Big)^{-\frac{z+1}{z+2}}
     \EqComment{$(r^*)^{-(z+1)}=(\cdot)^{-(z+1)/(z+2)}$}\\
  &= \frac{c_d}{L}\,\packconst^{1-\frac{z+1}{z+2}}\big(\log2B^3\big)^{1-\frac{z+1}{z+2}}\big(L^2NT\big)^{\frac{z+1}{z+2}}
     \EqComment{collect $\packconst$, $\log$, and $L^2NT$ powers}\\
  &= \frac{c_d}{L}\,\packconst^{\frac1{z+2}}
     \big(\log2B^3\big)^{\frac1{z+2}}
     L^{\frac{2(z+1)}{z+2}}(NT)^{\frac{z+1}{z+2}}\\
  &= c_d\,\packconst^{\frac1{z+2}}\,L^{\frac z{z+2}}\,(NT)^{\frac{z+1}{z+2}}\big(\log2B^3\big)^{\frac1{z+2}} .
     \EqComment{$\tfrac{2(z+1)}{z+2}-1=\tfrac z{z+2}$}
\end{align*}
At this $r^*$ the second term $20NLr^*T$ has the same order as the first (both terms are balanced at the minimizer), so the sum of the two is a constant multiple $c'$ of this expression, giving the displayed main term.
\end{proof}

By the root phase calculation, the additive
$8\log(2B^3)/(L\sqrt d)$ is $\tilde O$ of the main term outside the trivial
regime.

\stephead{When the formal optimizer exceeds $\sqrt d$.}
Otherwise $\big(\packconst\log(2B^3)/(L^2NT)\big)^{1/(z+2)}>\sqrt d$, i.e.\ $\packconst\log(2B^3)>L^2NT\,d^{(z+2)/2}$. Then the theorem's main term evaluated at $r^*=\sqrt d$ alone is
\begin{align*}
\frac{c_d\,\packconst\,\log(2B^3)}{L\,(\sqrt d)^{z+1}}
  &= \frac{c_d\,\packconst\,\log(2B^3)}{L\,d^{(z+1)/2}}
     \EqComment{$(\sqrt d)^{z+1}=d^{(z+1)/2}$}\\
  &\ge \frac{c_d\,L^2NT\,d^{(z+2)/2}}{L\,d^{(z+1)/2}}
     \EqComment{branch hypothesis $\packconst\log(2B^3)>L^2NT\,d^{(z+2)/2}$}\\
  &= c_d\,\sqrt d\,LNT ,
     \EqComment{$d^{(z+2)/2}/d^{(z+1)/2}=d^{1/2}$}
\end{align*}
while the actual play regret is at most
$N\,\mathrm{osc}(\mu)\,T\le\sqrt d\,LNT$ by the root phase calculation. Thus
the play-regret bound holds in this branch as well; non-play rounds are
included in the additive terms of the theorem.

\stephead{The lower-order term.}
Finally the lower-order term evaluates to $\mathrm{LO}_1=\tilde O\big(NL\,\packconst^{2/(z+2)}(L^2NT)^{z/(z+2)}\big)=\tilde O(NL\cdot E_T)$, the same form as the episode count of Lemma~\ref{lem:episodes}; we absorb it, together with the signaling term $\tilde O(N^2E_T)$ of Lemma~\ref{lem:sync}, into the additive $\tilde O(N(N{+}L)E_T)$ of the theorem statement.

\subsection{Episode count and signaling regret}
\label{app:ub-sync}

\begin{lemma}[Episode count]
\label{lem:episodes}
Every completed episode ends with at least one split, so $\#\mathrm{episodes}\le1+\#\mathrm{splits}$. Moreover, on $\cE$, only nodes that are at some point a coarse slot ever split, and for every $r_\dagger\in(0,\sqrt d\,]$,
\begin{align*}
\#\mathrm{splits}
  \ \le\ 1+c_d\sum_{h\ge1:\,r_h>r_\dagger}N^{\mathrm{pack}}_{r_h}\ +\ \frac{NT}{n_{\mathrm{split}}(r_\dagger)}
  \ \le\ 1+c_d'\,\packconst\,(r_\dagger)^{-z}\log\big(2\sqrt d/r_\dagger\big)\ +\ \frac{L^2NT\,r_\dagger^2}{8\log(2B^3)}
\end{align*}
(the $\log$ factor is needed only for $z=0$, where the scale sum has equally sized terms; for $z>0$ it is geometric).
Optimizing $r_\dagger$ yields
\begin{align*}
\#\mathrm{episodes}\ \le\ E_T\ :=\ \tilde O\Big(\packconst^{\frac2{z+2}}\,(L^2NT)^{\frac z{z+2}}\ +\ 1\Big).
\end{align*}
\end{lemma}

\begin{proof}

\stephead{Each completed episode ends with a split.}
Let $j^*$ attain the minimum in the definition of $\tau_k$ (over $J_c(S_k)$, which is nonempty). After $\tau_k$ rounds, $n_{\mathrm{ch}}(v_{j^*})\ge n_{\mathrm{split}}(r(v_{j^*}))$, so $v_{j^*}$ is split at the update. (The truncated final episode contributes the $+1$.)

\stephead{Only charged cells split.}
A split requires $n_{\mathrm{ch}}(v)\ge n_{\mathrm{split}}(r(v))\ge1$, and charged samples accrue only in episodes where $v$ is a coarse slot; every split node is therefore charged at least once and belongs to $\cV_{h(v)}$, so Lemmas~\ref{lem:membership} and~\ref{lem:count} apply to it.

\stephead{Counting splits.}
The root contributes one split, giving the ``$1+$'' term. For later splits at
scales $>r_\dagger$, sum the per-scale counts over the at most
$\log_2(2\sqrt d/r_\dagger)$ such scales (a geometric sum when $z>0$):
\begin{align*}
\sum_{h\ge1:\,r_h>r_\dagger}|\cV_h|
  &\le c_d\sum_{h\ge1:\,r_h>r_\dagger}N^{\mathrm{pack}}_{r_h}
     \EqComment{Lemma~\ref{lem:count}}\\
  &\le c_d'\,\packconst\,r_\dagger^{-z}\log\big(2\sqrt d/r_\dagger\big) .
     \EqComment{$N^{\mathrm{pack}}_{r_h}\le\packconst r_h^{-z}$; sum over $\le\log_2(2\sqrt d/r_\dagger)$ scales}
\end{align*}
For splits at scales $\le r_\dagger$, each consumes at least
$n_{\mathrm{split}}(r(v))\ge n_{\mathrm{split}}(r_\dagger)$ charged samples
of $v$. These are samples delivered while $v$ was the active leaf containing
the played witness. The sets of samples associated with distinct leaves are
disjoint and contain at most $B=NT$ samples in total. Hence there are at most
$NT/n_{\mathrm{split}}(r_\dagger)$ such splits.

\stephead{Optimizing $r_\dagger$.}
Choose $r_\dagger=\big(\packconst\log(2B^3)/(L^2NT)\big)^{1/(z+2)}\wedge\sqrt d$. If the minimum is the first expression, the two terms balance at $\tilde O(\packconst^{2/(z+2)}(L^2NT)^{z/(z+2)})$. If it is $\sqrt d$, the $h\ge1$ scale sum is \emph{empty} ($r_h\le\sqrt d/2$ for $h\ge1$), and the sample term obeys, in that branch ($L^2NT\le\packconst\log(2B^3)\,d^{-(z+2)/2}$),
\begin{align*}
\frac{L^2NT\,d}{8\log(2B^3)}
  &\le \tfrac18\,\packconst^{\frac2{z+2}}
      (L^2NT)^{\frac z{z+2}}
      \big(\log2B^3\big)^{\frac2{z+2}-1} ,
\end{align*}
where we factored
$L^2NT=(L^2NT)^{z/(z+2)}(L^2NT)^{2/(z+2)}$ and used the branch
condition on the second factor; the factor $d$ cancels. Thus the term is again
of the displayed form, and the root's ``$1+$'' covers the remaining split.
\end{proof}

\begin{lemma}[Signaling regret]
\label{lem:sync}
Each episode end triggers $N$ sequential broadcasts of $O(\log B)$ bits, each broadcast taking $O(\log B\cdot\log N)$ rounds by Lemma~\ref{lem:parallel}(i), i.e., $O(N\log B\log N)$ signaling rounds per episode and at most $N$ regret per signaling round. Adding the rank-assignment phase (Lemma~\ref{lem:ranks}) with $\delta:=1/B$,
\begin{align*}
\Reg^{\mathrm{sync}}_T\ \le\ c\,N^2\,\log B\,\log N\cdot E_T\ +\ c\,N^2\log(NB)\ +\ 1 .
\end{align*}
\end{lemma}

\begin{proof}
This follows from Lemmas~\ref{lem:parallel}, \ref{lem:ranks},
and~\ref{lem:episodes}. The trailing $+1$ accounts for failure during rank
assignment, whose probability $\delta=1/B$ contributes at most
$\delta\cdot NT=1$ to expected regret.
\end{proof}

\subsection{Proofs of the Upper Bounds}

\begin{proof}[Proof of Theorem~\ref{thm:ub}]
Under the dimension envelope, sum \eqref{eq:master} and
Lemma~\ref{lem:sync}. The main term is as displayed; the lower-order
communication term and the term from counting charged samples combine to
\begin{align*}
\tilde O\big(N(N{+}L)E_T\big)\ =\ \tilde O\big(N(N{+}L)\,\packconst^{2/(z+2)}(L^2NT)^{z/(z+2)}\big),
\end{align*}
and the remaining additive terms are $\tilde O(N^2)$ (rank assignment and
failure events) plus the root phase term. The latter is $\tilde O$ of the main
term outside the trivial regime, which is handled in the proof of
Lemma~\ref{lem:membership}.

The condition under which $N(N{+}L)E_T$ is dominated by the main term is
\begin{align*}
N(N{+}L)\,\packconst^{\frac2{z+2}}(L^2NT)^{\frac z{z+2}}
  &\le \packconst^{\frac1{z+2}}L^{\frac z{z+2}}(NT)^{\frac{z+1}{z+2}} ,
\end{align*}
i.e.\ $T\ge c\,\packconst\,L^{z}\,N^{z+1}(N{+}L)^{z+2}\cdot\polylog$, the regime stated in the theorem.
\end{proof}

\begin{proof}[Proof of Corollary~\ref{cor:minimax-match}]

\stephead{Worst case.}
$\X^{\mathrm{pack}}_r\subseteq\X$ and
$N_r(\X)\le c_d\max\{1,r^{-d}\}$ at every scale. We may therefore take
$z=d$ and $C\le c_d$ in Theorem~\ref{thm:ub}. Its leading term is
$\tilde O(L^{d/(d+2)}(NT)^{(d+1)/(d+2)})$, which matches the first term in
Theorem~\ref{thm:lb} up to logarithmic factors. Under the stated horizon
condition, Theorem~\ref{thm:ub} absorbs its additive terms into this leading
term.
\end{proof}

\begin{proposition}[\OCZ{} when each region yields one sample]
\label{prop:capacity-upper}
On the instances constructed for Theorem~\ref{thm:lb-capacity}, and under the
exact-movement assumption and placement solver of Theorem~\ref{thm:ub}, there is
$T_0=\mathrm{poly}_d(N,L,\min\{1,L\rho\}^{-1})$ such that
\[
\Reg_T
\le
\widetilde O_d\!\left(
N(L\rho)^{\frac d{d+2}}T^{\frac{d+1}{d+2}}
\right)
\qquad\text{for all }T\ge T_0 .
\]
\end{proposition}

\begin{proof}

\stephead{Why the uniform envelope cannot be used.}
For the instances of Appendix~\ref{app:lb-throughput} the natural target is ``$z=d$ with $\packconst=O(N\rho^d)$'', but no such envelope statement can hold. Indeed Definition~\ref{def:packdim} takes a supremum over all scales, and
\begin{align*}
\sup_{r\in(0,1]}r^dN^{\mathrm{pack}}_r\ \ge\ 1^d\cdot N^{\mathrm{pack}}_1\ \ge\ 1
\end{align*}
because $\X^{\mathrm{pack}}_1=\cP_{48NL}$ is nonempty: strict
near-optimal configurations exist by the definition of a supremum. Thus
$\packconst(d)=\Omega(1)$ on every instance, and $O(N\rho^d)$ is unattainable
whenever $N\rho^d\ll1$. We therefore use the covering count at each scale
directly. We first bound $N^{\mathrm{pack}}_{r_h}$ and then substitute these
bounds into \eqref{eq:master} and Lemma~\ref{lem:episodes}, without replacing
them by a uniform envelope.

\stephead{Per-scale counts.}
On this family $\sup\mu=\beta+\eps$ and
$\OPT_{N,\rho}=N(\beta+\eps)$. If
$x\in\cP_\delta$, take strict $\delta$-near-optimal configurations with one
coordinate converging to $x$. Continuity of $\mu$ and the bound
$\mu\le\beta+\eps$ imply
\begin{align*}
\delta\ \ge\ (\beta+\eps)-\mu(x).
\end{align*}
Taking the infimum over admissible $\delta$ gives
$\dpack(x)\ge(\beta+\eps)-\mu(x)$. Thus projection membership at a fine scale
forces the limiting slot itself to have nearly maximal reward; no weak forced
configuration is used.

Let $r_0:=\beta/(96NL)$. For $r<r_0$, membership $\dpack(x)\le48NLr<\beta/2$ forces $\mu(x)\ge\beta/2+\eps>0$, so $x$ lies strictly inside some region $\Omega_i$; moreover the needle supports sit inside the plateaus $B(u_i,R)$ where $g\equiv\beta$. Two sub-cases arise.

\emph{Scales below the needle height.} If $48NLr<\eps$, membership forces a needle contribution $\ge\eps-48NLr$, and since the needle is the cone $\eps-\tfrac L2\norm{x-p_i}$,
\begin{align*}
\eps-\tfrac L2\norm{x-p_i}\ \ge\ \eps-48NLr
  \ \implies\ \norm{x-p_i}\ \le\ 96Nr ,
\end{align*}
so $x$ lies within $96Nr$ of one of the $N$ sites, giving $N^{\mathrm{pack}}_r\le c_dN(96N)^d\le c_dN^{d+1}$.

\emph{Scales above the needle height.} If $\eps\le48NLr<\beta/2$,
membership forces $g(x)\ge\beta-48NLr$. Since $g$ decays at slope $\beta/R$,
this confines $x$ to $B(u_i,\tfrac32R)$, consisting of the plateau and a
collar of width at most $48NLr\cdot R/\beta\le R/2$. Hence
$N^{\mathrm{pack}}_r\le c_dN(R/r)^d$.

In both cases, using $R=\rho/4$,
\begin{align*}
N^{\mathrm{pack}}_r\ \le\ c_d\,N\Big(\big(\rho/r\big)^d+N^d\Big)\qquad\text{for all }r<r_0,
\end{align*}
while for $r\ge r_0$ we use the trivial $N^{\mathrm{pack}}_r\le c_d\max\{1,r^{-d}\}$.

\stephead{Inserting the counts.}
Split the scale sums in \eqref{eq:master} and Lemma~\ref{lem:episodes} at $r_0$. Scales $r_h\ge r_0$ contribute, to the play regret,
\begin{align*}
\sum_{r_h\ge r_0}c_dr_h^{-d}\Big(\frac{160\log(2B^3)}{Lr_h}+20Lr_h(N{+}1)\Big)
  \ \le\ c_d\Big(\frac{\log(2B^3)}{L\,r_0^{d+1}}+NL\big(1+r_0^{1-d}\big)\log\tfrac{2\sqrt d}{r_0}\Big)
  \ =:\ A_1 ,
\end{align*}
and to the split count at most $c_dr_0^{-d}\log(2\sqrt d/r_0)$; with $r_0=\beta/(96NL)$, $A_1=\tilde O\big(N^{d+1}(L^d{+}L)\beta^{-(d+1)}\big)$, all polylogarithmic in $T$.

Scales $r^*<r_h<r_0$ contribute the two families
\begin{align*}
c_d\,N\rho^d\,\frac{\log(2B^3)}{L\,(r^*)^{d+1}}\ +\ 20NLr^*T
\qquad\text{and}\qquad
\tilde O\Big(\frac{N^{d+1}}{Lr^*}\ +\ N^{d+2}L\Big),
\end{align*}
the first pair being the master trade-off with the \emph{effective constant} $C_{\mathrm{eff}}=c_dN\rho^d$ (plus the corresponding $\mathrm{LO}_1$ and episode terms with $C_{\mathrm{eff}}$), the second a $z{=}0$-type remainder from the $N^{d+1}$ term.

Optimizing $r^*=\big(C_{\mathrm{eff}}\log(2B^3)/(L^2NT)\big)^{1/(d+2)}$ (for $T\ge T_0$ one has $r^*<r_0$, so the scale split is consistent) makes the master pair equal to
\begin{align*}
\tilde O\big((N\rho^d)^{\frac1{d+2}}L^{\frac d{d+2}}(NT)^{\frac{d+1}{d+2}}\big)\ =\ \tilde O\big(N\,(L\rho)^{\frac d{d+2}}\,T^{\frac{d+1}{d+2}}\big),
\end{align*}
by the following exponent identity.

\begin{claim}[Exponent identity]
$(N\rho^d)^{1/(d+2)}(NT)^{(d+1)/(d+2)}=N\rho^{d/(d+2)}T^{(d+1)/(d+2)}$.
\end{claim}

\begin{proof}[Proof of Claim]
\begin{align*}
(N\rho^d)^{\frac1{d+2}}(NT)^{\frac{d+1}{d+2}}
  &= N^{\frac1{d+2}}\rho^{\frac d{d+2}}\cdot N^{\frac{d+1}{d+2}}T^{\frac{d+1}{d+2}}
     \EqComment{distribute the two powers}\\
  &= N^{\frac1{d+2}+\frac{d+1}{d+2}}\,\rho^{\frac d{d+2}}\,T^{\frac{d+1}{d+2}}
     \EqComment{collect the $N$ exponents}\\
  &= N\,\rho^{\frac d{d+2}}\,T^{\frac{d+1}{d+2}} .
     \EqComment{$\tfrac1{d+2}+\tfrac{d+1}{d+2}=\tfrac{d+2}{d+2}=1$}
\end{align*}
\end{proof}

The remaining terms are $A_1$, the $z=0$ remainder at this $r^*$, the
$\mathrm{LO}_1$ term with $C_{\mathrm{eff}}$, the splits at coarser scales,
and the signaling cost $N(N+L)E_T$, where
\[
E_T=\tilde O\!\left(
C_{\mathrm{eff}}^{2/(d+2)}(L^2NT)^{d/(d+2)}
+r_0^{-d}+N^{d+1}\right).
\]
Each term is polylogarithmic in $T$ or grows at most as
$T^{d/(d+2)}$, with a polynomial prefactor in $(N,L,1/\beta)$. Hence all
are dominated by the preceding display when
$T\ge T_0=\mathrm{poly}_d\big(N,L,(\min\{1,L\rho\})^{-1}\big)$; recall that
$\beta=\min\{1,LR\}/2\ge\min\{1,L\rho\}/8$.

This matches Theorem~\ref{thm:lb-capacity}: for $L\rho\le1$ the displays agree
exactly. For $L\rho>1$, the same expression applies once
$T\ge C_d(L\rho)^d$, a condition included in $T_0$. On this family, with exact
movement, the placement solver, and the stated lower bound on $T$, the
decentralized regret differs from the centralized learning bound only by the
displayed communication terms.
\end{proof}

\section{A Lower Bound for a Given Projected Dimension}
\label{app:zlb}

We now match the exponent in the upper bound for classes with an integer
projected dimension $z\in\{1,\ldots,d\}$.

\begin{theorem}[Exponent lower bound at projected dimension $z$]
\label{thm:zlb}
Fix $d\ge1$, an integer $z\in\{1,\dots,d\}$, and $N\ge2$. There are constants $c_d,c_d',C_d$ such that the following holds whenever $\rho\le c_dN^{-1/d}$. Let $N_s:=\min\{\lceil N/2\rceil,\lfloor c_d\rho^{-z}\rfloor\}$ and suppose
\[
N_sT\ \ge\ C_d\,L^{-2}\rho^{-(z+2)}
\qquad\text{and}\qquad
T\ \ge\ C_d\,N^{2/z}L^{-2},\qquad L\ \le\ N^{1/d}.
\]
Then there is a family $\mathcal M_z$ of $L$-Lipschitz instances on $[0,1]^d$, each satisfying Assumption~\ref{ass:feasible}, each with $\packdim(\mu)\le z$ and $\packconst(z)\le N^{C_d}$, such that every policy, possibly centralized and observing all agents' feedback, satisfies
\[
\sup_{\mu\in\mathcal M_z}\ \Reg_T(\pi;\mu)\ \ge\ c_d\,\Big(\frac{N_s}{N}\Big)^{\frac{1}{z+2}}\,L^{\frac z{z+2}}\,(N_sT)^{\frac{z+1}{z+2}} .
\]
In particular, when $N\le c_d\rho^{-z}$ (always true for $z=d$), $N_s=\lceil N/2\rceil$ and the rate is $c_d\,L^{z/(z+2)}(NT)^{(z+1)/(z+2)}$, matching Theorem~\ref{thm:ub} on this class up to factors polynomial in $N$ and polylogarithmic in $T$.
\end{theorem}

\begin{proof}

\stephead{Construction.}
Set the anchor spacing and base height
\begin{align*}
s_a\ :=\ c_1N^{-1/d}\quad(\ge4\rho\ \text{by hypothesis, for suitable }c_1),
\qquad
H\ :=\ \min\{\tfrac12,\ Ls_a/16\} .
\end{align*}

Fix the $z$-dimensional sheet
\[
S\ :=\ [\tfrac18,\tfrac38]^z\times\{p_0\},\qquad p_0\in[\tfrac18,\tfrac38]^{d-z}\ \text{fixed},
\]
and place anchors $a_1,\dots,a_A$ (with $A:=N-N_s$) on a grid of spacing $s_a$ inside $[\tfrac58,\tfrac78]^d$; for $c_1$ small enough, $A\le N$ such anchors exist, all at distance $\ge\tfrac18$ from $S$.

Define the base cone
\[
g(x)\ :=\ \Big(H-\tfrac L2\cdot\dist\big(x,\ S\cup\{a_1,\dots,a_A\}\big)\Big)_+ ,
\]
which is $(L/2)$-Lipschitz, equals $H$ on $S$ and at each anchor, and vanishes at distance $\ge 2H/L\le s_a/8$ from $S\cup\{a_i\}$. In particular the anchor cones are pairwise disjoint and disjoint from the sheet's slab neighborhood.

Choosing the theorem's geometric constant small enough also gives
$3^dN<M(\X,\rho)$: the grid $(2\rho\mathbb Z)^d\cap[0,1]^d$ has at least
$(2\rho)^{-d}>3^dN$ points.  Thus every constructed instance satisfies
Assumption~\ref{ass:feasible}, independently of its rewards.

Now plant the needles. Let $\eps''\in(0,\min\{H/2,\ L\rho/4\}]$ and $w'':=2\eps''/L\le\rho/2$. Partition the sheet into $N_s$ subsheets (blocks) of side $\Theta(N_s^{-1/z})$ with pairwise distances $\ge4\rho$ between blocks (possible since $N_s\le c_d\rho^{-z}$, adjusting constants).

Within block $i$, place $K$ candidate sites $q_{i,1},\dots,q_{i,K}$ on the sheet with pairwise distances $\ge2w''$, so that the open supports $B^\circ(q_{i,m},w'')$ are pairwise disjoint. A pitch-$2w''$ grid on the block makes this possible for
\[
K\ \le\ c_z\big(N_s^{-1/z}/w''\big)^{z}\ =\ \frac{c_z}{N_s\,(w'')^{z}} .
\]

For $\theta=(\theta_1,\dots,\theta_{N_s})\in(\{0\}\cup[K])^{N_s}$ define
\[
\mu_\theta(x)\ :=\ g(x)\ +\ \sum_{i:\,\theta_i\ne0}\big(\eps''-\tfrac L2\,\norm{x-q_{i,\theta_i}}\big)_+ ,
\]
where the symbol $\theta_i=0$ plants no needle in block $i$.

Each needle is a slope-$(L/2)$ cone of height $\eps''$ with open support $B^\circ(q_{i,\theta_i},w'')$, $w''=2\eps''/L$, centered on $S$. Needle supports are pairwise disjoint (pitch $2w''$ within a block, $4\rho$ across blocks), and both $g$ and every needle have slope $L/2$, so $\mu_\theta$ is $L$-Lipschitz, with values in $[0,H+\eps'']\subseteq[0,1]$.

\stephead{Benchmark.}
Let $N_\theta:=|\{i:\theta_i\ne0\}|$. Consider the configuration consisting of
the $A$ anchors and one point from each sheet block. In block $i$, use the
planted site when $\theta_i\ne0$ and the block center otherwise. This
configuration is strictly feasible: anchors are pairwise $s_a\ge4\rho$ apart,
sheet points in distinct blocks are $\ge4\rho$ apart, and anchors are at
distance $\ge\tfrac18$ from the sheet. All $N=A+N_s$ points lie where $g=H$,
so the configuration has value $NH+N_\theta\eps''$.

Conversely, we cap the value of an arbitrary round. Needle supports are open balls of radius $w''\le\rho/2$, so any two agents inside one support are within $2w''\le\rho$ of each other and collide; hence at most one agent earns inside each planted support, and every agent earns at most $H$ from the base. Thus every joint action has expected reward at most $NH+N_\theta\eps''$, matching the strictly feasible value. Therefore
\[
\OPT_{N,\rho}(\mu_\theta)\ =\ NH+N_\theta\eps'' .
\]

\stephead{Regret and information.}
Argue exactly as in Appendix~\ref{app:lb-global}. The base part $NH$ of the benchmark is collected at best in full and only reduces regret, so, with $H_i$ counting the rounds with an informative sample in $B^\circ(q_{i,\theta_i},w'')$,
\[
\Reg_T(\theta)\ \ge\ \eps''\sum_{i:\,\theta_i\ne0}\E_\theta[T-H_i] .
\]

Draw $\theta$ from the product prior of Lemma~\ref{lem:needle-prior}. For every $i,m,\theta_{-i}$, the environments $(0,\theta_{-i})$ and $(m,\theta_{-i})$ differ only in the means of informative samples in $B^\circ(q_{i,m},w'')$, by at most $\eps''$; all $N_sK$ candidate supports are pairwise disjoint; and at most $N$ informative samples arrive per round, so $\sum_in_{(i)}\le NT$ almost surely in every environment.

Apply Lemma~\ref{lem:needle-prior} with $J:=N_s$, $n_{\mathrm{tot}}:=NT$, and
\[
K\ :=\ \big\lceil32(\eps'')^2\,NT/N_s\big\rceil\ \vee\ \big\lceil8N/N_s\big\rceil .
\]
This gives
\begin{align*}
\sum_{i=1}^{N_s}\E_\pi\big[\1\{\theta_i\ne0\}H_{i,\theta_i}\big]
  &\le \frac{NT}{K}+\frac{T\eps''}{4}\sqrt{\frac{2N_s\,NT}{K}}
     \EqComment{Lemma~\ref{lem:needle-prior}}\\
  &\le \frac{N_sT}{8}+\frac{N_sT}{16} ,
\end{align*}
Here $K\ge8N/N_s$ controls the first term, while
$K\ge32(\eps'')^2NT/N_s$ gives
$\sqrt{2N_sNT/K}\le N_s/(4\eps'')$ for the second.

Averaging the regret bound (in which $H_i=H_{i,\theta_i}$) over the prior, and using $\PP_\pi(\theta_i\ne0)=\tfrac12$,
\begin{align*}
\sup_\theta\Reg_T\ \ge\ \E_\pi[\Reg_T]
  &\ge \eps''\Big(\frac{N_sT}2-\frac{3N_sT}{16}\Big)
     \EqComment{$\tfrac12\sum_iT-\sum_i\E_\pi[\1\{\theta_i\ne0\}H_{i,\theta_i}]$, previous display}\\
  &\ge \frac{\eps''N_sT}4 .
     \EqComment{$\tfrac12-\tfrac3{16}=\tfrac5{16}\ge\tfrac14$}
\end{align*}

\stephead{Choosing $\eps''$.}
The bound just displayed is valid provided the per-block site capacity
accommodates $K$.  Shrinking the geometric constant $c_z$ absorbs both the
ceiling and the factor $2$ below, so it is enough to verify the ceiling branch
$32(\eps'')^2NT/N_s$ against
$c_z\big(N_s^{-1/z}/(2w'')\big)^z$ and then verify the floor branch separately.
Substituting $w''=2\eps''/L$, the ceiling constraint reads, up to this absorbed
constant, as follows:
\begin{align*}
\frac{32(\eps'')^2NT}{N_s}\ &\le\ \frac{c_z}{N_s}\Big(\frac L{4\eps''}\Big)^{z}
     \EqComment{$K\le c_z(N_s^{-1/z}/(2w''))^z$ with $w''=2\eps''/L$}\\
32(\eps'')^2NT\ &\le\ c_z\Big(\frac L{4\eps''}\Big)^{z}
     \EqComment{multiply through by $N_s$}\\
32(\eps'')^2NT\cdot(\eps'')^{z}\ &\le\ c_z\,\frac{L^z}{4^z}
     \EqComment{$(L/4\eps'')^z=L^z/(4^z(\eps'')^z)$; multiply by $(\eps'')^z$}\\
(\eps'')^{z+2}\ &\le\ \frac{c_z}{32\cdot4^z}\cdot\frac{L^z}{NT}
     \EqComment{collect $\eps''$-powers, divide by $32NT$}\\
\eps''\ &\le\ c_z'\,L^{\frac z{z+2}}(NT)^{-\frac1{z+2}} ,
     \EqComment{$(z{+}2)$-th root, $c_z':=(c_z/(32\cdot4^z))^{1/(z+2)}$}
\end{align*}
each step being reversible, so the last line is the announced equivalent of
the ceiling-capacity constraint up to the fixed constants just described.

Take $\eps''$ equal to this bound. Then
\begin{align*}
\Reg\ &\ge\ \tfrac14\eps''N_sT
     \EqComment{averaged regret bound above}\\
  &= c\,L^{z/(z+2)}(NT)^{-1/(z+2)}\,N_sT
     \EqComment{$\eps''=c_z'\,L^{z/(z+2)}(NT)^{-1/(z+2)}$}\\
  &\ge c\,L^{z/(z+2)}(N_sT)^{(z+1)/(z+2)} ,
     \EqComment{$N_s\le N\le2N_s$ when $N_s=\lceil N/2\rceil$}
\end{align*}
using $N_s\le N\le2N_s$ when $N_s=\lceil N/2\rceil$.

In the truncated case $N_s=\lfloor c\rho^{-z}\rfloor$, no such comparison is available, but the exact identity
\begin{align*}
(NT)^{-1/(z+2)}\,N_sT
  &= N^{-1/(z+2)}\,N_s\,T^{(z+1)/(z+2)}
     \EqComment{$T\cdot T^{-1/(z+2)}=T^{(z+1)/(z+2)}$}\\
  &= (N_s/N)^{1/(z+2)}\,N_s^{(z+1)/(z+2)}\,T^{(z+1)/(z+2)}
     \EqComment{$N_s=N_s^{1/(z+2)}\,N_s^{(z+1)/(z+2)}$}\\
  &= (N_s/N)^{1/(z+2)}\,(N_sT)^{(z+1)/(z+2)}
\end{align*}
gives exactly the $(N_s/N)^{1/(z+2)}$ prefactor displayed in the theorem, which equals a constant when $N_s=\lceil N/2\rceil$.

It remains to verify the standing constraints on $\eps''$.

\begin{claim}[Parameter constraints]
Under the theorem's hypotheses, the choice $\eps''=c_z'\,L^{z/(z+2)}(NT)^{-1/(z+2)}$ satisfies
\emph{(A)} $\eps''\le L\rho/4$; \quad
\emph{(B)} $\eps''\le H/2$; \quad and \quad
\emph{(C)} the floor capacity $8N/N_s\le c_z(N_s^{-1/z}/w'')^z$.
\end{claim}

\begin{proof}[Proof of Claim]
\emph{(A) $\eps''\le L\rho/4$.} Substituting $\eps''$ and raising to the $(z{+}2)$-th power,
\begin{align*}
\eps''\ \le\ \frac{L\rho}4
  \quad&\Longleftrightarrow\quad NT\ \ge\ C_dL^{-2}\rho^{-(z+2)}
     \EqComment{$c_z'L^{z/(z+2)}(NT)^{-1/(z+2)}\le L\rho/4$}\\
  &\Longleftarrow\quad N_sT\ \ge\ C_dL^{-2}\rho^{-(z+2)} .
     \EqComment{first hypothesis, and $NT\ge N_sT$}
\end{align*}

\emph{(B) $\eps''\le H/2$.} The hypothesis $L\le N^{1/d}$ (with $c_1\le8$) gives $Ls_a/16=(c_1/16)LN^{-1/d}\le\tfrac12$, so $H=Ls_a/16\ge cLN^{-1/d}$. Hence
\begin{align*}
\eps''\ \le\ \frac H2
  \quad&\Longleftarrow\quad \eps''\ \le\ cLN^{-1/d}
     \EqComment{$H/2\ge cLN^{-1/d}$}\\
  &\Longleftrightarrow\quad NT\ \ge\ cN^{(z+2)/d}L^{-2}
     \EqComment{substitute $\eps''$, raise to the $(z{+}2)$}\\
  &\Longleftarrow\quad T\ \ge\ C_dN^{2/z}L^{-2} .
     \EqComment{gives $NT\ge C_dN^{1+2/z}L^{-2}$; and $1+2/z\ge(z+2)/d$ as $z\le d$}
\end{align*}

\emph{(C) Floor capacity.} Since $(N_s^{-1/z}/w'')^z=1/(N_s(w'')^z)$ and $w''=2\eps''/L$,
\begin{align*}
\frac{8N}{N_s}\ \le\ c_z\Big(\frac{N_s^{-1/z}}{w''}\Big)^z
  \quad&\Longleftrightarrow\quad (w'')^z\ \le\ \frac{c_z}{8N}
     \EqComment{multiply by $N_s(w'')^z/8N$}\\
  &\Longleftrightarrow\quad \eps''\ \le\ cLN^{-1/z}
     \EqComment{$w''=2\eps''/L$}\\
  &\Longleftarrow\quad T\ \ge\ C_dN^{2/z}L^{-2} ,
     \EqComment{substituting $\eps''\le\eps''_{\max}:=c(L^z/(NT))^{1/(z+2)}$ and simplifying}
\end{align*}
the last implication as in part (B).
\end{proof}

\stephead{Projected dimension of the family.}
Fix $\mu_\theta\in\mathcal M_z$ and let
$\delta\ge0$. We first record two value caps for coordinates in
$\cP_\delta$. If $x\in\cP_\delta$, there are strict configurations whose
values approach at least $\OPT_{N,\rho}-\delta$ and with one coordinate
approaching $x$. Every coordinate contributes at most $H$ in base reward, and
the total needle bonus is at most $N_\theta\eps''$. Continuity therefore gives
\begin{equation}
\label{eq:zlb-proj-base}
\delta\ \ge\ H-\mu_\theta(x).
\end{equation}
If $x$ lies in a planted open support centered at $q$, then nearby coordinates
exclude every other point from that same support. The remaining coordinates
collect at most $(N-1)H+(N_\theta-1)\eps''$, so the sharper limit bound is
\begin{equation}
\label{eq:zlb-proj-needle}
\delta\ \ge\ H+\eps''-\mu_\theta(x).
\end{equation}
These are direct consequences of near-optimal strict configurations; no weak
forced optimum is introduced.

Set $r_H:=H/(48NL)$. A point with $\mu_\theta(x)=0$ satisfies
$\dpack(x)\ge H$ by \eqref{eq:zlb-proj-base}, so it cannot belong to
$\cP_{48NLr}$ when $r<r_H$. Under $L\le N^{1/d}$ and our choice of constants,
$H=Ls_a/16$, whence
\[
r_H=\frac{s_a}{768N}\ge cN^{-1-1/d}.
\]

For $r<r_H$, take $x\in\cP_{48NLr}$. Outside all needle supports,
$\mu_\theta(x)=g(x)$, so \eqref{eq:zlb-proj-base} and the cone formula give
\[
\frac L2\min\{\dist(x,S\cup\{a_i\}),2H/L\}\le48NLr<H.
\]
The capped branch is impossible, and hence
$\dist(x,S\cup\{a_i\})\le96Nr$. Inside a planted support,
\eqref{eq:zlb-proj-needle} and
\[
H+\eps''-\mu_\theta(x)
 =\frac L2\bigl(\dist(x,S)+\norm{x-q}\bigr)
 \ge L\dist(x,S)
\]
give $\dist(x,S)\le48Nr$. Thus
\begin{equation}
\label{eq:zlb-proj-neighborhood}
\cP_{48NLr}\subseteq
\{x:\dist(x,S\cup\{a_i\})\le96Nr\},
\qquad r<r_H.
\end{equation}

\begin{claim}[Covering count]
For $r<r_H$, the $r$-covering number of the $(96Nr)$-neighborhood of $S\cup\{a_i\}$ is at most $N^{c_d}\,r^{-z}$.
\end{claim}

\begin{proof}[Proof of Claim]
The neighborhood is the union of $A\le N$ anchor balls of radius $96Nr$ and the slab of thickness $96Nr$ around the $z$-dimensional sheet $S$. Covering each piece by $r$-balls,
\begin{align*}
N_r(\text{neighborhood})
  &\le \underbrace{Nc_d(96N)^d}_{\text{anchors}}\\
  &\quad+\underbrace{c_zr^{-z}c_d(96N)^{d-z}}_{\text{sheet slab}}\\
  &\le N^{c_d}\,r^{-z} .
\end{align*}
The first term covers the $N$ anchor neighborhoods; the second uses $r^{-z}$
cells along the sheet and $(96N)^{d-z}$ transverse cells. Both are
$\mathrm{poly}(N)r^{-z}$.
\end{proof}

By \eqref{eq:zlb-proj-neighborhood}, the claim gives
$r^zH_\mu(r)\le N^{c_d}$ for all $r<r_H$. For $r\ge r_H$ we instead cover all of $\X$:
\begin{align*}
r^zN_r(\X)\ &\le\ r^z\cdot c_dr^{-d}
     \EqComment{$N_r(\X)\le c_dr^{-d}$}\\
  &= c_d\,r^{z-d}\\
  &\le c_d\,r_H^{z-d}
     \EqComment{$r\ge r_H$ and $z-d\le0$}\\
  &\le N^{c_d} .
     \EqComment{$r_H\ge cN^{-1-1/d}$}
\end{align*}

Hence $r^zH_\mu(r)\le N^{C_d}$ at every scale, so
$\packdim\le z$ with $\packconst(z)\le N^{C_d}$.
\end{proof}

\begin{remark}[The fine regime and $z=0$]
Below the stated threshold for $N_sT$, keeping the needle supports narrower
than $\rho$ requires capping their height. We expect the choice
$\eps''=L\rho/4$ to yield $\Reg=\Omega(L\rho\,N_sT)$, but we have not
completed the benchmark accounting when several agents occupy one needle.
The theorem excludes this regime. For $z=0$, the sheet reduces to finitely
many sites and the statement follows from finite-armed multiple-play lower
bounds \citep{anantharam1987asymptotically,kveton2015tight}. For the classes in
Theorem~\ref{thm:lb-capacity}, Proposition~\ref{prop:capacity-upper} gives the
matching upper bound by using $C_{\mathrm{eff}}=O(N\rho^d)$ in the profile
calculation. Characterizing the crossover for every $(z,\packconst)$ remains
open.
\end{remark}

\section{Computing the Best Current Placement}
\label{app:computation}

\subsection{Why exact optimization is hard}

\begin{proposition}
\label{prop:hardness}
For $d\ge2$, the selection problem \eqref{eq:selection} with given cell scores
is NP-hard. On the $0$--$1$ instances used in the reduction, finding a legal
choice whose score is less than $1/2$ below the best score is also NP-hard.
\end{proposition}

\begin{proof}

\stephead{Reduction.}
Reduce from maximum independent set on unit-disk graphs, NP-complete even with the disk representation given \citep{clark1990unit}. Given distinct rational centers $p_1,\dots,p_n$ (adjacent iff $\norm{p_i-p_j}\le\rho_0$, after rescaling into $[0,1]^d$) and a target $m$, first dispose of the trivial complete-graph instances directly. Otherwise pick a rational $q$ strictly between $\rho_0^2$ and $\min\{\norm{p_i-p_j}^2:\norm{p_i-p_j}^2>\rho_0^2\}$ (polynomial time, comparing squared distances) and give the selection instance collision radius $\rho:=\sqrt q$. We encode this algebraic radius by the rational square $q$; every distance test compares a rational squared distance with $q$ and is exact in polynomial bit complexity.

Then the disk graph is unchanged, adjacency becomes $\norm{p_i-p_j}<\rho$, and every pairwise distance now differs from $\rho$ in \emph{squared} value by a positive rational, so
\[
s\ :=\ \min_{i\ne j}\big|\norm{p_i-p_j}-\rho\big|\ >\ 0
\]
is certified positive.  A dyadic lower bound on $s$ with polynomial bit length
is obtained from the minimum nonzero rational squared-distance gap and
$|a-b|=|a^2-b^2|/(a+b)$.

Build an adaptive dyadic tree by splitting only leaves that still contain an
input center, until every $p_i$ lies in its own active leaf of diameter below
$\tfrac12\min\{s,\rho\}$.  This uses $O(nh)$ nodes at depth
$h=O(\log(1/\min\{s,\rho\}))$, hence polynomially many nodes.  Give these
leaves $\bar U$-value $1$ and all other active leaves value $0$; set $N:=m$
and add $m$ far-away parking leaves of value $0$ to guarantee feasibility.

\stephead{Feasibility of the constructed leaves.}
Write $\mathrm{diam}$ for the common leaf diameter, so $2\,\mathrm{diam}<\min\{s,\rho\}$. Fix witnesses $y_i,y_j$ in the leaves of $p_i,p_j$.

\begin{claim}[Distance comparison]
Witnesses in the leaves of two \emph{adjacent} centers are infeasible; witnesses in the leaves of two \emph{non-adjacent} centers are feasible; and two witnesses in a single leaf are infeasible.
\end{claim}

\begin{proof}[Proof of Claim]
\emph{Adjacent centers.} Then $\norm{p_i-p_j}\le\rho-s$, so
\begin{align*}
\norm{y_i-y_j}\ &\le\ (\rho-s)+2\,\mathrm{diam}
     \EqComment{each $y$ within $\mathrm{diam}$ of its center; $\norm{p_i-p_j}\le\rho-s$}\\
  &<\ (\rho-s)+s
     \EqComment{$2\,\mathrm{diam}<\min\{s,\rho\}\le s$}\\
  &=\ \rho ,
\end{align*}
hence the pair is infeasible.

\emph{Non-adjacent centers.} Then $\norm{p_i-p_j}\ge\rho+s$, so
\begin{align*}
\norm{y_i-y_j}\ &\ge\ (\rho+s)-2\,\mathrm{diam}
     \EqComment{reverse triangle; $\norm{p_i-p_j}\ge\rho+s$}\\
  &>\ (\rho+s)-s
     \EqComment{$2\,\mathrm{diam}<\min\{s,\rho\}\le s$}\\
  &=\ \rho ,
\end{align*}
hence the pair is feasible.

\emph{Same leaf.} Two witnesses $y,y'$ in one leaf satisfy
\begin{align*}
\norm{y-y'}\ &\le\ \mathrm{diam}
     \EqComment{both in a leaf of diameter $\mathrm{diam}$}\\
  &<\ \tfrac12\min\{s,\rho\}\ \le\ \tfrac\rho2\ <\ \rho ,
\end{align*}
so no value-$1$ leaf is doubly occupied.
\end{proof}

Allowing the witnesses to move therefore gives the same decision as using the
centers, and a selection of value
$m$ exists iff an independent set of size $m$ exists. The construction can be
placed in one small subcube and scaled so that $m$ mutually separated zero-value
parking leaves fit in a disjoint reserved subcube; scaling preserves adjacency
and has polynomial bit complexity. We prescribe the index values directly
because the reduction concerns the selection problem in
\eqref{eq:selection}. Since the optimum is integral, additive error below $1/2$
distinguishes the two cases. (In $d=1$, the finite point-witness problem is
polynomial by interval scheduling. The proposition makes no claim about an
exact dynamic program for arbitrary movable cells.)
\end{proof}

\subsection{A polynomial-time greedy alternative}

The blocker argument below is a continuous geometric instance of the bounded
exchange principle underlying $k$-extendible systems
\citep{mestre2006greedy}. We give a direct proof because selections here
consist of active cells together with movable witnesses.

For fixed $d$, one greedy step can be implemented by scanning active leaves in
decreasing index order and testing whether
$C(v)\setminus\bigcup_{i<k}B(y_i,\rho)$ is nonempty. Arrangements of a fixed-
dimensional box and finitely many balls give a polynomial-time feasibility test
and a witness in the usual exact algebraic model; the running time is
polynomial in the current tree size and the coordinate bit complexity.

\begin{lemma}[Greedy $(3^d{+}1)^{-1}$-approximation]
\label{lem:greedy}
Suppose the leaf indices are nonnegative, as they are on the concentration
event by Lemma~\ref{lem:opt-width}(i). Consider the following greedy rule:
repeat the following step $N$ times. Among all (leaf, witness) pairs $(v,y)$,
$y\in C(v)$, with
$y$ at distance $>\rho$ from all previously chosen witnesses, choose one whose
index $\bar U(v)$ is within $\zeta/N$ of the best available (ties by the public
rule; the $\zeta/N$ slack ensures existence, as in
Remark~\ref{rem:witness-grid}). If $3^dN<M(\X,\rho)$ the rule always completes,
and its value satisfies
$\sum_{j}\bar U(v^{\mathrm{grd}}_j)\ \ge\ (3^d+1)^{-1}\sup_{(S,Y)}\sum_j\bar U(v_j)\ -\ \zeta$.
\end{lemma}

\begin{proof}

\stephead{Completion.}
After $k<N$ picks, each chosen witness excludes at most $3^d$ points of a maximum $\rho$-separated set (by the volume argument of Lemma~\ref{lem:displace}), so the $k$ picks exclude at most
\begin{align*}
3^dk\ &<\ 3^dN
     \EqComment{$k<N$}\\
  &<\ M(\X,\rho)
     \EqComment{hypothesis $3^dN<M(\X,\rho)$}
\end{align*}
of them. Hence an unexcluded point remains. It belongs to an active leaf and
forms a feasible (leaf, witness) pair, so the rule completes.

\stephead{Approximation.}
Fix any feasible $(S^\star,Y^\star)$. We charge each optimal pair $(v^\star_j,y^\star_j)$ to a greedy pick, splitting on whether the pair is ever blocked.

\emph{Pairs blocked by proximity.} If some greedy pick's witness lands within $\rho$ of $y^\star_j$, charge the pair to the \emph{first} such pick. That pick was made while $(v^\star_j,y^\star_j)$ was still feasible, so the pick's index is at least $\bar U(v^\star_j)-\zeta/N$.

\emph{Pairs never blocked.} If no greedy witness ever lands within $\rho$ of $y^\star_j$, the pair remained feasible throughout, so \emph{every} greedy pick's index is at least $\bar U(v^\star_j)-\zeta/N$. Assign these pairs injectively to the $N$ greedy picks (there are at most $N$ of them).

\begin{claim}[At most $3^d+1$ charges per pick]
Each greedy pick receives at most $3^d$ proximity charges and at most one never-blocked charge.
\end{claim}

\begin{proof}[Proof of Claim]
Optimal witnesses within $\rho$ of one point (a greedy pick's witness) are pairwise $>\rho$ separated, so by the volume argument of Lemma~\ref{lem:displace} there are at most $3^d$ of them; this caps the proximity charges. The injective never-blocked assignment adds at most one further charge per pick.
\end{proof}

Every charge is dominated by its pick's index plus $\zeta/N$, and each pick carries at most $3^d+1$ charges, so summing over the (at most $N$) picks,
\begin{align*}
\sum_j\bar U(v^\star_j)\ &\le\ (3^d+1)\sum_j\bar U(v^{\mathrm{grd}}_j)+\zeta(3^d+1) .
     \EqComment{$\le3^d+1$ charges/pick, each of value $\le\bar U(v^{\mathrm{grd}})+\zeta/N$; $N\cdot\tfrac{\zeta}N=\zeta$}
\end{align*}
Take the supremum over $(S^\star,Y^\star)$ and divide by $3^d+1$; the additive
term becomes exactly $\zeta$.
\end{proof}

\begin{theorem}[$\alpha$-regret version of Theorem~\ref{thm:ub}]
\label{thm:alpha}
Under Assumption~\ref{ass:feasible} and all other conditions of
Theorem~\ref{thm:ub} except Assumption~\ref{ass:oracle}, let
$\alpha:=(3^d+1)^{-1}$ and run \OCZ{} with the greedy rule of
Lemma~\ref{lem:greedy} in place of Assumption~\ref{ass:oracle}. Define
\[
\Reg^\alpha_T:=\alpha T\,\OPT_{N,\rho}(\mu)
  -\E\!\left[\sum_{t,j}R^{(j)}_t\right].
\]
For $\epsilon\ge0$, let
\[
\cC^\alpha_\epsilon
 :=\{X\in\cF_\rho:F_\mu(X)\ge\alpha\OPT_{N,\rho}-\epsilon\},
\qquad
\cP^\alpha_\epsilon
 :=\overline{\bigcup_{X\in\cC^\alpha_\epsilon}\{x_1,\ldots,x_N\}},
\]
and set $H^\alpha_\mu(r):=N_r(\cP^\alpha_{48NLr})$. Then the profile
bound of Theorem~\ref{thm:ub} holds for $\Reg^\alpha_T$ with $H_\mu$
replaced by $H^\alpha_\mu$. In particular, if
$H^\alpha_\mu(r)\le\packconst^\alpha r^{-z^\alpha}$, its dimension
corollary holds with $(z,\packconst)$ replaced by
$(z^\alpha,\packconst^\alpha)$.
\end{theorem}

\begin{proof}[Proof sketch]

Work first on the concentration event $\cE$.  Lemma~\ref{lem:opt-width}(i)
makes every leaf index nonnegative there, so Lemma~\ref{lem:greedy} applies.

\emph{Greedy optimism.} By Lemma~\ref{lem:greedy} and Lemma~\ref{lem:config-opt}'s first display,
\begin{align*}
\sum_j\bar U(v_j)\ &\ge\ \alpha\max_{(S,Y)}\sum\bar U-\zeta
     \EqComment{Lemma~\ref{lem:greedy}}\\
  &\ge\ \alpha\,\OPT_{N,\rho}-\zeta .
     \EqComment{Lemma~\ref{lem:config-opt}'s first display}
\end{align*}
The per-round $\alpha$-regret is then at most $\zeta+\sum_jw_j$.

\emph{Membership.} For a coarse slot, the selected strict tuple $Y$ satisfies
\[
F_\mu(Y)\ge\alpha\OPT_{N,\rho}
  -\bigl(\zeta+\textstyle\sum_iw_i\bigr)
  \ge\alpha\OPT_{N,\rho}-48NLr_j.
\]
Thus $Y\in\cC^\alpha_{48NLr_j}$ and
$y_j\in\cP^\alpha_{48NLr_j}$. The covering count, charge bound, episode count,
and signaling arguments are otherwise unchanged. This is the usual distinction
between standard regret and approximation regret in combinatorial bandits
\citep{chen2013combinatorial,kveton2015tight}, with the near-optimal
configuration set projected onto the continuous domain $\X$.
On $\cE^c$, cumulative $\alpha$-pseudo-regret is at most $\alpha NT\le NT$;
the same failure-probability calculation as in Theorem~\ref{thm:ub} adds only
$O_d(1)$ to the expectation.
\end{proof}

\subsection{What the solver assumption means}
Theorem~\ref{thm:ub} describes the regret that is statistically possible when
the placement problem can be solved after every update. Existing approximation
schemes for finite unit-disk or unit-ball graphs do not directly solve our
problem: \eqref{eq:selection} chooses points that may move anywhere inside
their cells, and their separation can exceed $\rho$ by an arbitrarily small
amount. Rounding the points to a fixed polynomial-size grid can turn a legal
choice into a collision. Requiring a fixed amount of extra separation can
discard cells with total score bounded away from zero. The Lipschitz condition
controls rewards inside a cell, but the optimization objective uses the cell's
upper bound. A polynomial-time theorem with nearly exact selection would need
an additional lower bound on the available separation and a proof that a
finite grid preserves the best score. Without such an assumption, our
polynomial-time result is the greedy approximation guarantee above.

\section{Extended Related Work}
\label{app:related}

\paragraph{Finite-armed multiplayer bandits with collisions.}
The model arose in cognitive-radio applications
\citep{anandkumar2011distributed,jouini2010upper,avner2014concurrent,cogradio}.
\citet{rosenski2016multi} introduced musical-chairs orthogonalization under
collision sensing and obtained horizon-independent regret when a suitable gap
is present. \citet{besson2018multi} developed refined index policies and
studied lower bounds; \citet{boursier2019sic} showed that their
decentralized lower bound does not hold once players can communicate through
collisions.

\citet{boursier2019sic} showed how players can deliberately create collisions
to transmit statistics and thereby approach centralized regret. Subsequent
work reduced the amount of communication \citep{wang2020optimal}, weakened
collision-sensing and parameter-knowledge assumptions
\citep{shi2020no_sensing,huang2022towards,lugosi2022multiplayer}, treated
heterogeneous rewards \citep{mehrabian2020practical,shi2021heterogeneous},
including agents that can query low-cost hints
\citep{mirfakhar2025heterogeneous}, and considered strategic players
\citep{boursier2020selfish}. Protocols that prohibit such signaling
satisfy different guarantees
\citep{bubeck2020nonstochastic,bubeck2021cooperative,liu2022pareto}.
Asynchronous and changing populations are studied by
\citet{richard2024constant}; \citet{boursier2020survey} provides a survey.

These papers use a finite collection of publicly named arms. A collision
therefore identifies a shared arm, and the public state consists of a finite
table of arm statistics. In our model, a collision only reports that another
agent was within distance $\rho$. The relevant locations and the adaptive
partition are learned over time. Our protocol uses intentional collisions for
communication as in \citet{boursier2019sic}, but sends updates to one receiver
at a time because multiple receivers placed together would collide with one
another. Earlier protocols update a fixed table; ours must communicate changes
to an adaptive tree.

\paragraph{Lipschitz, continuum-armed, and metric bandits.}
Continuum-armed bandits begin with \citet{agrawal1995continuum};
\citet{kleinberg2004nearly} settled the one-dimensional minimax rate, and the
metric-space theory of \citet{Kleinberg} introduced zooming (see also
\citealp{slivkins2019introduction}). HOO \citep{bubeck2011xarmed} gives a
hierarchical variant, and later work treats contextual, adversarial, batched,
and structured settings \citep{slivkins2011contextual_full,podimata2021adaptive,feng2022lipschitz,magureanu2014lipschitz}.
Recent instance-dependent work uses full packing or integral gap profiles, which
can retain information lost by a single zooming exponent
\citep{potfer2026instance}. Our projected sublevel profile is related to these
near-optimality notions but is not exactly the classical annular zooming
dimension, even when $N=1$: a flat reward function is the simplest
counterexample. \citet{bubeck2011lipschitz_noconstant} show that a global
Lipschitz constant need not always be known, whereas
\citet{locatelli2018adaptivity} concern adaptation across unknown regularity
classes. We instead project near-optimal \emph{configurations} onto the
locations that occur in them. The upper-bound proof assigns the uncertainty of
a selected configuration to cells in this projected set.

Lipschitz bandits have also been studied under incentivized exploration
\citep{chakraborty2025incentivized}, as have non-stationary bandits
\citep{chakraborty2024incentivized}. In bandits on dynamic graphs, the
learner moves along edges and can play only its current node or a neighbor
of a graph whose edges change over time
\citep{rege2025bandit,chakraborty2026flickering,chakraborty2026learning}.
There the feasible actions depend on the learner's own position; here they
depend on the positions of the other agents.

\paragraph{Multi-play, semi-bandits, and parallel optimization.}
A single controller pulling $N$ arms per round is classical
\citep{anantharam1987asymptotically,komiyama2015optimal}. Combinatorial
semi-bandits optimize set-valued actions with item-level feedback
\citep{chen2013combinatorial,kveton2015tight}; the latter's forced-item gaps are
a finite analogue of asking whether a ground item can participate in a strong
configuration. \citet{nika2020adaptive} combine adaptive discretization with an
approximation oracle for contextual combinatorial actions, and
\citet{slivkins2013ranked} study diversity across ranked metric-space choices.
Our set of possible locations is continuous, and feasibility is certified by
points chosen inside the selected cells. The proof assigns regret to selected
cells whose diameters are large enough to account for the configuration's
uncertainty, which permits a covering argument in $\X$. In Bayesian
optimization, parallel batches are generally chosen to improve information
acquisition; they are not subject to the same distance-based collision rule
\citep{desautels2014parallelizing,contal2013parallel,kandasamy2018parallelised}.
Theorem~\ref{thm:lb-capacity} studies regions below the collision scale, where
at most one informative sample can be obtained per round. This is one
particular sampling regime, not a general interpolation theorem. Federated
continuum bandits \citep{li2024federated,tao2019collaborative} limit exogenous
communication without geometric interference, whereas our messages are encoded
through that interference.

\paragraph{Continuous games, coverage control, and facility location.}
Payoff-based learning in continuous games
\citep{bravo2018bandit,marden2012state} studies equilibria of smooth utilities.
Our team has a common objective and a discontinuous collision rule.
Adaptive sensor placement also chooses several sensing regions in a continuum,
but uses a centralized Poisson-process model with different feedback and
objective \citep{grant2019adaptive}.
Multi-robot coverage with learning \citep{wei2021multi,prajapat2022near}
analyzes regret against locational-cost optima; those models assume mutual
position knowledge and no interference. Competitive facility-location and
Hotelling models also use spatial configurations, but do not have feedback
erased by collisions. In bandits with knapsacks, ``packing'' refers to a
resource linear program and has a different meaning.

\paragraph{Computational geometry.}
Maximum-weight independent set on unit-disk graphs is NP-hard
\citep{clark1990unit}, and finite geometric conflict graphs admit strong
approximation algorithms
\citep{hochbaum1985approximation,erlebach2005polynomial,nieberg2008approximation,marathe1995simple}.
Those results do not directly implement our oracle over cells with movable
witnesses when strict feasibility has arbitrarily small slack.
Appendix~\ref{app:computation}
therefore separates the NP-hard additive oracle used by the statistical theorem
from the efficient constant-factor rule and its $\alpha$-regret benchmark.

\paragraph{The prior partition-model paper.}
\citet{amitrege2026multiplayer_lipschitz} use a public partition: collisions
certify co-occupancy of labeled cells, agents identify and occupy valuable cells,
and then solve independent within-cell problems. Their distance-threshold
extension fixes a packing of safe balls and measures regret against the best
assignment to those balls. They show that this fixed-scale comparator need not uniformly
approximate the unrestricted $\rho$-separated optimum. Their lower-bound
discussion also uses the fact that a safe region can provide only one useful
sample per round.

Our safe-region comparison permits the centers to be chosen with knowledge of
the reward. The benchmark theorem gives a sufficient geometric condition for
reduction to an exact $N$-packing and a counterexample outside that regime.
The adaptive witness algorithm attains both the global profile bound and the
fine-scale rate for the family in which each region yields at most one sample.
We use musical chairs to assign ranks and intentional collisions to transmit
changes in a shared adaptive tree.
\citet{chang2025multiplayer_lipschitz} study information asymmetry with a
common joint-action reward but no geometric interference.

\section{Numerical Experiments}
\label{app:experiments}

We report two small synthetic experiments as numerical sanity checks for the
mechanisms isolated by the theory. They use no datasets. The implementation is
one-dimensional, uses Bernoulli rewards, solves the witness-selection problem
by dynamic programming on a deterministic per-leaf grid, and reports
pseudo-regret against a fine-grid approximation of the packing optimum. To
make the asymptotic behavior visible at feasible horizons, the experiments use
the finite-horizon confidence parameter $\beta=\log T$ in place of the more
conservative theorem-level value $8\log(2(NT)^3)$; the tree, path-minimum
indices, coarse-slot charging, and first-split episode rule are unchanged.

\begin{figure}[t]
\centering
\includegraphics[width=.96\textwidth]{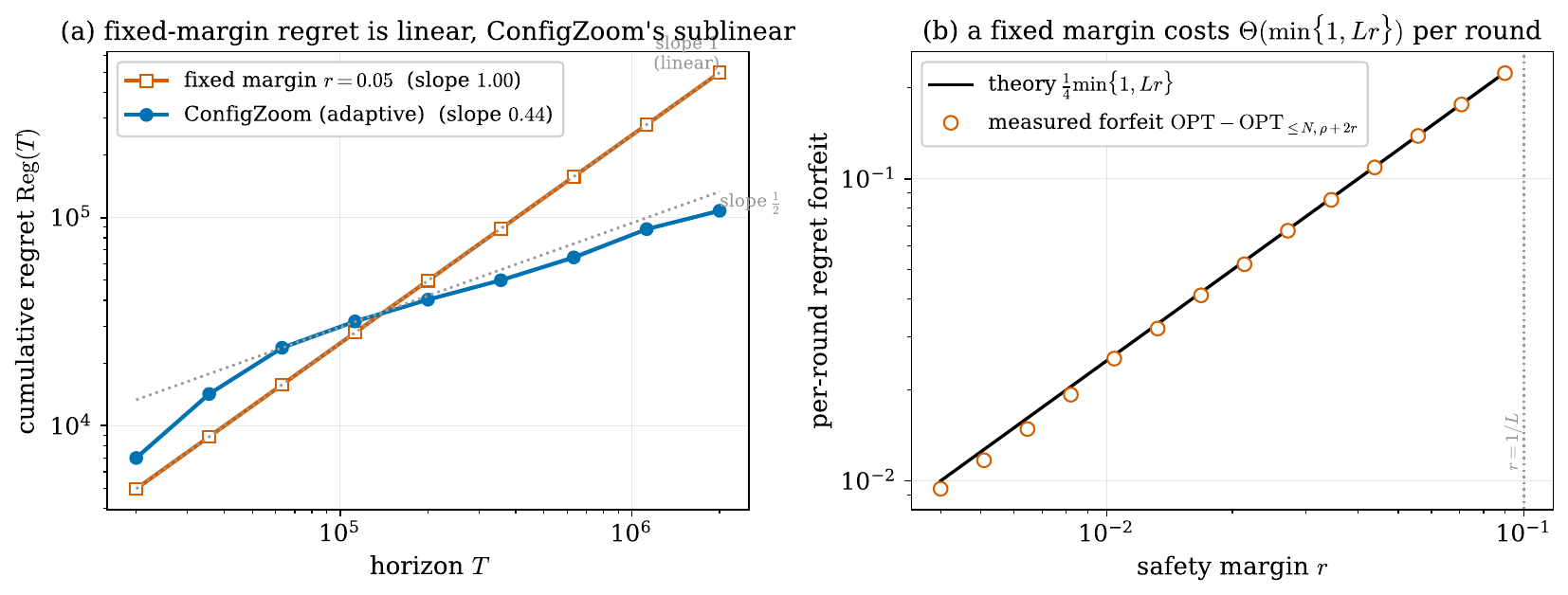}
\caption{Numerical illustration of the stability barrier.
\emph{(a)} A fixed positive margin produces linear regret, whereas adaptive
witnesses let \OCZ{} approach the collision boundary and produce a sublinear
trace. Parenthetical slopes are least-squares fits on the log--log points
(the \OCZ{} fit omits the two smallest horizons).
\emph{(b)} On the constructed worst-case family, the numerically evaluated
per-round fixed-margin loss agrees with
$\frac14\min\{1,Lr\}$.}
\label{fig:barrier-experiment}
\end{figure}

\paragraph{Stability barrier.}
Figure~\ref{fig:barrier-experiment}(a) uses $N=4$, $L=10$, $\rho=.06$,
two peaks of height $.25$ separated by $\rho+.015$, and horizons given by nine
log-spaced integers from $2\cdot10^4$ to $2\cdot10^6$. It compares
\OCZ{} with a combinatorial-UCB baseline on a fixed public packing with safety
margin $r=.05$. Each point is the mean over seeds $0,\ldots,5$, and the
shading is one standard deviation. The baseline is simulated for its first
$30{,}000$ rounds and its tail is extended using its numerically computed
fixed-packing optimum; this extension exposes the linear approximation loss
rather than adding Monte Carlo noise to a known constant tail.
Figure~\ref{fig:barrier-experiment}(b) is a deterministic sweep over fourteen
log-spaced margins from $.004$ to $.09$, with $L=10$, $\rho=.05$, and the
worst-case two-peak construction instantiated separately at each margin. The
computed loss follows the predicted $\frac14\min\{1,Lr\}$ law.

\begin{figure}[t]
\centering
\includegraphics[width=.96\textwidth]{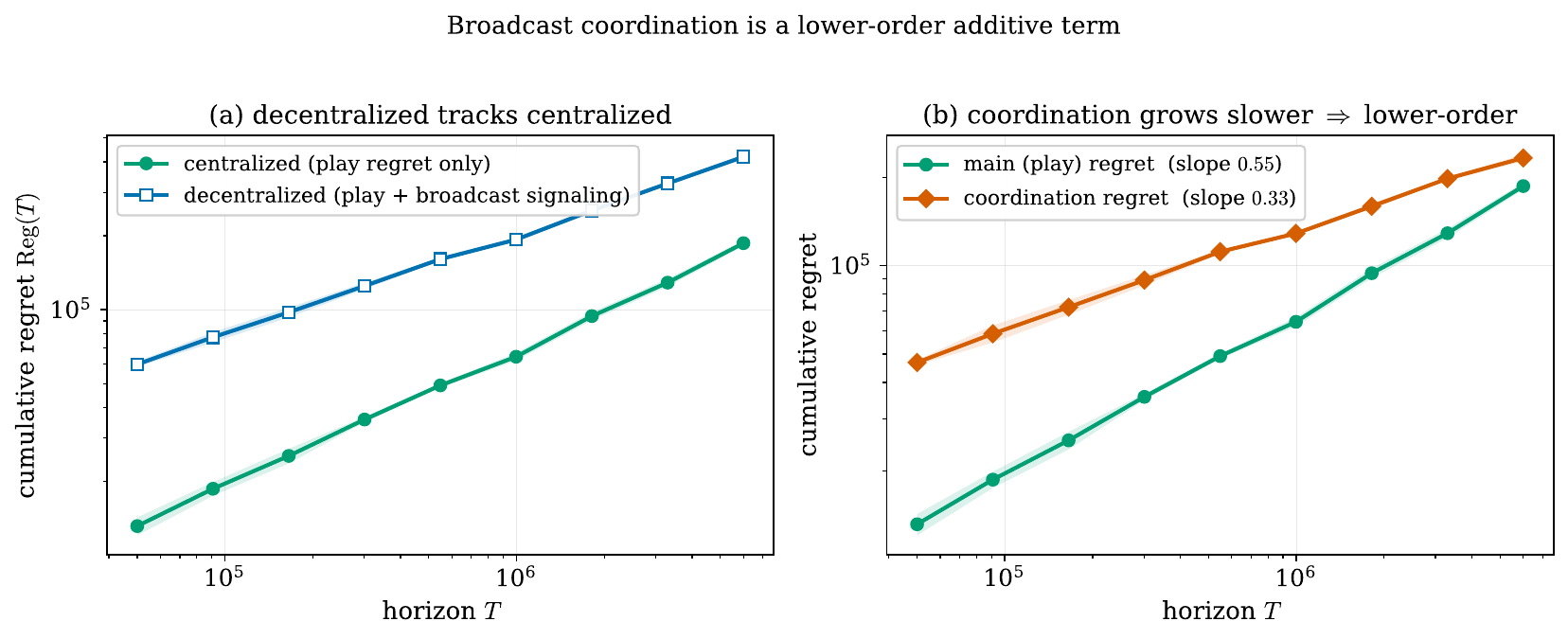}
\caption{Numerical coordination accounting. \emph{(a)} Adding the
broadcast-backend signaling charge preserves the shape of the centralized
play-regret curve. \emph{(b)} The coordination charge computed from the
observed episode counts grows more slowly over the displayed horizons.
Shading shows one standard deviation over five seeds; slopes are
least-squares fits after omitting the two smallest horizons.}
\label{fig:coordination-experiment}
\end{figure}

\paragraph{Coordination accounting.}
Figure~\ref{fig:coordination-experiment} uses $N=4$, $L=3$, $\rho=.03$,
nine log-spaced horizons from $5\cdot10^4$ to $6\cdot10^6$, and a fixed
landscape of one-dimensional Lipschitz cones. The play-regret and episode
counts are averaged over seeds $0,\ldots,4$. For each realized episode count,
the broadcast-backend coordination curve applies the reporting-round
accounting of Lemma~\ref{lem:sync}; it is therefore an accounting experiment,
not a second simulation of the collision channel. The fitted coordination
slope is smaller than the fitted play-regret slope over the displayed range,
as predicted by the additive lower-order term.

\paragraph{Reproducibility.}
The repository \url{https://github.com/amitrege/configzoom-experiments} contains the scripts
\texttt{experiments/exp1\_barrier.py} and
\texttt{experiments/exp4\_decentralized.py}, their shared implementation, and
the exact seeds and parameters above. The figures were generated with Python
3.13.2, NumPy 2.4.3, and Matplotlib 3.10.8 on a six-core 2.2\,GHz Intel Core
i7 laptop with 32\,GB RAM; no GPU was used. No hyperparameter search or
result-selection step was performed.

\end{document}